\documentclass[10pt,twocolumn,letterpaper]{article}

\usepackage[pagenumbers]{cvpr} %

\definecolor{cvprblue}{rgb}{0.21,0.49,0.74}
\usepackage[pagebackref,breaklinks,colorlinks,allcolors=cvprblue]{hyperref}
\usepackage{multirow}
\usepackage{colortbl}

\def\confName{CVPR}
\def\confYear{2027}

\title{$\mathbf{D^4}$: Dense Depth from Differential Defocus}

\author{Tianao Li$^{1,5}$, Mairui Li$^{2}$, Hongyu Wen$^{3}$, Praneeth Chakravarthula$^{2}$, Qi Guo$^{4}$, Emma Alexander$^{1,5}$\\
$^{1}$Department of Computer Science, Northwestern University \\
$^{2}$Department of Computer Science, University of North Carolina at Chapel Hill \\
$^{3}$Department of Computer Science, Princeton University \\
$^{4}$Elmore Family School of Electrical and Computer Engineering, Purdue University \\
$^{5}$NSF-Simons AI Institute for the Sky (SkAI) \\[2pt]
{\tt\normalsize \url{https://nubivlab.github.io/D4/}}
}

\begin{document}
\twocolumn[{%
\renewcommand\twocolumn[1][]{#1}%
\maketitle
\begin{center}
    \centering
    \captionsetup{type=figure}
    \includegraphics[width=\linewidth]{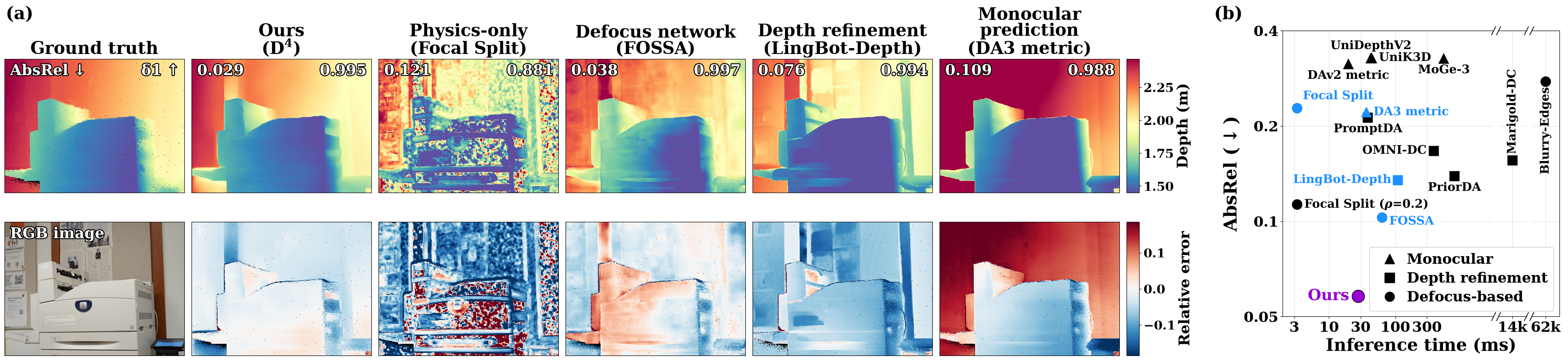}
    \captionof{figure}{
        \textbf{$\mathbf{D^4}$ generates dense depth from differential defocus.} 
        (a) Our method combines the advantages of physics- and data-driven depth prediction, outperforming SOTA dense metric depth estimation methods across several categories: network-free (Focal Split~\cite{luo2025focal}), defocus-based networks (FOSSA~\cite{zuo2026zero}), depth refinement networks (LingBot-Depth~\cite{tan2026masked}), and monocular prediction networks (DA3~\cite{lin2026dav3}).
        (b) $\mathbf{D^4}$ shows strong zero-shot generalization to the real-world ZEDD dataset~\cite{zuo2026zero}, with SOTA accuracy and high computational efficiency.
    }
    \label{fig:teaser}
\end{center}%
}]

\begin{abstract}
Depth from differential defocus (DfDD) is a physics-based depth estimation technique featuring high efficiency and simple optics.
However, depth from defocus relies on scene texture, and existing DfDD methods produce sparse, noisy metric depth maps that lead to low accuracy when directly combined with existing depth refinement methods.
In this work, we present \textbf{Dense Depth from Differential Defocus ($\mathbf{D^4}$)}, a novel framework producing SOTA dense metric depth from a physics-based initialization and a data-driven depth prior. %
We combine an improved DfDD confidence equation with a physics-augmented lightweight network. %
Specifically, our network embeds DfDD's confidence-weighted depth map, %
augments a compressed ViT encoder with optics-conditioned frame-pair attention, and decodes depth with a DfDD-prompted head. We train for robustness to novel optics via on-the-fly approximate rendering and demonstrate zero-shot generalization across simulated and real-world datasets, including top-ranked performance on the real-world ZEDD benchmark.
\end{abstract}    
\vspace{-2mm}
\section{Introduction}
\label{sec:intro}
\vspace{-1.1mm}

Depth from differential defocus (DfDD)~\cite{alexander2019theory} is a physics-based depth estimation method inspired by the highly efficient visual system of jumping spiders~\cite{nagata2012depth}.
By collecting a pair of differentially defocused images using simple optics, DfDD systems can cheaply compute metric depth using image derivatives. 
DfDD's simplicity in hardware and efficiency in computation make it promising for embedded systems and edge devices like wearables and robotics.
However, like all triangulation methods, DfDD relies on scene texture and fails in textureless and partially occluded regions of the scene, leading to high depth errors.
Existing DfDD methods mitigate this issue by thresholding outputs using confidence metrics~\cite{guo2017focal,luo2025focal,ferreira2026spidercam}, which results in sparse and still-noisy depth maps.

On the other hand, a variety of deep learning models have been trained to produce data-driven depth estimation. Many commonly used models~\cite{ke2024repurposing,yang2024da,yang2024dav2,lin2026dav3,wang2025moge,wang2025moge2,kong2026moge3} predict relative depth maps, rather than producing \textit{metric depth} in physical units. Some methods directly predict metric depth from single images~\cite{piccinelli2024unidepth,yang2024dav2,wang2025moge,wang2025moge2,lin2026dav3,piccinelli2025unik3d} but often suffer from scale ambiguity, while others~\cite{viola2025marigold,zuo2025omni,lin2025prompting,li2025robust,wangdepth2026,tan2026masked} take an approach of depth refinement (\eg, depth completion, depth alignment) using an image in combination with secondary depth cues from a source like LiDAR. DfDD provides noisy metric depth anchors and leads to poor performance when directly included in these methods.

To address the challenges discussed above, we introduce {\bf Dense Depth from Differential Defocus ($\mathbf{D^4}$)}, a novel framework based on DfDD that produces dense and accurate metric depth with strong generalization abilities.
Our novel design robustly combines the efficiency of DfDD's physics-based measurements with the strengths of learned priors.
We first compute coarse metric depth using DfDD along with a novel confidence metric, which correlates better with depth estimation errors than existing approaches.
We then inject this physical information from DfDD into %
a monocular depth backbone network with several novel designs.
Specifically, we exchange blur information across the image pair using frame-pair attention modules, which are also conditioned on the DfDD depth, embedded from the expected circle-of-confusion sizes in pixels.
We also embed the optical parameters of the DfDD systems into the token space using an MLP to enable generalization across camera settings.
We prompt the decoder head (DPT from~\cite{yang2024dav2}) with DfDD depth predictions to anchor the outputs to the metric scale.
To increase the network's robustness to DfDD's noisy depth, we use confidence-weighted convolution via normalized convolution (NConv) layers to suppress the contribution of the noisy pixels every time we encode the DfDD depth. 
We train this model for robust prediction by randomly assigning camera parameters to blur training images on-the-fly. 

Our method produces SOTA zero-shot accuracy on both synthetic and real-world benchmarks, showing strong generalization ability.
Although only using a ViT-Tiny backbone, our method outperforms previous methods using larger networks, showing a Pareto-optimal time--accuracy trade-off (see~\cref{fig:teaser}b).
Our code, weights, and synthetic datasets will be available for reproduction. 
\vspace{-1mm}
\section{Related Work}
\label{sec:related_work}

\vspace{-1mm}
\paragraph{Monocular metric depth estimation}aims to recover metric depth maps from a single image. 
As this is an under-constrained problem because of scale ambiguity, many methods~\cite{bhat2023zoedepth,yang2024da,yang2024dav2, lin2026dav3,hu2024metric3d, bochkovskii2025depthpro,wang2025moge, wang2025moge2,piccinelli2024unidepth} combine pretrained visual encoders such as DINO~\cite{caron2021emerging,oquab2024dinov2,simeoni2025dinov3} with metric supervision to learn priors on object size and scene layout. 
One common strategy is to train a model to predict relative depth and then fine-tune it on metric depth labels, as in Depth Anything V2~\cite{yang2024dav2}. 
More recent methods explicitly model camera geometry by incorporating focal length into metric reconstruction, such as Depth Anything 3~\cite{lin2026dav3} and MoGe-3~\cite{kong2026moge3}, or by estimating per-pixel viewing rays to guide depth prediction, such as UniDepthV2~\cite{piccinelli2025unidepthv2} and UniK3D~\cite{piccinelli2025unik3d}.
While these methods can produce high-quality depth maps from a single image, our method leverages a second capture to produce significantly higher accuracy (compare the triangles in~\cref{fig:teaser}b). We note that the physics-based differential defocus cues provided by DfDD resolve scale ambiguity.

\vspace{-2.2mm}
\paragraph{Depth refinement} uses a guide RGB image and an incomplete or degraded depth measurement to recover a dense and detailed depth map. 
One line of work treats this as a depth completion problem, using available measurements to constrain metric scale and the corresponding RGB image to infer depth in unobserved regions~\cite{zhou2026any}, such as OMNI-DC~\cite{zuo2025omni}, Marigold-DC~\cite{viola2025marigold}, and LingBot-Depth~\cite{tan2026masked}. 
Learned priors can also be used to improve the quality of an initial depth map. Pretrained monocular depth models supply geometric cues that help recover missing measurements in PromptDA~\cite{lin2025prompting} and PriorDA~\cite{wangdepth2026}, while diffusion priors help sharpen local details in a coarse depth prediction~\cite{zhang2024betterdepth,pham2025sharpdepth}.
In our method, spatial patterns of high-quality depth samples are scene-dependent, and we account for them with novel confidence-weighted conditioning, for higher accuracy and lower cost (compare the squares in~\cref{fig:teaser}b).

\vspace{-2.2mm}
\paragraph{Depth from defocus (DfD) networks}estimate metric depth from a focal stack. 
Methods such as~\cite{maximov2020focus,yang2022deep} directly predict depth maps. 
Other approaches use the stack to align a monocular depth prediction to metric scale~\cite{ganj2025hybriddepth} or learn depth by reconstructing the blur at each focus setting~\cite{si2023fully}.
The cited methods have recently been shown to generalize poorly to new datasets, in notable contrast to FOSSA~\cite{zuo2026zero}, which addresses zero-shot generalization by adapting a pretrained monocular depth backbone on 5-image focal stacks synthesized from RGB-D data. For our comparisons, we also fine-tune the FOSSA model on image pairs. 

Blurry-Edges~\cite{xu2025blurry} combines the DfDD cue with a local structural estimation mechanism. It specializes in sparse depth estimation along edge structures for photon-limited images. Despite the ability to generate dense depth maps, including with a U-Net post-processing step that we include for comparison, its capability is not fully reflected in our well-lit evaluation settings. 

Other works such as~\cite{wu2019phasecam3d, ikoma2021depth, baek2021single} explore the joint design of optics and DfD networks, which rely on custom point spread functions coupled with the computation. Our work instead assumes a Gaussian PSF in theory and a disk PSF in training, which we find serves empirically as an effective approximation for general-purpose optics. %

\vspace{-2.2mm}
\paragraph{Depth from differential defocus (DfDD)} is an efficient depth estimation method inspired by the visual systems of jumping spiders~\cite{alexander2019theory}. Its differential extension of DfD~\cite{pentland1987new} enables lightweight computation similar to classical methods such as~\cite{subbarao1994depth,farid1998range,watanabe1998rational}. Existing DfDD systems generate defocus signals from scene motion~\cite{alexander2016focal}, oscillations in the lens' optical power (\eg, Focal Track~\cite{guo2017focal}, Blurry-Edges~\cite{xu2025blurry}), a small displacement of the image sensor (\eg, SpiderCam~\cite{ferreira2026spidercam}, Focal Split~\cite{luo2025focal}), or more sophisticated optics~\cite{luo2025depth,guo2019compact}, and can estimate scene depth from simple equations using image derivatives.
However, defocus cues require scene texture and can be sensitive to image noise, often leading to very noisy DfDD depth maps. 
Traditionally, this has been mitigated by filtering out bad pixels using confidence metrics~\cite{guo2017focal,xu2025blurry,luo2025focal,ferreira2026spidercam}, resulting in less noisy but highly sparse depth maps. By leveraging a better confidence and a pretrained depth prior, our method can generate accurate and dense depth from initial DfDD estimates.

\begin{figure}[tb]
    \centering
    \includegraphics[width=0.95\linewidth]{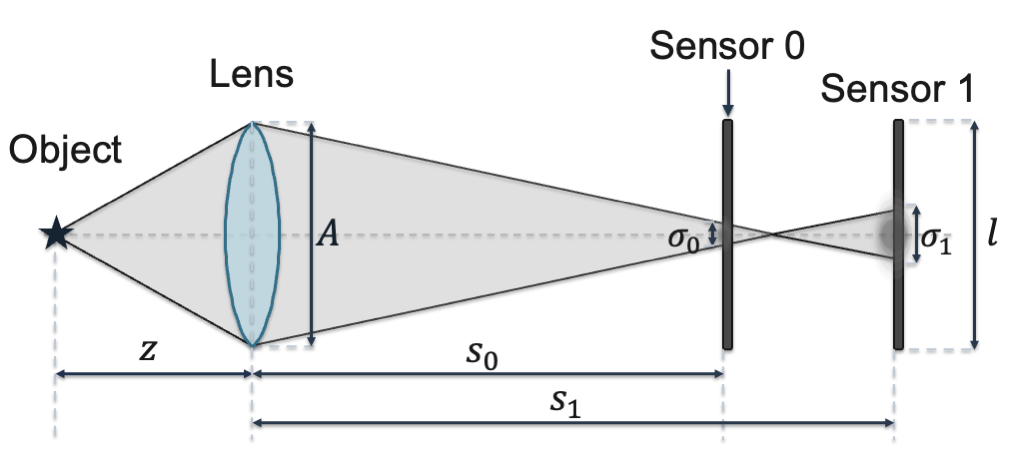}
    \caption{
        \textbf{Assumed optical setup.}
        A small displacement of the sensor creates the defocus signal. 
    }
    \label{fig:optics}
\end{figure}
\vspace{-1mm}
\section{Method}
\label{sec:method}

\subsection{Depth from differential defocus}
\label{sec:dfdd}

We assume a Focal Split optical setup~\cite{luo2025focal}, where the defocus image pair $I_0, I_1$ is collected by applying a small displacement to the sensor plane (lens-to-sensor distances $s_0,s_1$, corresponding to focal distances $u_0,u_1$) along the optical axis (see~\cref{fig:optics}).
The theory of DfDD~\cite{alexander2019theory,luo2025focal,ferreira2026spidercam} recovers depth from the difference image $I_\Delta = (I_1-I_0)/2$ and spatial derivatives of the mean image $\bar{I}=(I_0+I_1)/2$, of the form %
\begin{equation}
    \begin{aligned}
        V^{(i)} &= a \nabla^2 I^{(i)}, \quad W^{(i)} = a b \nabla^2 I^{(i)} - I_\Delta^{(i)},
    \end{aligned}
    \label{eq:vw}
\end{equation}
where $I^{(i)}$ are $N$ filtered and/or downsampled versions of $\bar{I}$ and $a = A^2, \quad b = \frac{1}{f} - \frac{1}{s}$ are optical constants that are related to optical parameters: lens focal length $f$, aperture diameter $A$, and lens-to-sensor distance $s=2(s_0^{-1}+s_1^{-1})^{-1}$. We use $N=3$ and $\{I\} = \{\bar{I},~\partial_x\bar{I}, ~\partial_y\bar{I}\}$, with RGB frames first converted to grayscale; empirically this channel set serves our method well.
Applying these filters at different scales gives us a set of $N$ linear equations with learned weights $\{\omega^{(i)}\}_{i=0,\dots, N-1}$ that encode depth $z$:
\begin{equation}
    \mathbf{V} = \mathbf{W}z,
    \label{eq:vectorized}
\end{equation}
where $\mathbf{V}=[\sqrt{\omega^{(0)}}V^{(0)},\dots,\sqrt{\omega^{(N-1)}}V^{(N-1)}]^{\top}$ and $\mathbf{W}=[\sqrt{\omega^{(0)}}W^{(0)},\dots,\sqrt{\omega^{(N-1)}}W^{(N-1)}]^{\top}$. This can be solved via the least-squares method
\begin{equation}
    \hat{z} = \frac{\mathbf{W}^{\top}\mathbf{V}}{\mathbf{W}^{\top}\mathbf{W}}
    =\frac{\sum_{i=0}^{N-1} \omega^{(i)} W^{(i)}V^{(i)}}{\sum_{i=0}^{N-1} \omega^{(i)} {W^{(i)}}^2}.
    \label{eq:least-square}
\end{equation}

\begin{figure}[t]
    \centering
    \includegraphics[width=0.86\linewidth]{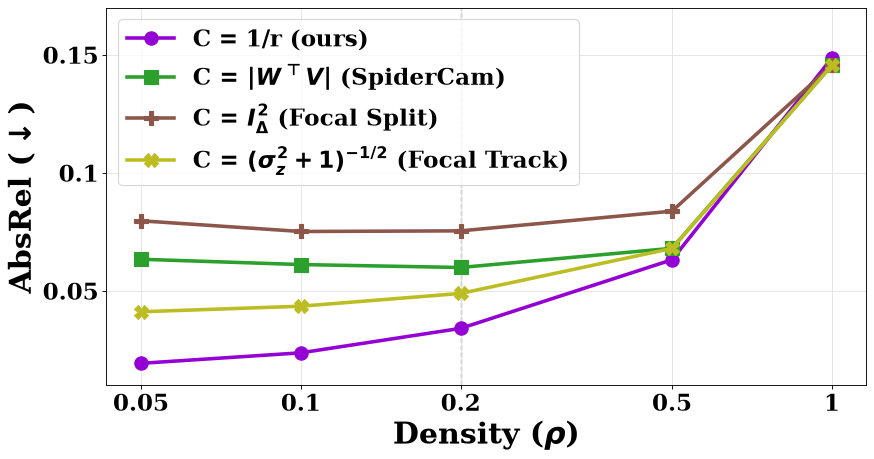}
    \caption{
        \textbf{Normalized residual serves as a better confidence metric for DfDD.} Our novel confidence metric ($C=1/r$, purple) produces the lowest depth error when used for sparsification.
    }
    \label{fig:conf}
\end{figure}

\begin{figure*}[ht]
    \centering
    \includegraphics[width=\linewidth]{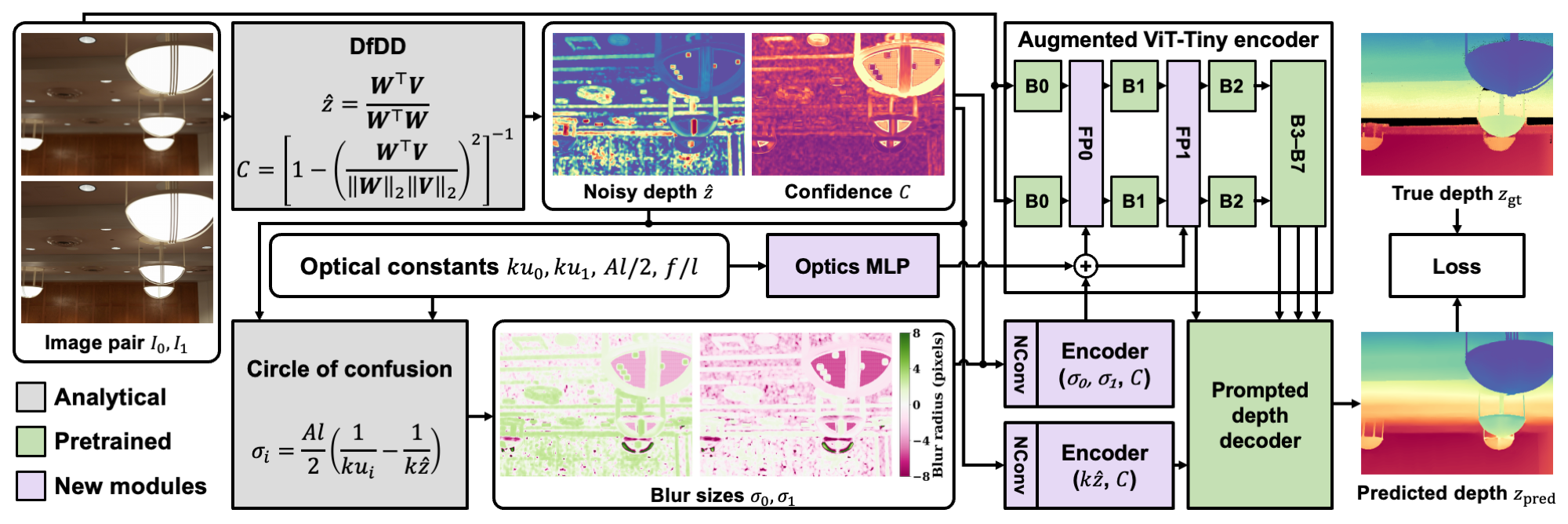}
    \caption{
        \textbf{Overall pipeline of $\mathbf{D^4}$.}
        We first feed the RAW image pair into DfDD to compute depth $\hat{z}$ (\cref{eq:least-square}) and confidence $C$ (\cref{eq:conf}).
        We fine-tune a pretrained DAv2-Tiny backbone (green) with several new modules (purple) that are tailored to encode DfDD's physical information and trained from scratch.
        The network first takes in the defocused image pair and converts them into tokens, which are fed into the ViT encoder blocks (B0--B7) and averaged into a single branch after B2.
        The frame-pair attention blocks (FP0, FP1) apply self-attention to the image tokens at corresponding locations to exchange blur information across the pair.
        We condition FP0 and FP1 by converting DfDD's depth into blur sizes $\sigma_0,\sigma_1$ for each image and encoding them into the token space, normalized by confidence.
        We prompt the depth decoder with confidence-weighted metric depth from DfDD.
        See details on the architectures in~\cref{app:arch}.
    }
    \label{fig:pipeline}
\end{figure*}

\vspace{-2.2mm}
\paragraph{Existing confidence metrics} 
Because spatiotemporal contrast is sparse in natural scenes, \cref{eq:least-square} is uninformative at most pixels, and a confidence metric is typically used to remove poorly supported estimates, %
leading to sparse depth maps (see~\cref{app:calibration}).
We refer to the fraction of pixels kept as the density $\rho$.
Previous confidence metrics include $C=\sum_{i=0}^{N-1} \omega^{(i)} (I_\Delta^{(i)})^2$ (Focal Split~\cite{luo2025focal}) and $C=\vert\mathbf{W}^{\top}\mathbf{V}\vert$ (SpiderCam~\cite{ferreira2026spidercam}), based on the observation that stronger image textures yield higher SNR for the defocus signal. Focal Track~\cite{guo2017focal} relies on a first-order estimate of error propagation. %
These confidence metrics produce high values when derivatives are large, which enables them to effectively exclude texture-free image regions. However, they also report inappropriately high confidence when image noise leads to high derivatives or when image contrast co-occurs with depth discontinuities, because they fail to capture whether the $N$ equations in~\cref{eq:vectorized} agree with each other.
As a result, %
large depth errors in inconsistent regions, \eg, object boundaries, are not effectively removed (see~\cref{app:calibration}).

\vspace{-2.2mm}
\paragraph{Normalized residual as confidence} 
We impose consistency by leveraging the least-squares residual of~\cref{eq:least-square}:
\begin{equation}
    R=\Vert\mathbf{V} -\mathbf{W}\hat{z} \Vert_2^2 = \sum_{i=0}^{N-1}\omega^{(i)}\Vert V^{(i)} - W^{(i)}\hat{z}\Vert_2^2.
\end{equation}
Because $R$ still scales with the image contrast, we normalize it by the energy of the image Laplacian $\mathbf{V}$:
\begin{equation}
    r = \frac{R}{\Vert\mathbf{V}\Vert_2^2} = 1 - \left(\frac{\mathbf{W}^{\top}\mathbf{V}}{\Vert\mathbf{V}\Vert_2\,\Vert\mathbf{W}\Vert_2}\right)^2 = 1-\cos^2\boldsymbol{\phi},
    \label{eq:normalized-residual}
\end{equation}
where $\boldsymbol{\phi}$ is the angle between $\mathbf{V}$ and $\mathbf{W}$ and $\cos\boldsymbol{\phi} =\frac{\mathbf{W}^{\top}\mathbf{V}}{\Vert\mathbf{V}\Vert_2\,\Vert\mathbf{W}\Vert_2}$.
Note that the computations in~\cref{eq:least-square} are element-wise; thus $\boldsymbol{\phi}$ is also a 2D array where every pixel gets its own angle.
This provides a geometric interpretation of the confidence: for every pixel, when the depth signals from different channels agree, $\mathbf{V}$ and $\mathbf{W}$ are nearly parallel, leading to a small $r$ and high confidence for this pixel.
The normalized residual $r\in[0,1]$ is invariant to the image contrast and vanishes when all $N$ equations agree on the same depth.
We use
\begin{equation}
    C = \frac{1}{r} =\frac{1}{1-\cos^2\boldsymbol{\phi}} \in [1,+\infty)
    \label{eq:conf}
\end{equation}
as the confidence of DfDD. %
In practice, the sums over the channels are also aggregated over a local $9\times9$ window before computing $\hat{z}$ and $r$, following~\cite{luo2025focal,ferreira2026spidercam}.
Compared with previous confidence metrics, ours produces higher accuracy during sparsification (see~\cref{fig:conf} and~\cref{app:calibration}) and enables better downstream densification. %

\vspace{-1mm}
\subsection{Architecture}
\label{sec:net}
\vspace{-1mm}

We inject physics-based cues into an augmented monocular depth backbone, with modifications shown in~\cref{fig:pipeline}. Our network uses the pretrained DAv2-Tiny~\cite{yang2024dav2,fanioudakis2026dav2tiny} as the backbone (green) for the ViT encoder and depth decoder, with novel modules (purple) designed to inject information from DfDD.
We encode confidence-weighted DfDD depth predictions and optical parameters, which condition frame-pair self-attention that correlates local image tokens in parallel ViT layers before the two branches are averaged.

\vspace{-2.3mm}
\paragraph{Frame-pair attention} The previous SOTA method FOSSA~\cite{zuo2026zero} extracts depth from image features across a 5-frame focal stack. Key to this method is the incorporation of temporal layers from~\cite{chen2025video}, as stack attention layers that apply self-attention to location-aligned image token sequences to compare local blur levels, before combining frame branches. DfDD estimates allow us to adapt a similar approach, but with significant resource savings. First, we replace the focal stack with an image pair, reducing the sequence length $L$ from 5 to 2, for an advantage in the $O(L^2)$ time and memory cost of self-attention. Second, we use fewer and shallower frame-pair modules, reducing FOSSA's 8 self-attention blocks to 2. Intuitively, FOSSA requires the expensive repeated attention blocks to fully recover depth from image features, while we only need them to improve our efficient physics-based estimates.

\vspace{-2.4mm}
\paragraph{ViT conditioning} Because our physics-based initialization significantly reduces the difficulty of depth map prediction, we augment ViT-Tiny~\cite{fanioudakis2026dav2tiny}, the smallest pretrained ViT backbone in monocular depth models, with the frame-pair attention discussed above. We condition our frame-pair attention modules with DfDD estimates, first converting depth to 
expected blur kernel sizes in pixels (see~\cref{app:condition}). Intuitively, defocus is linear in inverse depth, so the blur sizes may improve the mathematical accessibility of depth cues to learned computations (see~\cref{sec:ablation}). These values are encoded in the confidence-aware way described below.

The optical parameters of each image, \ie, its canonical focal distance $k u_i$, its blur radius per unit canonical disparity $Al/2$, and $f_{\text{px}}/l$, are embedded by a two-layer MLP.
We add both embeddings to the image tokens before the frame-pair attention computation rather than concatenating them, which keeps the attention sequence length at 2.

\begin{figure*}[t]
    \centering
    \includegraphics[width=\linewidth]{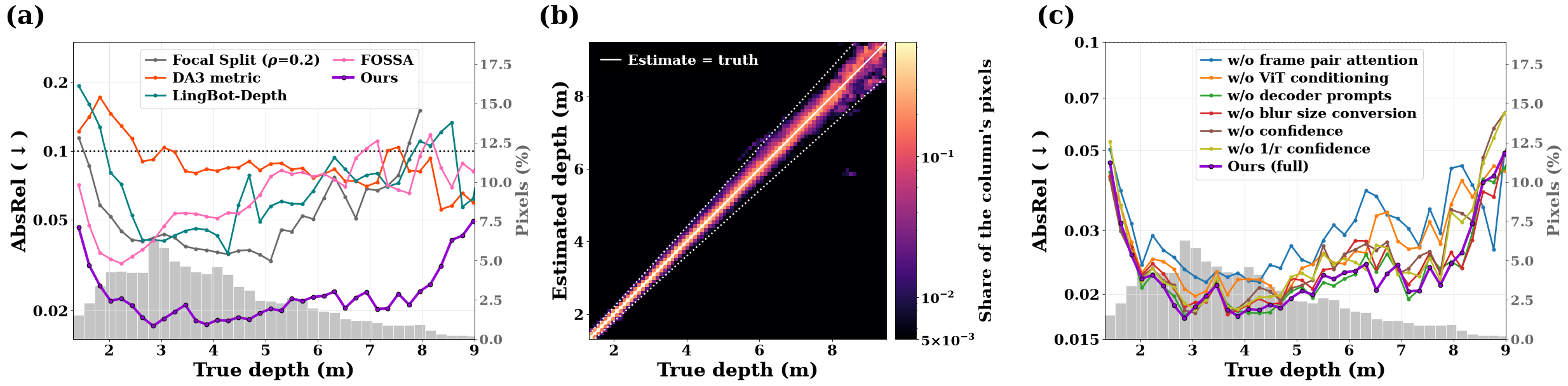}
    \caption{
        \textbf{Quantitative results across depth range} on synthetic Infinigen rooms~\cite{raistrick2024infinigen} (100 images, see~\cref{app:quant} for related results).
        (a) Our method (purple) has the lowest depth error among all types of methods.
        The gray bar chart shows the pixel depth distribution in this test set.
        (b) A histogram of depth predictions shows that most pixels fall within the 10\% relative error range (white dashed line). %
        (c) Ablation studies. The ViT conditioning and frame-pair attention provide the largest gains.
    }
    \label{fig:quant}
\end{figure*}

\vspace{-2.4mm}
\paragraph{Prompted depth decoder}
To further anchor the predicted depth to DfDD's physics-based measurements, we prompt the depth decoder (DPT head in DAv2) with the DfDD depth, following~\cite{lin2025prompting}.
We convert DfDD's metric depth into canonical space to be consistent with the model output, and embed its estimates with confidence $C$.

\vspace{-2.3mm}
\paragraph{Confidence-aware depth encoding}
Instead of discarding the low-confidence pixels with sparsification, we encode the full DfDD depth $\hat{z}$ and confidence $C$ into the ViT and DPT using normalized convolution (NConv) layers~\cite{eldesokey2020confidence} as input layers to the encoder networks (see~\cref{fig:pipeline}).
The NConv layers propagate the confidence along with the depth and perform confidence-weighted convolution:
\begin{equation}
    \hat{z}_\text{out} = \frac{\Gamma * (C_\text{in} \hat{z}_\text{in})}{\Gamma * C_\text{in}} + b, \qquad C_\text{out} = \frac{\Gamma * C_\text{in}}{\sum \Gamma},
\end{equation}
where $\Gamma$ is a non-negative kernel and $b$ is the bias. 
The NConv layers naturally down-weight less confident pixels using our confidence metric so that the encoder is more robust to noise in $\hat{z}$. This is necessary for the DfDD inputs because, unlike other depth signals such as LiDAR, the pixel locations of high-quality estimates are non-uniform and scene-dependent. 
Our ablation studies in~\cref{sec:ablation} show the effectiveness of our confidence-aware encoding strategy.

\begin{table*}[tb]
  \centering
  \caption{
    \textbf{Quantitative results} on Hypersim~\cite{roberts2021hypersim}, Infinigen~\cite{raistrick2024infinigen}, and ZEDD~\cite{zuo2026zero} (validation set).
  }
  \label{tab:results}
  \footnotesize
  \setlength{\tabcolsep}{2.6pt}
  \begin{tabular}{@{}c@{\hspace{4pt}}l ccc ccc ccc cc}
    \toprule
    & \multirow{2}{*}{\bf Method}
    & \multicolumn{3}{c}{\bf Hypersim (200)}
    & \multicolumn{3}{c}{\bf Infinigen (100)}
    & \multicolumn{3}{c}{\bf ZEDD (50)}
    & \multirow{2}{*}{\bf \shortstack{Model\\size (M)}}
    & \multirow{2}{*}{\bf \shortstack{Inference\\time (ms)}} \\
    \cmidrule(lr){3-5} \cmidrule(lr){6-8} \cmidrule(lr){9-11}
    & & \textbf{AbsRel} $\downarrow$ & $\boldsymbol{\delta_1}$ $\uparrow$ & \textbf{MAE (m)} $\downarrow$
    & \textbf{AbsRel} $\downarrow$ & $\boldsymbol{\delta_1}$ $\uparrow$ & \textbf{MAE (m)} $\downarrow$
    & \textbf{AbsRel} $\downarrow$ & $\boldsymbol{\delta_1}$ $\uparrow$ & \textbf{MAE (m)} $\downarrow$ & & \\
    \midrule
    \multirow{5}{*}{\rotatebox[origin=c]{90}{\footnotesize\bfseries Monocular}} & DAv2 metric~\cite{yang2024dav2} (ViT-S) & \cellcolor[RGB]{232,128,124}0.413 & \cellcolor[RGB]{232,128,124}0.132 & \cellcolor[RGB]{232,128,124}2.419 & \cellcolor[RGB]{232,128,124}0.394 & \cellcolor[RGB]{232,128,124}0.060 & \cellcolor[RGB]{232,128,124}1.584 & \cellcolor[RGB]{238,167,158}0.314 & \cellcolor[RGB]{234,141,135}0.325 & \cellcolor[RGB]{232,128,124}1.255 & \cellcolor[RGB]{177,216,178}24.8 & \cellcolor[RGB]{147,204,159}\underline{19.4} \\
     & UniDepthV2~\cite{piccinelli2025unidepthv2} (ViT-L) & \cellcolor[RGB]{238,167,158}0.314 & \cellcolor[RGB]{236,154,146}0.542 & \cellcolor[RGB]{236,154,146}1.538 & \cellcolor[RGB]{240,180,169}0.168 & \cellcolor[RGB]{244,206,191}0.796 & \cellcolor[RGB]{244,206,191}0.630 & \cellcolor[RGB]{233,134,130}0.328 & \cellcolor[RGB]{236,154,146}0.381 & \cellcolor[RGB]{238,167,158}1.025 & \cellcolor[RGB]{240,180,169}353.8 & \cellcolor[RGB]{235,239,216}42.5 \\
     & UniK3D~\cite{piccinelli2025unik3d} (ViT-L) & \cellcolor[RGB]{236,154,146}0.329 & \cellcolor[RGB]{238,167,158}0.571 & \cellcolor[RGB]{234,141,135}1.629 & \cellcolor[RGB]{236,154,146}0.231 & \cellcolor[RGB]{236,154,146}0.643 & \cellcolor[RGB]{236,154,146}0.856 & \cellcolor[RGB]{233,134,130}0.328 & \cellcolor[RGB]{238,167,158}0.470 & \cellcolor[RGB]{236,154,146}1.032 & \cellcolor[RGB]{238,167,158}358.8 & \cellcolor[RGB]{250,245,225}44.1 \\
     & DA3 metric~\cite{lin2026dav3} (ViT-L) & \cellcolor[RGB]{235,239,216}0.217 & \cellcolor[RGB]{240,180,169}0.636 & \cellcolor[RGB]{246,219,203}1.164 & \cellcolor[RGB]{246,219,203}0.097 & \cellcolor[RGB]{235,239,216}0.910 & \cellcolor[RGB]{221,233,206}0.363 & \cellcolor[RGB]{244,206,191}0.221 & \cellcolor[RGB]{246,219,203}0.695 & \cellcolor[RGB]{246,219,203}0.731 & \cellcolor[RGB]{242,193,180}334.2 & \cellcolor[RGB]{206,227,197}36.6 \\
     & MoGe-3~\cite{kong2026moge3} (ViT-L) & \cellcolor[RGB]{244,206,191}0.269 & \cellcolor[RGB]{234,141,135}0.246 & \cellcolor[RGB]{238,167,158}1.439 & \cellcolor[RGB]{234,141,135}0.286 & \cellcolor[RGB]{234,141,135}0.200 & \cellcolor[RGB]{234,141,135}1.116 & \cellcolor[RGB]{236,154,146}0.327 & \cellcolor[RGB]{232,128,124}0.314 & \cellcolor[RGB]{234,141,135}1.117 & \cellcolor[RGB]{236,154,146}370.3 & \cellcolor[RGB]{240,180,169}537.0 \\
    \midrule
    \multirow{5}{*}{\rotatebox[origin=c]{90}{\footnotesize\bfseries \shortstack{Depth\\refinement}}} & OMNI-DC~\cite{zuo2025omni} (v1.1) & \cellcolor[RGB]{248,232,214}0.255 & \cellcolor[RGB]{248,232,214}0.772 & \cellcolor[RGB]{248,232,214}1.016 & \cellcolor[RGB]{250,245,225}0.090 & \cellcolor[RGB]{250,245,225}0.899 & \cellcolor[RGB]{248,232,214}0.394 & \cellcolor[RGB]{248,232,214}0.167 & \cellcolor[RGB]{248,232,214}0.804 & \cellcolor[RGB]{248,232,214}0.698 & \cellcolor[RGB]{234,141,135}420.7 & \cellcolor[RGB]{242,193,180}380.0 \\
     & Marigold-DC~\cite{viola2025marigold} & \cellcolor[RGB]{246,219,203}0.258 & \cellcolor[RGB]{250,245,225}0.774 & \cellcolor[RGB]{250,245,225}0.977 & \cellcolor[RGB]{248,232,214}0.093 & \cellcolor[RGB]{246,219,203}0.881 & \cellcolor[RGB]{246,219,203}0.395 & \cellcolor[RGB]{250,245,225}0.156 & \cellcolor[RGB]{250,245,225}0.820 & \cellcolor[RGB]{235,239,216}0.668 & \cellcolor[RGB]{232,128,124}1290.0 & \cellcolor[RGB]{236,154,146}14168.7 \\
     & PromptDA~\cite{lin2025prompting} (ViT-S) & \cellcolor[RGB]{242,193,180}0.279 & \cellcolor[RGB]{242,193,180}0.680 & \cellcolor[RGB]{242,193,180}1.305 & \cellcolor[RGB]{244,206,191}0.147 & \cellcolor[RGB]{240,180,169}0.774 & \cellcolor[RGB]{240,180,169}0.652 & \cellcolor[RGB]{246,219,203}0.213 & \cellcolor[RGB]{244,206,191}0.691 & \cellcolor[RGB]{240,180,169}0.980 & \cellcolor[RGB]{191,221,187}25.1 & \cellcolor[RGB]{221,233,206}38.4 \\
     & PriorDA~\cite{wangdepth2026} (ViT-S) & \cellcolor[RGB]{250,245,225}0.237 & \cellcolor[RGB]{235,239,216}0.796 & \cellcolor[RGB]{235,239,216}0.930 & \cellcolor[RGB]{235,239,216}0.085 & \cellcolor[RGB]{248,232,214}0.889 & \cellcolor[RGB]{243,242,220}0.381 & \cellcolor[RGB]{235,239,216}0.139 & \cellcolor[RGB]{221,233,206}0.837 & \cellcolor[RGB]{221,233,206}0.613 & \cellcolor[RGB]{248,232,214}49.6 & \cellcolor[RGB]{238,167,158}778.8 \\
     & LingBot-Depth~\cite{tan2026masked} & \cellcolor[RGB]{206,227,197}0.126 & \cellcolor[RGB]{206,227,197}0.865 & \cellcolor[RGB]{206,227,197}0.683 & \cellcolor[RGB]{206,227,197}0.066 & \cellcolor[RGB]{221,233,206}0.919 & \cellcolor[RGB]{191,221,187}0.268 & \cellcolor[RGB]{221,233,206}0.135 & \cellcolor[RGB]{235,239,216}0.836 & \cellcolor[RGB]{250,245,225}0.669 & \cellcolor[RGB]{244,206,191}321.2 & \cellcolor[RGB]{246,219,203}107.7 \\
    \midrule
    \multirow{9}{*}[2pt]{\rotatebox[origin=c]{90}{\footnotesize\bfseries Defocus-based}} & Focal Split~\cite{luo2025focal} ($\rho = 0.2$) & \cellcolor[RGB]{177,216,178}0.089 & \cellcolor[RGB]{177,216,178}0.933 & \cellcolor[RGB]{147,204,159}0.410 & \cellcolor[RGB]{162,210,168}0.042 & \cellcolor[RGB]{162,210,168}0.988 & \cellcolor[RGB]{162,210,168}0.161 & \cellcolor[RGB]{191,221,187}0.113 & \cellcolor[RGB]{177,216,178}0.900 & \cellcolor[RGB]{147,204,159}0.381 & \cellcolor[RGB]{125,195,145}\textbf{N/A} & \cellcolor[RGB]{125,195,145}\textbf{3.3} \\
     & Focal Split~\cite{luo2025focal} ($\rho = 1.0$) & \cellcolor[RGB]{240,180,169}0.306 & \cellcolor[RGB]{244,206,191}0.686 & \cellcolor[RGB]{240,180,169}1.320 & \cellcolor[RGB]{242,193,180}0.163 & \cellcolor[RGB]{238,167,158}0.762 & \cellcolor[RGB]{238,167,158}0.682 & \cellcolor[RGB]{242,193,180}0.228 & \cellcolor[RGB]{240,180,169}0.674 & \cellcolor[RGB]{242,193,180}0.956 & \cellcolor[RGB]{125,195,145}\textbf{N/A} & \cellcolor[RGB]{125,195,145}\textbf{3.3} \\
     & Blurry-Edges~\cite{xu2025blurry} (sparse) & \cellcolor[RGB]{221,233,206}0.159 & \cellcolor[RGB]{221,233,206}0.851 & \cellcolor[RGB]{221,233,206}0.750 & \cellcolor[RGB]{221,233,206}0.081 & \cellcolor[RGB]{206,227,197}0.925 & \cellcolor[RGB]{243,242,220}0.381 & \cellcolor[RGB]{206,227,197}0.118 & \cellcolor[RGB]{206,227,197}0.845 & \cellcolor[RGB]{206,227,197}0.551 & \cellcolor[RGB]{147,204,159}\underline{8.3} & \cellcolor[RGB]{234,141,135}61815.7 \\
     & Blurry-Edges~\cite{xu2025blurry} (dense) & \cellcolor[RGB]{234,141,135}0.343 & \cellcolor[RGB]{246,219,203}0.701 & \cellcolor[RGB]{244,206,191}1.181 & \cellcolor[RGB]{238,167,158}0.176 & \cellcolor[RGB]{242,193,180}0.789 & \cellcolor[RGB]{242,193,180}0.632 & \cellcolor[RGB]{240,180,169}0.276 & \cellcolor[RGB]{242,193,180}0.677 & \cellcolor[RGB]{244,206,191}0.833 & \cellcolor[RGB]{221,233,206}39.4 & \cellcolor[RGB]{232,128,124}62445.6 \\
     & FOSSA~\cite{zuo2026zero} (ViT-S) & \cellcolor[RGB]{191,221,187}0.091 & \cellcolor[RGB]{191,221,187}0.924 & \cellcolor[RGB]{191,221,187}0.572 & \cellcolor[RGB]{177,216,178}0.057 & \cellcolor[RGB]{191,221,187}0.982 & \cellcolor[RGB]{177,216,178}0.260 & \cellcolor[RGB]{177,216,178}0.103 & \cellcolor[RGB]{191,221,187}0.881 & \cellcolor[RGB]{191,221,187}0.496 & \cellcolor[RGB]{243,242,220}42.5 & \cellcolor[RGB]{248,232,214}63.1 \\
     & FOSSA~\cite{zuo2026zero} (ViT-B) & \cellcolor[RGB]{162,210,168}0.085 & \cellcolor[RGB]{162,210,168}0.948 & \cellcolor[RGB]{177,216,178}0.544 & \cellcolor[RGB]{191,221,187}0.062 & \cellcolor[RGB]{177,216,178}0.986 & \cellcolor[RGB]{206,227,197}0.292 & \cellcolor[RGB]{155,207,164}0.102 & \cellcolor[RGB]{147,204,159}0.906 & \cellcolor[RGB]{177,216,178}0.489 & \cellcolor[RGB]{246,219,203}168.4 & \cellcolor[RGB]{244,206,191}168.1 \\
     & FOSSA~\cite{zuo2026zero} (2-stack, ViT-S) & \cellcolor[RGB]{147,204,159}0.063 & \cellcolor[RGB]{147,204,159}0.957 & \cellcolor[RGB]{162,210,168}0.431 & \cellcolor[RGB]{147,204,159}\underline{0.030} & \cellcolor[RGB]{125,195,145}\textbf{0.998} & \cellcolor[RGB]{147,204,159}0.130 & \cellcolor[RGB]{155,207,164}0.102 & \cellcolor[RGB]{162,210,168}0.903 & \cellcolor[RGB]{162,210,168}0.426 & \cellcolor[RGB]{243,242,220}42.5 & \cellcolor[RGB]{191,221,187}35.3 \\
     & \textbf{Ours (ViT-S)} & \cellcolor[RGB]{133,198,149}\underline{0.046} & \cellcolor[RGB]{133,198,149}\underline{0.969} & \cellcolor[RGB]{133,198,149}\underline{0.271} & \cellcolor[RGB]{125,195,145}\textbf{0.022} & \cellcolor[RGB]{125,195,145}\textbf{0.998} & \cellcolor[RGB]{118,192,140}\textbf{0.089} & \cellcolor[RGB]{118,192,140}\textbf{0.052} & \cellcolor[RGB]{118,192,140}\textbf{0.975} & \cellcolor[RGB]{118,192,140}\textbf{0.215} & \cellcolor[RGB]{206,227,197}32.0 & \cellcolor[RGB]{177,216,178}32.4 \\
     & \textbf{Ours (ViT-Tiny)} & \cellcolor[RGB]{118,192,140}\textbf{0.038} & \cellcolor[RGB]{118,192,140}\textbf{0.972} & \cellcolor[RGB]{118,192,140}\textbf{0.198} & \cellcolor[RGB]{125,195,145}\textbf{0.022} & \cellcolor[RGB]{147,204,159}\underline{0.996} & \cellcolor[RGB]{133,198,149}\underline{0.090} & \cellcolor[RGB]{133,198,149}\underline{0.058} & \cellcolor[RGB]{133,198,149}\underline{0.970} & \cellcolor[RGB]{133,198,149}\underline{0.229} & \cellcolor[RGB]{162,210,168}23.6 & \cellcolor[RGB]{162,210,168}27.3 \\
    \bottomrule
  \end{tabular}%
\end{table*}

\begin{figure*}[t]
    \centering
    \includegraphics[width=0.9\linewidth]{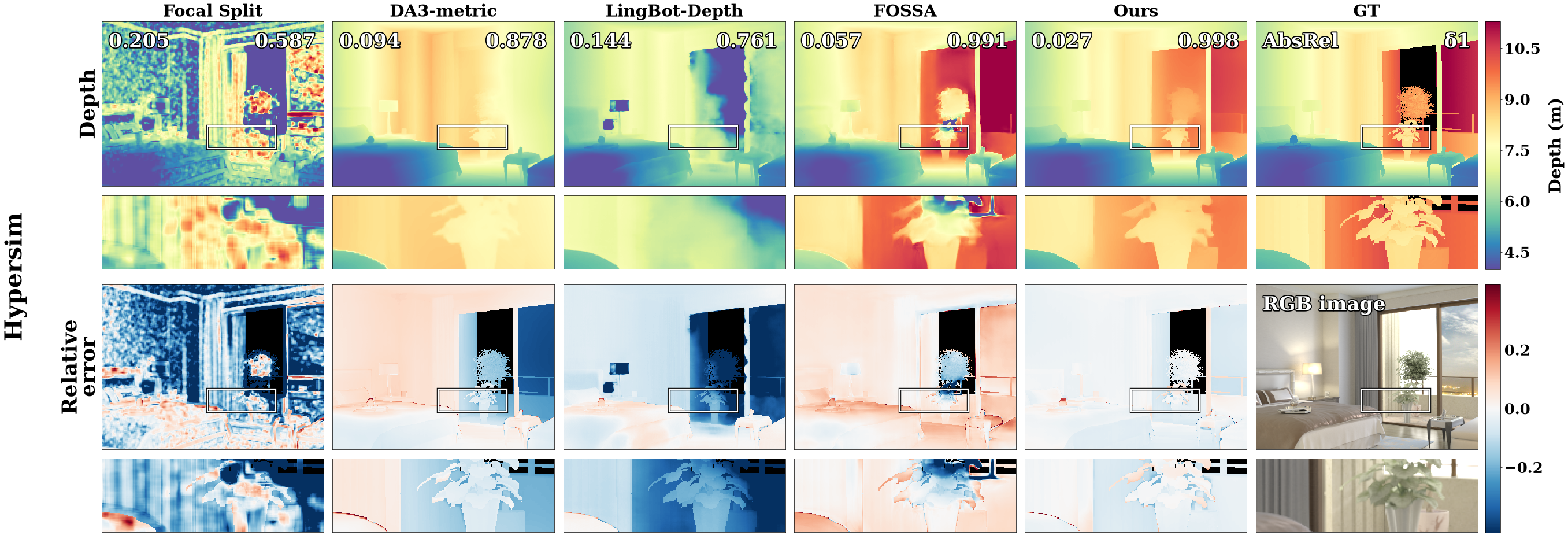}
    \includegraphics[width=0.9\linewidth]{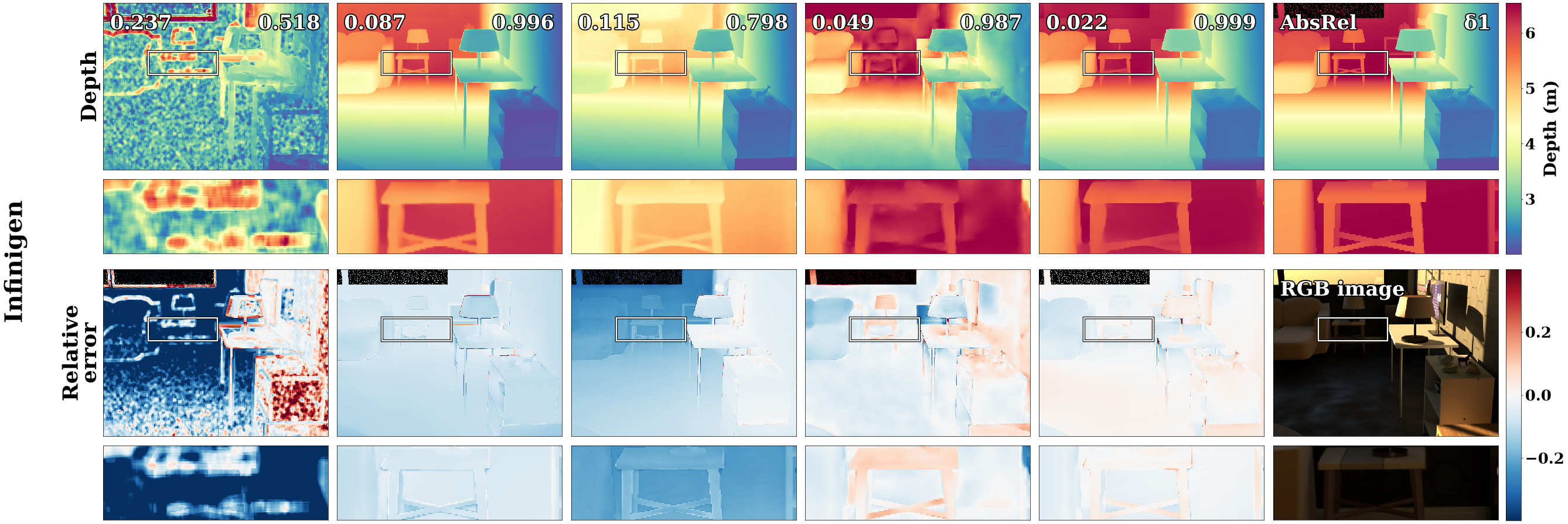}
    \includegraphics[width=0.9\linewidth]{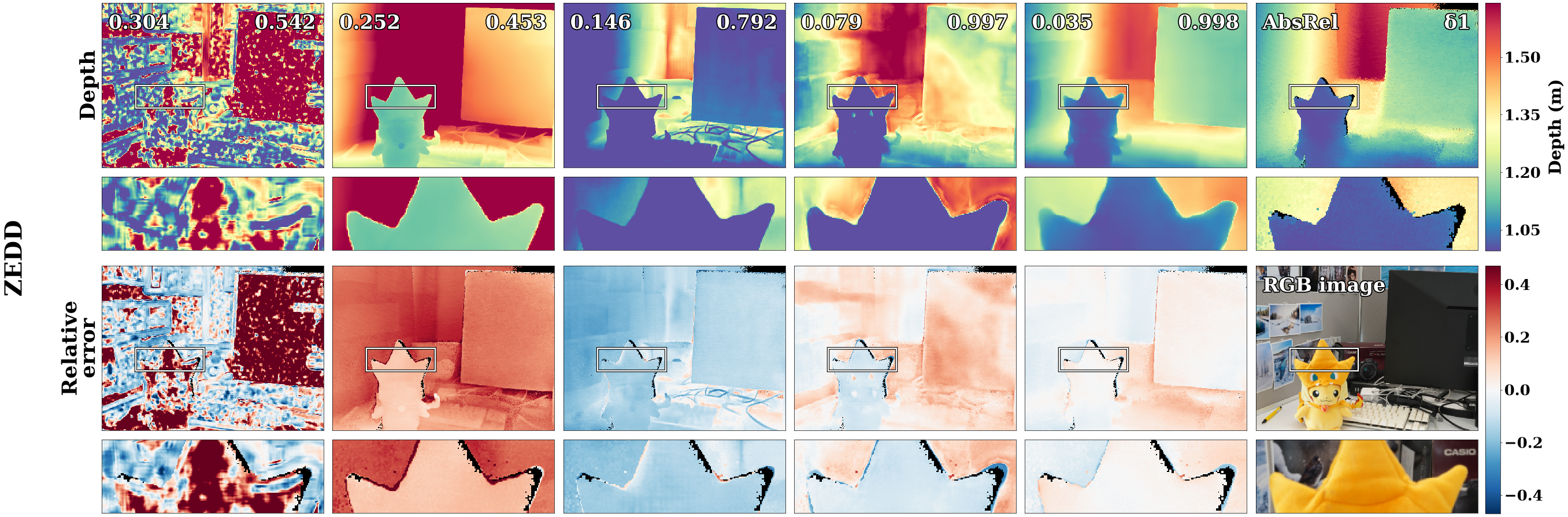}
    \caption{
      \textbf{Qualitative results} on Hypersim~\cite{roberts2021hypersim}, Infinigen~\cite{raistrick2024infinigen}, and ZEDD~\cite{zuo2026zero}.
      Our method shows accurate depth in challenging cases such as small plants (Hypersim), dim regions with low contrast (Infinigen), and real-world data (ZEDD).
    }
    \label{fig:results}
\end{figure*}

\vspace{-1.4mm}
\section{Experiments}
\label{sec:exp}

\vspace{-1mm}
\subsection{Datasets and simulations}
\label{sec:data}

\vspace{-1mm}
We train on the synthetic RGB-D dataset Hypersim~\cite{roberts2021hypersim} (see~\cref{sec:training}) and evaluate on 200 Hypersim~\cite{roberts2021hypersim} images not seen during training, 100 synthetic images simulated using Infinigen~\cite{raistrick2024infinigen}, and 50 real-world images from the ZEDD~\cite{zuo2026zero} validation set with LiDAR ground-truth depth.
We use absolute relative error (AbsRel), $\delta_1$, and mean absolute error (MAE) as depth metrics. 
We also report model size and inference time as efficiency metrics.
All methods are evaluated and timed on $672\times504$ images using a single NVIDIA A6000 GPU.

\vspace{-1mm}
\subsection{Training}
\label{sec:training}

We train our model using scenes from Hypersim~\cite{roberts2021hypersim} and leverage the efficient CUDA kernel in~\cite{zuo2026zero} to render the defocused image pair on the fly during training. Note that our spatially varying convolution approach is computationally cheaper but less accurate than full ray tracing, particularly at depth edges; we demonstrate empirically that its fidelity is sufficient for good real-world performance. For more details on training data rendering, see~\cref{app:training}.

To increase the model's ability to generalize across different optical settings, we render training frame pairs according to 24 optical setups by varying the focal length $f$, aperture diameter $A$, and focal distances $u_0,u_1$. 
These parameters are selected to produce different working ranges that are larger than 7\,m. 
For each optical setup, Focal Split parameters in~\cref{eq:vw,eq:least-square} are calibrated using synthetic textured planes. Randomizing across optical setups means that image pairs change from epoch to epoch. See~\cref{app:calibration} for full details. 

We initialize all modules inherited from DAv2 (green in~\cref{fig:pipeline}) with pretrained weights and zero-initialize the last layer of all new modules (purple), so that at initialization the network is the pretrained DAv2-Tiny applied to the pair.
We supervise the model with a combination of the scale-invariant log loss~\cite{eigen2014depth} and a multi-scale gradient matching loss~\cite{ranftl2022towards}: 
\begin{equation}
    \mathcal{L} = 0.1\,\mathcal{L}_{\text{SiLog}} + \mathcal{L}_{\text{grad}}.
\end{equation}
We train for 40 epochs with the AdamW optimizer~\cite{loshchilov2019decoupled}, a batch size of $32$, a base learning rate of $1\times 10^{-5}$ ($0.5\times$ for the ViT and the frame-pair attention modules, $10\times$ for the encoders and the optics MLP), and a weight decay of $0.01$.

\vspace{-1mm}
\subsection{Baselines}
\label{sec:baseline}

We compare $\mathbf{D^4}$ with three types of methods: monocular methods~\cite{piccinelli2025unidepthv2,piccinelli2025unik3d,yang2024dav2,lin2026dav3,kong2026moge3}, depth-refinement methods that use the metric depth from Focal Split as an anchor~\cite{lin2025prompting,viola2025marigold,zuo2025omni,wangdepth2026,tan2026masked}, and defocus-based methods~\cite{luo2025focal,xu2025blurry,zuo2026zero}. All methods are evaluated with their officially released pretrained weights, with two exceptions. Because Blurry-Edges~\cite{xu2025blurry} is originally trained for photon-limited settings, we fine-tune it on our data, along with its U-Net for post-processed dense depth (details in~\cref{app:baselines}). Although FOSSA~\cite{zuo2026zero} is originally trained on 5-image focal stacks, we also fine-tune a variant to predict depth from the defocused image pair for a more direct comparison (FOSSA (2-stack)). We also report sparsified depth from Focal Split~\cite{luo2025focal} and Blurry-Edges~\cite{xu2025blurry}, and compute their metrics only on pixels with depth predictions.

\begin{figure}[t]
    \centering
    \includegraphics[width=0.91\linewidth]{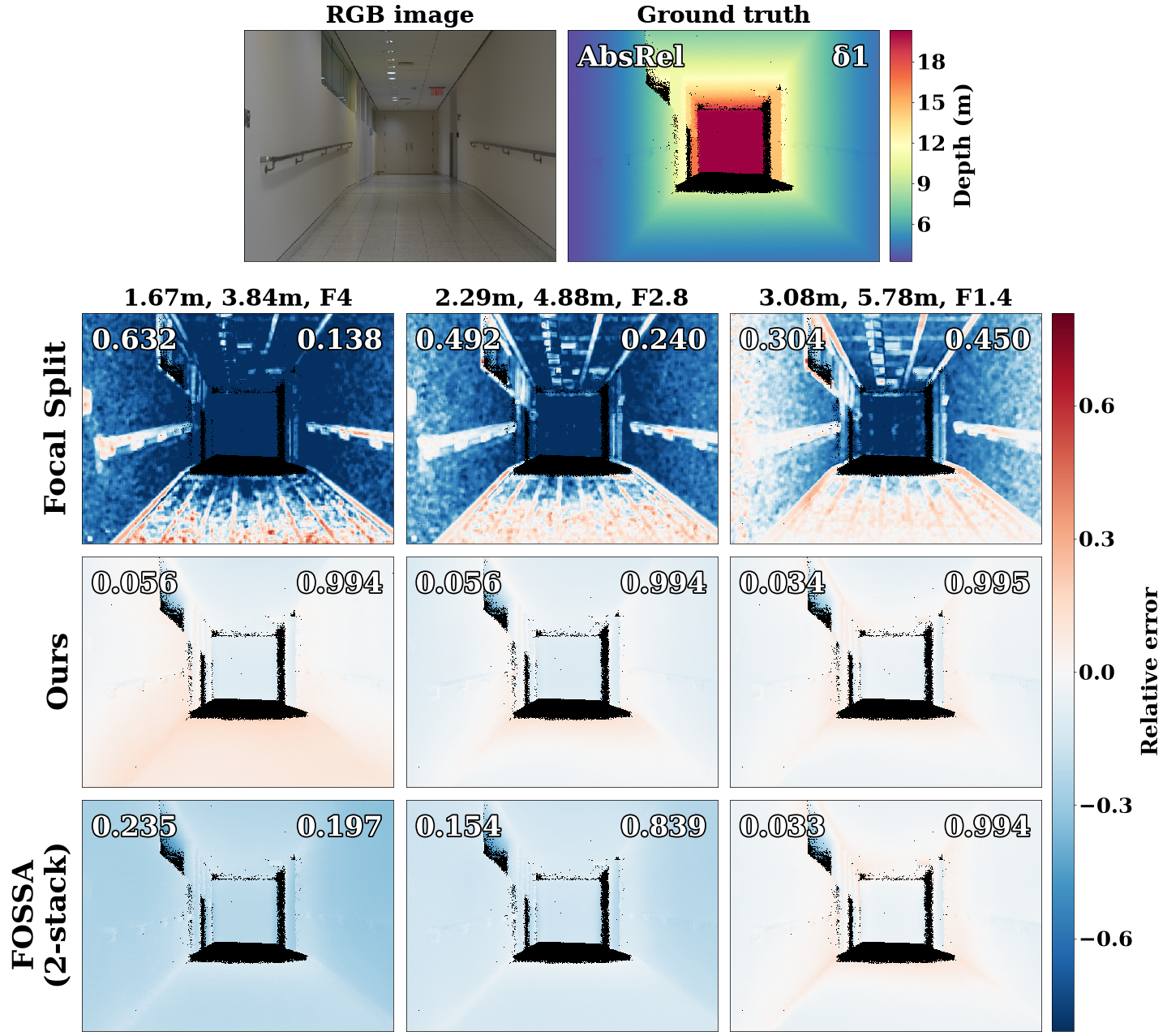}
    \caption{
        \textbf{Depth errors with varying optical parameters} on a ZEDD~\cite{zuo2026zero} validation scene.
        Our method is more robust to variations in per-capture in-focus distances and F-numbers (listed above each column).
        See the extended version in~\cref{app:ablation}.
    }
    \label{fig:ablation_optics}
\end{figure}

\vspace{-1mm}
\subsection{Results}
\label{sec:results}

\vspace{-1mm}
\paragraph{Results on simulated data}

Many methods, including ours, include Hypersim as training data, so Hypersim can be broadly interpreted as an in-domain test, while Infinigen is an out-of-domain generalization test for all methods.
We show in~\cref{tab:results} that our method produces SOTA results on both synthetic datasets with high efficiency, with more detailed results in~\cref{fig:quant,fig:results,app:results}. %
In~\cref{fig:quant}a,b, we quantify performance across the depth range for representative methods selected in~\cref{fig:teaser}, and show that our method produces the lowest depth error across the tested depth range, with 98.47\% of pixels within 10\% relative error. \cref{fig:results} shows qualitative examples across the three datasets.
Monocular depth models like DA3 produce fine details but suffer from scale ambiguity, which leads to high depth errors. 
Depth refinement methods estimate the correct metric scale but lose details and produce artifacts due to their inability to handle DfDD's noisy depth maps.
Focal Split is fully analytical and efficient but has large depth errors, especially in textureless regions.
FOSSA also produces competitive results but is more computationally expensive due to its heavy use of temporal modules, and it still loses fine details. Perhaps surprisingly, we find that the fine-tuned 2-image FOSSA slightly outperforms the default 5-image version with both ViT-S and ViT-B backbones, on nearly all metrics. 
In contrast to the baselines, $\mathbf{D^4}$ preserves fine details such as plants and furniture, is robust to poorly illuminated scenes, and shows very high accuracy both in- and out-of-domain.
This evidence shows that our method effectively integrates DfDD's physics-based measurements with a lightweight depth prior, achieving high fidelity while maintaining efficiency.

\vspace{-2.4mm}
\paragraph{Results on ZEDD}

Our SOTA accuracy holds when applied to real-world data (\cref{fig:teaser}b, \cref{tab:results}, \cref{fig:results}). ZEDD provides 45 images per scene (9 focal distances $\times$ 5 F-numbers), with 50 validation scenes and 50 test scenes with held-out ground truth. We provide the monocular methods with a single all-in-focus image (3.16\,m, F16), the depth refinement methods with the same image and the Focal Split output sparsified to 20\% density, and FOSSA with 5 images as reported in~\cite{zuo2026zero}. Focal Split, Blurry-Edges, fine-tuned FOSSA (2-stack), and $\mathbf{D^4}$ all receive the image pair with focal distances 2.29\,m and 4.88\,m at F2.8. Note that ZEDD only provides ISP-processed images, while our DfDD depth needs RAW images. We undo the nonlinear tone mapping via the inverse sRGB function to obtain linear light intensity values of the ZEDD images before feeding them into the DfDD computations (see details in~\cref{app:zedd}).

\vspace{-0.5mm}
We report metrics on the 50 ZEDD validation images with ground truth and include the current ZEDD leaderboard in~\cref{app:leaderboard}, showing that our method achieves top performance. Note that because the depth refinement methods were not designed to handle the low-quality Focal Split inputs, we have refrained from submitting these results to a public leaderboard. As on the synthetic data and the ZEDD validation set, the ZEDD test set shows that we outperform all other entries~\cite{yang2022deep,si2023fully,yang2024dav2,wang2025moge2,bochkovskii2025depthpro,lin2026dav3,zuo2026zero,piccinelli2025unidepthv2,ganj2025hybriddepth,hu2024metric3d}.

\cref{fig:ablation_optics} shows a particularly informative qualitative result, using a scene with a very deep hallway (3--20\,m) across three selections of focal distances. The physics-only Focal Split is accurate only near the focal distances, which our network is able to extend through the scene, outperforming the existing SOTA (FOSSA) for near focal distances.

\vspace{-2.4mm}
\paragraph{Resource--performance trade-offs} 
\cref{fig:teaser}b places $\mathbf{D^4}$ alone in the lower-left corner of the AbsRel--time plane on ZEDD. Using a DAv2-Tiny backbone, it is faster than every learned baseline except the smallest monocular networks (AbsRel at least 5.4$\times$ worse), while the depth-refinement methods are up to 500$\times$ slower and far less accurate, and FOSSA takes longer on two images than our ViT-S does with half the AbsRel. Only the network-free Focal Split is faster, at a fraction of our accuracy and density. Inference time and model sizes of all methods are listed in~\cref{tab:results}.

\subsection{Ablation studies}
\label{sec:ablation}

\begin{figure}
    \centering
    \includegraphics[width=\linewidth]{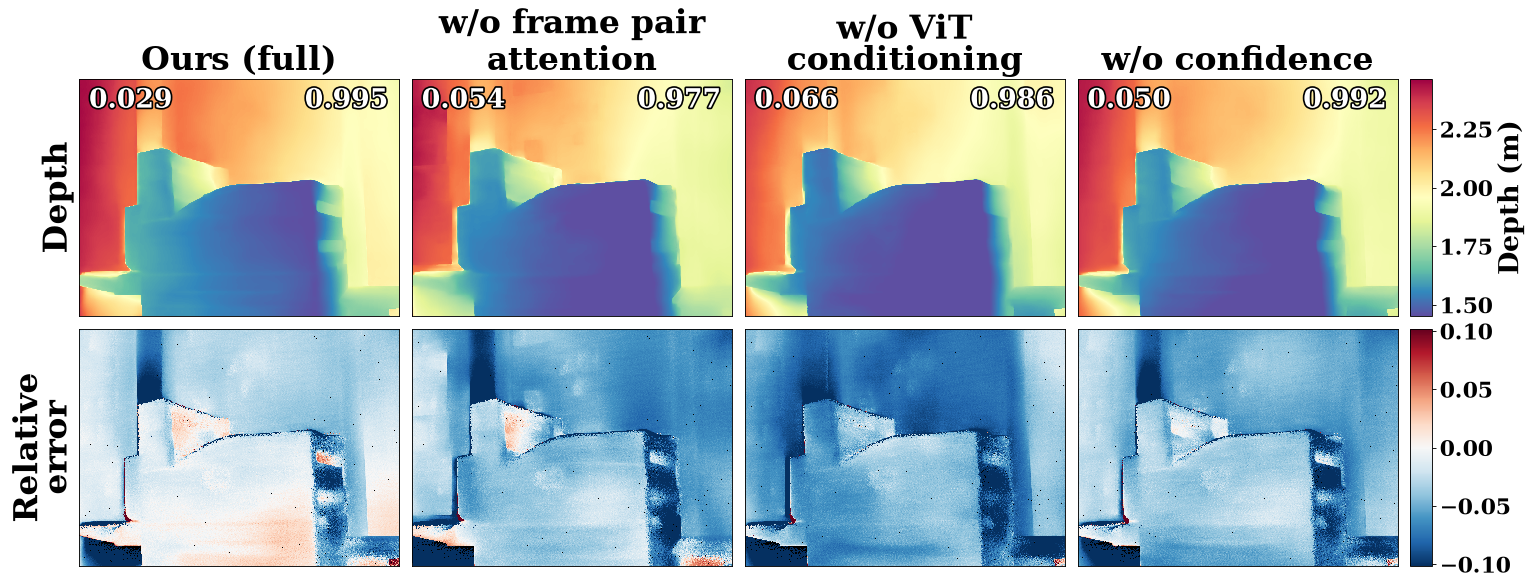}
    \caption{
        \textbf{Visual samples for the ablation studies,} on the scene from~\cref{fig:teaser}. All variations are shown in~\cref{app:ablation}; note that training on a single optical setup causes significantly larger errors than all other ablations.
    }
    \label{fig:ablation}
\end{figure}

\vspace{-1mm}
\paragraph{Network modules}
\cref{tab:ablation} and~\cref{fig:quant} show that ViT conditioning and frame-pair attention make the largest contributions to real-world accuracy among the network modules. The frame-pair attention blocks exchange local blur information between the image pair, with DfDD-derived signed blur radii and optical embeddings conditioning these interactions (\cref{fig:pipeline}). %
Omitting blur-size conversion also increases AbsRel by 9\%, supporting the use of an image-specific representation of the defocus signal. Prompting the depth decoder has a smaller effect. %
\cref{fig:ablation} illustrates these differences, particularly the pronounced depth bias when ViT conditioning is removed. See more results in~\cref{app:ablation}.

\vspace{-2.2mm}
\paragraph{Confidence conditioning}
Confidence conditioning enables the network to use dense DfDD measurements while reducing the influence of unreliable pixels. In both the blur-size encoder and the DPT prompt encoder, normalized convolutions weight measurements by confidence and propagate that confidence through the encoding layers (\cref{fig:pipeline}). 
In~\cref{tab:ablation} and~\cref{fig:ablation}, we show that removing confidence leads to increased error, particularly on flat surfaces where DfDD is not accurate.
The proposed normalized-residual confidence further improves performance: compared with the variant that uses SpiderCam's $C = |\mathbf{W}^{\top}\mathbf{V}|$ (ours w/o $1/r$ confidence), it reduces MAE by 20\%. %

\vspace{-2.2mm}
\paragraph{Randomized DfDD optics}
We find that training with a single optical setup and testing on out-of-distribution cameras leads to far larger errors than any other ablation. ZEDD AbsRel grows twelvefold (\cref{tab:ablation}). AbsRel also grows 5.6$\times$ on Hypersim and 12$\times$ on Infinigen (\cref{app:ablation}). Moreover, the scene in~\cref{fig:ablation_optics} collapses because the network overfits to a single blur-to-depth mapping. Randomizing the optics during training (\cref{sec:training}) resolves this failure, yielding consistent reconstructions across varying focal distances and F-numbers, whereas Focal Split and FOSSA degrade as the aperture narrows (\cref{fig:ablation_optics}; extended in~\cref{app:ablation}).

\begin{table}[t]
  \centering
  \caption{
    \textbf{Ablation studies}, retrained on Hypersim and tested on 50 ZEDD~\cite{zuo2026zero} validation images.
    See~\cref{app:ablation} in the supplement for the ablation results on all three datasets.
  }
  \label{tab:ablation}
  \footnotesize
  \setlength{\tabcolsep}{2.5pt}
  \resizebox{\linewidth}{!}{%
  \begin{tabular}{l ccc cc}
    \toprule
    \multirow{2}{*}{\bf Method}
    & \multicolumn{3}{c}{\bf ZEDD (50)}
    & \multirow{2}{*}{\bf \shortstack{Size\\(M)}}
    & \multirow{2}{*}{\bf \shortstack{Time\\(ms)}} \\
    \cmidrule(lr){2-4}
    & \textbf{AbsRel} $\downarrow$ & $\boldsymbol{\delta_1}$ $\uparrow$ & \textbf{MAE (m)} $\downarrow$ & & \\
    \midrule
    Ours (w/o frame-pair attention) & \cellcolor[RGB]{242,195,182}0.068 & \cellcolor[RGB]{250,245,225}0.954 & \cellcolor[RGB]{193,222,189}0.254 & \cellcolor[RGB]{118,192,140}\textbf{18.4} & \cellcolor[RGB]{118,192,140}\textbf{22.7} \\
    Ours (w/o ViT conditioning) & \cellcolor[RGB]{237,161,153}0.080 & \cellcolor[RGB]{237,161,153}0.934 & \cellcolor[RGB]{237,161,153}0.373 & \cellcolor[RGB]{156,207,164}\underline{22.8} & \cellcolor[RGB]{156,207,164}\underline{24.5} \\
    Ours (w/o DPT prompts) & \cellcolor[RGB]{193,222,189}\underline{0.059} & \cellcolor[RGB]{193,222,189}0.961 & \cellcolor[RGB]{118,192,140}\textbf{0.226} & \cellcolor[RGB]{193,222,189}23.3 & \cellcolor[RGB]{231,237,213}26.4 \\
    Ours (w/o blur size conversion) & \cellcolor[RGB]{247,228,211}0.063 & \cellcolor[RGB]{156,207,164}\underline{0.963} & \cellcolor[RGB]{231,237,213}0.255 & \cellcolor[RGB]{242,195,182}23.6 & \cellcolor[RGB]{245,212,196}27.3 \\
    Ours (w/o confidence) & \cellcolor[RGB]{231,237,213}0.062 & \cellcolor[RGB]{242,195,182}0.947 & \cellcolor[RGB]{242,195,182}0.313 & \cellcolor[RGB]{242,195,182}23.6 & \cellcolor[RGB]{237,161,153}27.4 \\
    Ours (w/o $1/r$ confidence) & \cellcolor[RGB]{137,200,152}\textbf{0.058} & \cellcolor[RGB]{250,245,225}0.954 & \cellcolor[RGB]{247,228,211}0.288 & \cellcolor[RGB]{242,195,182}23.6 & \cellcolor[RGB]{193,222,189}26.3 \\
    Ours (w/o randomized optics) & \cellcolor[RGB]{232,128,124}0.716 & \cellcolor[RGB]{232,128,124}0.025 & \cellcolor[RGB]{232,128,124}2.111 & \cellcolor[RGB]{242,195,182}23.6 & \cellcolor[RGB]{232,128,124}27.5 \\
    \midrule
    \textbf{Ours (ViT-Tiny)} & \cellcolor[RGB]{137,200,152}\textbf{0.058} & \cellcolor[RGB]{118,192,140}\textbf{0.970} & \cellcolor[RGB]{156,207,164}\underline{0.229} & \cellcolor[RGB]{242,195,182}23.6 & \cellcolor[RGB]{245,212,196}27.3 \\
    \bottomrule
  \end{tabular}%
  }
\end{table}

\vspace{-1mm}
\section{Conclusion}
\label{sec:conclusion}

\vspace{-1mm}
We introduce {\em $\mathbf{D^4}$}, a novel two-frame depth prediction method that produces accurate and dense metric depth by leveraging a highly efficient physics-based initialization and a lightweight depth prior network.
Our method introduces a novel sparsification metric and densification architecture, shows strong zero-shot generalization to real data, and is Pareto optimal in the resource--performance trade-off space. %
Our method can also be interpreted from an inverse problem perspective~\cite{yanny2022deep}, where DfDD serves as a cheap, physics-based pseudo-inverse and the network post-processes the physics-based outputs using a pretrained prior.

Despite its SOTA performance and high efficiency, we note that our method relies on defocus cues, which limits its performance in scenes lacking any texture cues or with large depth ranges.
Such a physical limitation could potentially be addressed by projecting texture onto the scene or by optical systems with adjustable focal distances (\eg, a tunable lens as in~\cite{guo2017focal}).
Other future directions include extending our framework to incorporate recent progress in video streaming depth prediction~\cite{chou2025flashdepth}, latency reduction with pruning and quantization~\cite{shen2025quartdepth}, and edge-capable DfDD systems~\cite{ferreira2026spidercam}.%
\section*{Acknowledgements}
\label{sec:acknowledgements}

We gratefully acknowledge the support of the NSF-Simons AI-Institute for the Sky (SkAI) via grants NSF AST-2421845 and Simons Foundation MPS-AI-00010513.
Praneeth Chakravarthula is supported by a DARPA Disruptive Idea Award seed grant on neuro-symbolic systems.
Qi Guo is supported by the National Science Foundation (NSF) under grants No. 2431505 and 2544069.
The authors would like to thank Yiming Zuo for help with the ZEDD data, Wei Xu for help with the Blurry-Edges evaluation, and Haiqian Han for helpful discussions.
{
    \small
    \bibliographystyle{ieeenat_fullname}
    \bibliography{main}

\begin{thebibliography}{57}
\providecommand{\natexlab}[1]{#1}
\providecommand{\url}[1]{\texttt{#1}}
\expandafter\ifx\csname urlstyle\endcsname\relax
  \providecommand{\doi}[1]{doi: #1}\else
  \providecommand{\doi}{doi: \begingroup \urlstyle{rm}\Url}\fi

\bibitem[Alexander(2019)]{alexander2019theory}
Emma Alexander.
\newblock \emph{A Theory of Depth from Differential Defocus}.
\newblock PhD thesis, Harvard University, 2019.

\bibitem[Alexander et~al.(2016)Alexander, Guo, Koppal, Gortler, and
  Zickler]{alexander2016focal}
Emma Alexander, Qi Guo, Sanjeev Koppal, Steven Gortler, and Todd Zickler.
\newblock {Focal Flow}: Measuring distance and velocity with defocus and
  differential motion.
\newblock In \emph{ECCV}, pages 667--682, 2016.

\bibitem[Baek et~al.(2021)Baek, Ikoma, Jeon, Li, Heidrich, Wetzstein, and
  Kim]{baek2021single}
Seung-Hwan Baek, Hayato Ikoma, Daniel~S Jeon, Yuqi Li, Wolfgang Heidrich,
  Gordon Wetzstein, and Min~H Kim.
\newblock Single-shot hyperspectral-depth imaging with learned diffractive
  optics.
\newblock In \emph{2021 IEEE/CVF International Conference on Computer Vision
  (ICCV)}, pages 2631--2640. IEEE, 2021.

\bibitem[Bhat et~al.(2023)Bhat, Birkl, Wofk, Wonka, and
  M{\"u}ller]{bhat2023zoedepth}
Shariq~Farooq Bhat, Reiner Birkl, Diana Wofk, Peter Wonka, and Matthias
  M{\"u}ller.
\newblock {ZoeDepth}: Zero-shot transfer by combining relative and metric
  depth.
\newblock \emph{arXiv preprint arXiv:2302.12288}, 2023.

\bibitem[Bochkovskii et~al.(2025)Bochkovskii, Delaunoy, Germain, Santos, Zhou,
  Richter, and Koltun]{bochkovskii2025depthpro}
Aleksei Bochkovskii, Ama{\"e}l Delaunoy, Hugo Germain, Marcel Santos, Yichao
  Zhou, Stephan~R. Richter, and Vladlen Koltun.
\newblock {Depth Pro}: Sharp monocular metric depth in less than a second.
\newblock In \emph{ICLR}, 2025.

\bibitem[Caron et~al.(2021)Caron, Touvron, Misra, J{\'e}gou, Mairal,
  Bojanowski, and Joulin]{caron2021emerging}
Mathilde Caron, Hugo Touvron, Ishan Misra, Herv{\'e} J{\'e}gou, Julien Mairal,
  Piotr Bojanowski, and Armand Joulin.
\newblock Emerging properties in self-supervised vision transformers.
\newblock In \emph{ICCV}, pages 9650--9660, 2021.

\bibitem[Chen et~al.(2025)Chen, Guo, Zhu, Zhang, Huang, Feng, and
  Kang]{chen2025video}
Sili Chen, Hengkai Guo, Shengnan Zhu, Feihu Zhang, Zilong Huang, Jiashi Feng,
  and Bingyi Kang.
\newblock Video depth anything: Consistent depth estimation for super-long
  videos.
\newblock In \emph{2025 IEEE/CVF Conference on Computer Vision and Pattern
  Recognition (CVPR)}, pages 22831--22840. IEEE, 2025.

\bibitem[Chou et~al.(2025)Chou, Xian, Yang, Abdelfattah, Hariharan, Snavely,
  Yu, and Debevec]{chou2025flashdepth}
Gene Chou, Wenqi Xian, Guandao Yang, Mohamed Abdelfattah, Bharath Hariharan,
  Noah Snavely, Ning Yu, and Paul Debevec.
\newblock Flashdepth: Real-time streaming video depth estimation at 2k
  resolution.
\newblock In \emph{2025 IEEE/CVF International Conference on Computer Vision
  (ICCV)}, pages 9638--9648. IEEE, 2025.

\bibitem[Eigen et~al.(2014)Eigen, Puhrsch, and Fergus]{eigen2014depth}
David Eigen, Christian Puhrsch, and Rob Fergus.
\newblock Depth map prediction from a single image using a multi-scale deep
  network.
\newblock In \emph{NeurIPS}, pages 2366--2374, 2014.

\bibitem[Eldesokey et~al.(2020)Eldesokey, Felsberg, and
  Khan]{eldesokey2020confidence}
Abdelrahman Eldesokey, Michael Felsberg, and Fahad~Shahbaz Khan.
\newblock Confidence propagation through {CNNs} for guided sparse depth
  regression.
\newblock \emph{IEEE TPAMI}, 42\penalty0 (10):\penalty0 2423--2436, 2020.

\bibitem[Fanioudakis(2026)]{fanioudakis2026dav2tiny}
Petros Fanioudakis.
\newblock {Depth Anything V2 Tiny}.
\newblock \url{https://huggingface.co/Petrouil/Depth-Anything-V2-Tiny-hf},
  2026.
\newblock Hugging Face model repository.

\bibitem[Farid and Simoncelli(1998)]{farid1998range}
Hany Farid and Eero~P. Simoncelli.
\newblock Range estimation by optical differentiation.
\newblock \emph{Journal of the Optical Society of America A}, 15\penalty0
  (7):\penalty0 1777--1786, 1998.

\bibitem[Ferreira et~al.(2026)Ferreira, Li, Mamish, Hester, Sangar, Guo, and
  Alexander]{ferreira2026spidercam}
Marcos~A. Ferreira, Tianao Li, John Mamish, Josiah Hester, Yaman Sangar, Qi
  Guo, and Emma Alexander.
\newblock {SpiderCam}: Low-power snapshot depth from differential defocus.
\newblock In \emph{CVPR}, pages 41699--41709, 2026.

\bibitem[Ganj et~al.(2025)Ganj, Su, and Guo]{ganj2025hybriddepth}
Ashkan Ganj, Hang Su, and Tian Guo.
\newblock {HybridDepth}: Robust metric depth fusion by leveraging depth from
  focus and single-image priors.
\newblock In \emph{IEEE/CVF Winter Conf. Appl. Comput. Vis.}, pages 973--982,
  2025.

\bibitem[Guo et~al.(2017)Guo, Alexander, and Zickler]{guo2017focal}
Qi Guo, Emma Alexander, and Todd Zickler.
\newblock {Focal Track}: Depth and accommodation with oscillating lens
  deformation.
\newblock In \emph{ICCV}, pages 966--974, 2017.

\bibitem[Guo et~al.(2019)Guo, Shi, Huang, Alexander, Qiu, Capasso, and
  Zickler]{guo2019compact}
Qi Guo, Zhujun Shi, Yao-Wei Huang, Emma Alexander, Cheng-Wei Qiu, Federico
  Capasso, and Todd Zickler.
\newblock Compact single-shot metalens depth sensors inspired by eyes of
  jumping spiders.
\newblock \emph{Proceedings of the National Academy of Sciences}, 116\penalty0
  (46):\penalty0 22959--22965, 2019.

\bibitem[Hu et~al.(2024)Hu, Yin, Zhang, Cai, Long, Chen, Wang, Yu, Shen, and
  Shen]{hu2024metric3d}
Mu Hu, Wei Yin, Chi Zhang, Zhipeng Cai, Xiaoxiao Long, Hao Chen, Kaixuan Wang,
  Gang Yu, Chunhua Shen, and Shaojie Shen.
\newblock {Metric3D v2}: A versatile monocular geometric foundation model for
  zero-shot metric depth and surface normal estimation.
\newblock \emph{IEEE TPAMI}, 46\penalty0 (12):\penalty0 10579--10596, 2024.

\bibitem[Ikoma et~al.(2021)Ikoma, Nguyen, Metzler, Peng, and
  Wetzstein]{ikoma2021depth}
Hayato Ikoma, Cindy~M Nguyen, Christopher~A Metzler, Yifan Peng, and Gordon
  Wetzstein.
\newblock Depth from defocus with learned optics for imaging and
  occlusion-aware depth estimation.
\newblock In \emph{2021 IEEE International Conference on Computational
  Photography (ICCP)}, pages 1--12. IEEE, 2021.

\bibitem[Ke et~al.(2024)Ke, Obukhov, Huang, Metzger, Daudt, and
  Schindler]{ke2024repurposing}
Bingxin Ke, Anton Obukhov, Shengyu Huang, Nando Metzger, Rodrigo~Caye Daudt,
  and Konrad Schindler.
\newblock Repurposing diffusion-based image generators for monocular depth
  estimation.
\newblock In \emph{CVPR}, pages 9492--9502, 2024.

\bibitem[Kong et~al.(2026)Kong, Li, Wang, Xu, Yao, Xiang, and
  Yang]{kong2026moge3}
Lingyu Kong, Ruicheng Li, Ruicheng Wang, Sicheng Xu, Chengtang Yao, Jianfeng
  Xiang, and Jiaolong Yang.
\newblock {MoGe-3}: Fine-detail monocular geometry estimation with self-guided
  sparse volumetric refinement.
\newblock \emph{arXiv preprint arXiv:2607.17967}, 2026.

\bibitem[Li et~al.(2025)Li, Dai, Li, Chakravarthula, Sun, Chen, and
  Chen]{li2025robust}
Jiaheng Li, Qiyu Dai, Lihan Li, Praneeth Chakravarthula, He Sun, Baoquan Chen,
  and Wenzheng Chen.
\newblock Robust single-shot structured light 3d imaging via neural feature
  decoding.
\newblock In \emph{Proceedings of the SIGGRAPH Asia 2025 Conference Papers},
  pages 1--11, 2025.

\bibitem[Lin et~al.(2025)Lin, Peng, Chen, Peng, Sun, Liu, Bao, Feng, Zhou, and
  Kang]{lin2025prompting}
Haotong Lin, Sida Peng, Jingxiao Chen, Songyou Peng, Jiaming Sun, Minghuan Liu,
  Hujun Bao, Jiashi Feng, Xiaowei Zhou, and Bingyi Kang.
\newblock Prompting {Depth Anything} for {4K} resolution accurate metric depth
  estimation.
\newblock In \emph{CVPR}, pages 17070--17080, 2025.

\bibitem[Lin et~al.(2026)Lin, Chen, Liew, Chen, Li, Zhao, Peng, Guo, Zhou, Shi,
  Feng, and Kang]{lin2026dav3}
Haotong Lin, Sili Chen, Jun~Hao Liew, Donny~Y. Chen, Zhenyu Li, Yang Zhao, Sida
  Peng, Hengkai Guo, Xiaowei Zhou, Guang Shi, Jiashi Feng, and Bingyi Kang.
\newblock {Depth Anything 3}: Recovering the visual space from any views.
\newblock In \emph{ICLR}, 2026.

\bibitem[Loshchilov and Hutter(2019)]{loshchilov2019decoupled}
Ilya Loshchilov and Frank Hutter.
\newblock Decoupled weight decay regularization.
\newblock In \emph{ICLR}, 2019.

\bibitem[Luo et~al.(2025{\natexlab{a}})Luo, Liu, Alexander, and
  Guo]{luo2025depth}
Junjie Luo, Yuxuan Liu, Emma Alexander, and Qi Guo.
\newblock Depth from coupled optical differentiation.
\newblock \emph{IJCV}, 133\penalty0 (11):\penalty0 8109--8126,
  2025{\natexlab{a}}.

\bibitem[Luo et~al.(2025{\natexlab{b}})Luo, Mamish, Fu, Concannon, Hester,
  Alexander, and Guo]{luo2025focal}
Junjie Luo, John Mamish, Alan Fu, Thomas Concannon, Josiah Hester, Emma
  Alexander, and Qi Guo.
\newblock {Focal Split}: Untethered snapshot depth from differential defocus.
\newblock In \emph{CVPR}, pages 26965--26974, 2025{\natexlab{b}}.

\bibitem[Maximov et~al.(2020)Maximov, Galim, and
  Leal-Taix{\'e}]{maximov2020focus}
Maxim Maximov, Kevin Galim, and Laura Leal-Taix{\'e}.
\newblock Focus on defocus: Bridging the synthetic to real domain gap for depth
  estimation.
\newblock In \emph{CVPR}, pages 1071--1080, 2020.

\bibitem[Nagata et~al.(2012)Nagata, Koyanagi, Tsukamoto, Saeki, Isono,
  Shichida, Tokunaga, Kinoshita, Arikawa, and Terakita]{nagata2012depth}
Takashi Nagata, Mitsumasa Koyanagi, Hisao Tsukamoto, Shinjiro Saeki, Kunio
  Isono, Yoshinori Shichida, Fumio Tokunaga, Michiyo Kinoshita, Kentaro
  Arikawa, and Akihisa Terakita.
\newblock Depth perception from image defocus in a jumping spider.
\newblock \emph{Science}, 335\penalty0 (6067):\penalty0 469--471, 2012.

\bibitem[Oquab et~al.(2024)Oquab, Darcet, Moutakanni, Vo, Szafraniec, Khalidov,
  Fernandez, Haziza, Massa, El-Nouby, et~al.]{oquab2024dinov2}
Maxime Oquab, Timoth{\'e}e Darcet, Th{\'e}o Moutakanni, Huy Vo, Marc
  Szafraniec, Vasil Khalidov, Pierre Fernandez, Daniel Haziza, Francisco Massa,
  Alaaeldin El-Nouby, et~al.
\newblock {DINOv2}: Learning robust visual features without supervision.
\newblock \emph{Trans. Mach. Learn. Res.}, 2024.

\bibitem[Pentland(1987)]{pentland1987new}
Alex~Paul Pentland.
\newblock A new sense for depth of field.
\newblock \emph{IEEE Transactions on Pattern Analysis and Machine
  Intelligence}, PAMI-9\penalty0 (4):\penalty0 523--531, 1987.

\bibitem[Pham et~al.(2025)Pham, Do, Nguyen, Hua, Nguyen, and
  Nguyen]{pham2025sharpdepth}
Duc-Hai Pham, Tung Do, Phong Nguyen, Binh-Son Hua, Khoi Nguyen, and Rang
  Nguyen.
\newblock {SharpDepth}: Sharpening metric depth predictions using diffusion
  distillation.
\newblock In \emph{CVPR}, pages 17060--17069, 2025.

\bibitem[Piccinelli et~al.(2024)Piccinelli, Yang, Sakaridis, Segu, Li,
  Van~Gool, and Yu]{piccinelli2024unidepth}
Luigi Piccinelli, Yung-Hsu Yang, Christos Sakaridis, Mattia Segu, Siyuan Li,
  Luc Van~Gool, and Fisher Yu.
\newblock {UniDepth}: Universal monocular metric depth estimation.
\newblock In \emph{CVPR}, pages 10106--10116, 2024.

\bibitem[Piccinelli et~al.(2025{\natexlab{a}})Piccinelli, Sakaridis, Segu,
  Yang, Li, Abbeloos, and Van~Gool]{piccinelli2025unik3d}
Luigi Piccinelli, Christos Sakaridis, Mattia Segu, Yung-Hsu Yang, Siyuan Li,
  Wim Abbeloos, and Luc Van~Gool.
\newblock {UniK3D}: Universal camera monocular {3D} estimation.
\newblock In \emph{CVPR}, pages 1028--1039, 2025{\natexlab{a}}.

\bibitem[Piccinelli et~al.(2025{\natexlab{b}})Piccinelli, Sakaridis, Yang,
  Segu, Li, Abbeloos, and Van~Gool]{piccinelli2025unidepthv2}
Luigi Piccinelli, Christos Sakaridis, Yung-Hsu Yang, Mattia Segu, Siyuan Li,
  Wim Abbeloos, and Luc Van~Gool.
\newblock {UniDepthV2}: Universal monocular metric depth estimation made
  simpler.
\newblock \emph{IEEE TPAMI}, 2025{\natexlab{b}}.

\bibitem[Raistrick et~al.(2024)Raistrick, Mei, Kayan, Yan, Zuo, Han, Wen,
  Parakh, Alexandropoulos, Lipson, Ma, and Deng]{raistrick2024infinigen}
Alexander Raistrick, Lingjie Mei, Karhan Kayan, David Yan, Yiming Zuo, Beining
  Han, Hongyu Wen, Meenal Parakh, Stamatis Alexandropoulos, Lahav Lipson, Zeyu
  Ma, and Jia Deng.
\newblock {Infinigen Indoors}: Photorealistic indoor scenes using procedural
  generation.
\newblock In \emph{CVPR}, pages 21783--21794, 2024.

\bibitem[Ranftl et~al.(2022)Ranftl, Lasinger, Hafner, Schindler, and
  Koltun]{ranftl2022towards}
Ren{\'e} Ranftl, Katrin Lasinger, David Hafner, Konrad Schindler, and Vladlen
  Koltun.
\newblock Towards robust monocular depth estimation: Mixing datasets for
  zero-shot cross-dataset transfer.
\newblock \emph{IEEE TPAMI}, 44\penalty0 (3):\penalty0 1623--1637, 2022.

\bibitem[Roberts et~al.(2021)Roberts, Ramapuram, Ranjan, Kumar, Bautista,
  Paczan, Webb, and Susskind]{roberts2021hypersim}
Mike Roberts, Jason Ramapuram, Anurag Ranjan, Atulit Kumar, Miguel~Angel
  Bautista, Nathan Paczan, Russ Webb, and Joshua~M. Susskind.
\newblock {Hypersim}: A photorealistic synthetic dataset for holistic indoor
  scene understanding.
\newblock In \emph{ICCV}, pages 10912--10922, 2021.

\bibitem[Shen et~al.(2025)Shen, Ma, Liu, Yang, Ding, Wang, Ding, Niu, Wang,
  Zhao, et~al.]{shen2025quartdepth}
Xuan Shen, Weize Ma, Jing Liu, Changdi Yang, Rui Ding, Quanyi Wang, Henghui
  Ding, Wei Niu, Yanzhi Wang, Pu Zhao, et~al.
\newblock Quartdepth: Post-training quantization for real-time depth estimation
  on the edge.
\newblock In \emph{2025 IEEE/CVF Conference on Computer Vision and Pattern
  Recognition (CVPR)}, pages 11448--11460. IEEE, 2025.

\bibitem[Si et~al.(2023)Si, Zhao, Wang, Gao, Chen, Wang, and Li]{si2023fully}
Haozhe Si, Bin Zhao, Dong Wang, Yunpeng Gao, Mulin Chen, Zhigang Wang, and
  Xuelong Li.
\newblock Fully self-supervised depth estimation from defocus clue.
\newblock In \emph{CVPR}, pages 9140--9149, 2023.

\bibitem[Sim{\'e}oni et~al.(2025)Sim{\'e}oni, Vo, Seitzer, Baldassarre, Oquab,
  Jose, Khalidov, Szafraniec, Yi, Ramamonjisoa, et~al.]{simeoni2025dinov3}
Oriane Sim{\'e}oni, Huy~V. Vo, Maximilian Seitzer, Federico Baldassarre, Maxime
  Oquab, Cijo Jose, Vasil Khalidov, Marc Szafraniec, Seungeun Yi, Micha{\"e}l
  Ramamonjisoa, et~al.
\newblock {DINOv3}.
\newblock \emph{arXiv preprint arXiv:2508.10104}, 2025.

\bibitem[Subbarao and Surya(1994)]{subbarao1994depth}
Murali Subbarao and Gopal Surya.
\newblock Depth from defocus: a spatial domain approach.
\newblock \emph{International Journal of Computer Vision}, 13\penalty0
  (3):\penalty0 271--294, 1994.

\bibitem[Tan et~al.(2026)Tan, Sun, Qin, Adai, Fu, Zhou, Zhang, Xu, Zhu, Shen,
  et~al.]{tan2026masked}
Bin Tan, Changjiang Sun, Xiage Qin, Hanat Adai, Zelin Fu, Tianxiang Zhou, Han
  Zhang, Yinghao Xu, Xing Zhu, Yujun Shen, et~al.
\newblock Masked depth modeling for spatial perception.
\newblock In \emph{ECCV}, pages 453--470, 2026.

\bibitem[Viola et~al.(2025)Viola, Qu, Metzger, Ke, Becker, Schindler, and
  Obukhov]{viola2025marigold}
Massimiliano Viola, Kevin Qu, Nando Metzger, Bingxin Ke, Alexander Becker,
  Konrad Schindler, and Anton Obukhov.
\newblock {Marigold-DC}: Zero-shot monocular depth completion with guided
  diffusion.
\newblock In \emph{ICCV}, pages 5359--5370, 2025.

\bibitem[Wang et~al.(2025{\natexlab{a}})Wang, Xu, Dai, Xiang, Deng, Tong, and
  Yang]{wang2025moge}
Ruicheng Wang, Sicheng Xu, Cassie Dai, Jianfeng Xiang, Yu Deng, Xin Tong, and
  Jiaolong Yang.
\newblock {MoGe}: Unlocking accurate monocular geometry estimation for
  open-domain images with optimal training supervision.
\newblock In \emph{CVPR}, pages 5261--5271, 2025{\natexlab{a}}.

\bibitem[Wang et~al.(2025{\natexlab{b}})Wang, Xu, Dong, Deng, Xiang, Lv, Sun,
  Tong, and Yang]{wang2025moge2}
Ruicheng Wang, Sicheng Xu, Yue Dong, Yu Deng, Jianfeng Xiang, Zelong Lv,
  Guangzhong Sun, Xin Tong, and Jiaolong Yang.
\newblock {MoGe-2}: Accurate monocular geometry with metric scale and sharp
  details.
\newblock In \emph{NeurIPS}, pages 35928--35959, 2025{\natexlab{b}}.

\bibitem[Wang et~al.(2026)Wang, Chen, Yang, Wang, Zhang, Zhao, and
  Zhao]{wangdepth2026}
Zehan Wang, Siyu Chen, Lihe Yang, Jialei Wang, Ziang Zhang, Hengshuang Zhao,
  and Zhou Zhao.
\newblock {Depth Anything} with any prior.
\newblock In \emph{ICLR}, 2026.

\bibitem[Watanabe and Nayar(1998)]{watanabe1998rational}
Masahiro Watanabe and Shree~K Nayar.
\newblock Rational filters for passive depth from defocus.
\newblock \emph{International Journal of Computer Vision}, 27\penalty0
  (3):\penalty0 203--225, 1998.

\bibitem[Wu et~al.(2019)Wu, Boominathan, Chen, Sankaranarayanan, and
  Veeraraghavan]{wu2019phasecam3d}
Yicheng Wu, Vivek Boominathan, Huaijin Chen, Aswin Sankaranarayanan, and Ashok
  Veeraraghavan.
\newblock Phasecam3d—learning phase masks for passive single view depth
  estimation.
\newblock In \emph{2019 IEEE International Conference on Computational
  Photography (ICCP)}, pages 1--12. IEEE, 2019.

\bibitem[Xu et~al.(2025)Xu, Wagner, Luo, and Guo]{xu2025blurry}
Wei Xu, Charles~James Wagner, Junjie Luo, and Qi Guo.
\newblock {Blurry-Edges}: Photon-limited depth estimation from defocused
  boundaries.
\newblock In \emph{CVPR}, pages 432--441, 2025.

\bibitem[Yang et~al.(2022)Yang, Huang, and Zhou]{yang2022deep}
Fengting Yang, Xiaolei Huang, and Zihan Zhou.
\newblock Deep depth from focus with differential focus volume.
\newblock In \emph{CVPR}, pages 12642--12651, 2022.

\bibitem[Yang et~al.(2024{\natexlab{a}})Yang, Kang, Huang, Xu, Feng, and
  Zhao]{yang2024da}
Lihe Yang, Bingyi Kang, Zilong Huang, Xiaogang Xu, Jiashi Feng, and Hengshuang
  Zhao.
\newblock {Depth Anything}: Unleashing the power of large-scale unlabeled data.
\newblock In \emph{CVPR}, pages 10371--10381, 2024{\natexlab{a}}.

\bibitem[Yang et~al.(2024{\natexlab{b}})Yang, Kang, Huang, Zhao, Xu, Feng, and
  Zhao]{yang2024dav2}
Lihe Yang, Bingyi Kang, Zilong Huang, Zhen Zhao, Xiaogang Xu, Jiashi Feng, and
  Hengshuang Zhao.
\newblock {Depth Anything V2}.
\newblock In \emph{NeurIPS}, pages 21875--21911, 2024{\natexlab{b}}.

\bibitem[Yanny et~al.(2022)Yanny, Monakhova, Shuai, and Waller]{yanny2022deep}
Kyrollos Yanny, Kristina Monakhova, Richard~W. Shuai, and Laura Waller.
\newblock Deep learning for fast spatially varying deconvolution.
\newblock \emph{Optica}, 9\penalty0 (1):\penalty0 96--99, 2022.

\bibitem[Zhang et~al.(2024)Zhang, Ke, Riemenschneider, Metzger, Obukhov, Gross,
  Schindler, and Schroers]{zhang2024betterdepth}
Xiang Zhang, Bingxin Ke, Hayko Riemenschneider, Nando Metzger, Anton Obukhov,
  Markus Gross, Konrad Schindler, and Christopher Schroers.
\newblock {BetterDepth}: Plug-and-play diffusion refiner for zero-shot
  monocular depth estimation.
\newblock In \emph{NeurIPS}, 2024.

\bibitem[Zhou et~al.(2026)Zhou, Liu, Liu, Zuo, Wang, Hong, and
  Zhang]{zhou2026any}
Zhiyuan Zhou, Ruofeng Liu, Taichi Liu, Weijian Zuo, Shanshan Wang, Zhiqing
  Hong, and Desheng Zhang.
\newblock Any to full: Prompting {Depth Anything} for depth completion in one
  stage.
\newblock \emph{arXiv preprint arXiv:2603.05711}, 2026.

\bibitem[Zuo et~al.(2025)Zuo, Yang, Ma, and Deng]{zuo2025omni}
Yiming Zuo, Willow Yang, Zeyu Ma, and Jia Deng.
\newblock {OMNI-DC}: Highly robust depth completion with multiresolution depth
  integration.
\newblock In \emph{ICCV}, pages 9287--9297, 2025.

\bibitem[Zuo et~al.(2026)Zuo, Wen, Subramanian, Chen, Kayan, Bijelic, Heide,
  and Deng]{zuo2026zero}
Yiming Zuo, Hongyu Wen, Venkat Subramanian, Patrick Chen, Karhan Kayan, Mario
  Bijelic, Felix Heide, and Jia Deng.
\newblock Zero-shot depth from defocus.
\newblock In \emph{ECCV}, 2026.

\end{thebibliography}
}

\clearpage
\setcounter{page}{1}
\maketitlesupplementary

\setcounter{section}{0}
\setcounter{figure}{0}
\setcounter{table}{0}
\setcounter{equation}{0}
\renewcommand{\thesection}{S\arabic{section}}
\renewcommand{\thefigure}{S\arabic{figure}}
\renewcommand{\thetable}{S\arabic{table}}
\renewcommand{\theequation}{S\arabic{equation}}
\renewcommand{\theHsection}{S\arabic{section}}
\renewcommand{\theHfigure}{S\arabic{figure}}
\renewcommand{\theHtable}{S\arabic{table}}
\renewcommand{\theHequation}{S\arabic{equation}}

\section{Implementation details}
\label{app:imp}

\subsection{Calibration}
\label{app:calibration}

\begin{figure*}[p]
    \centering
    \includegraphics[width=0.8\linewidth]{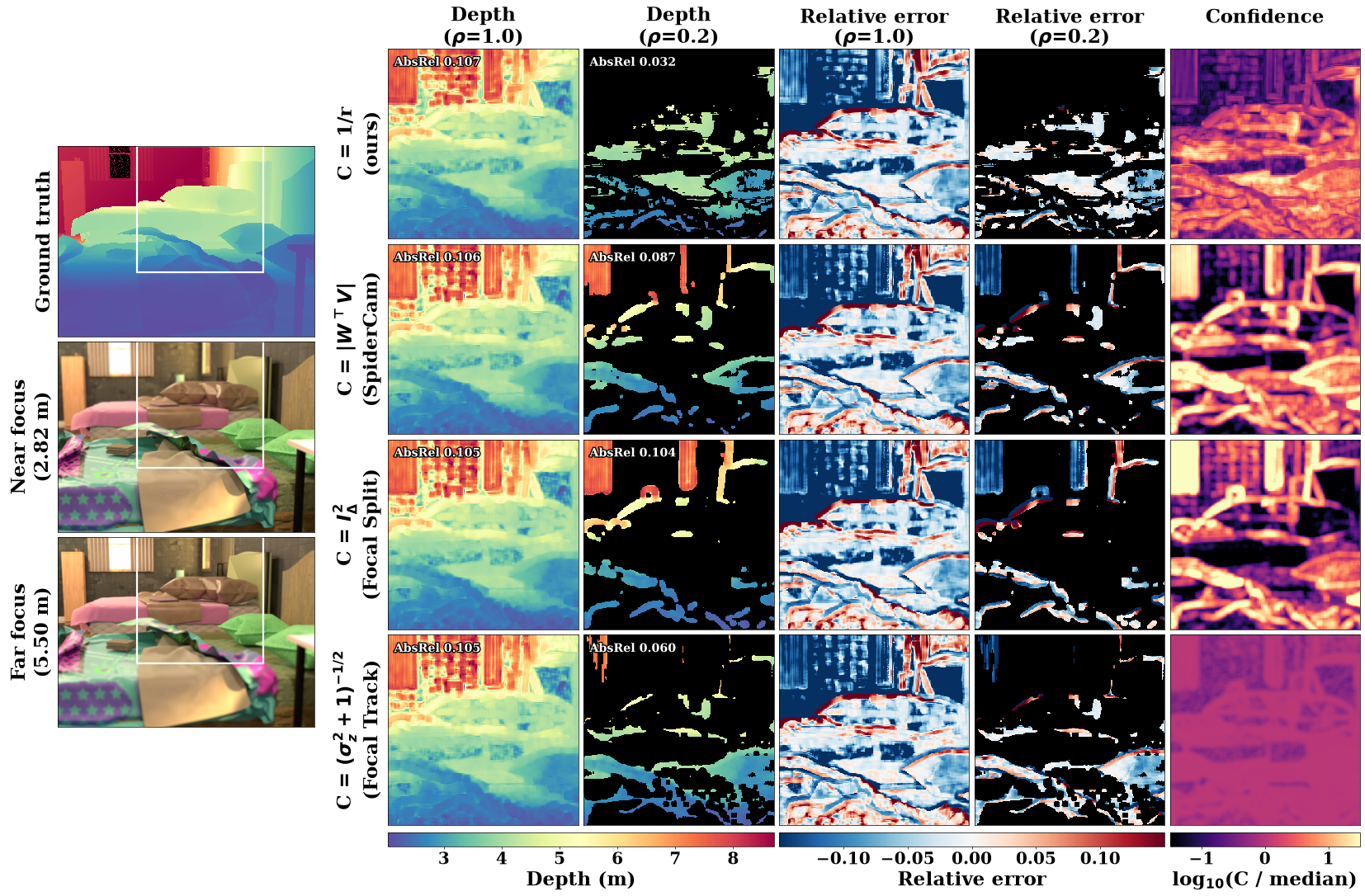}
    \caption{
        \textbf{Visual comparison of confidence metrics.}
        Our novel confidence metric yields the highest accuracy for sparsification, indicating it is better calibrated to depth-prediction errors.
        At $\rho=0.2$, previous metrics keep pixels along object boundaries, where the depth error is large, while ours removes them.
    }
    \label{fig:conf_supp}
\end{figure*}

For an optical setup, we calibrate the DfDD parameters $\Theta = \{a, b, \omega^{(0)}, \dots, \omega^{(N-1)}\}$ of~\cref{eq:vw,eq:least-square} on $K$ simulated frames of a fronto-parallel checkerboard plane.
The frames are uniformly spaced with a 0.1\,m depth interval and rendered as our training data (\cref{app:training}).
Specifically, we solve
\begin{equation}
    \begin{aligned}
        \min_{\Theta}\quad & \sum_{k=1}^{K} \sum_{\mathbf{x}\in\Omega_k} \bigl|\hat{z}_k(\mathbf{x};\Theta) - z_k(\mathbf{x})\bigr| \\
        \text{s.t.}\quad & \omega^{(i)} \ge 0, \quad \sum_{i=0}^{N-1} \omega^{(i)} = 1,
    \end{aligned}
    \label{eq:calib}
\end{equation}
where $\hat{z}_k(\mathbf{x};\Theta)$ is the DfDD depth (\cref{eq:least-square}) at pixel $\mathbf{x}$ of frame $k$, $z_k$ is the true depth of frame $k$, and $\Omega_k$ holds its 20\% most confident pixels under our confidence $C$ (\cref{eq:conf}).
\Cref{fig:conf_supp} compares $C$ with previous confidence metrics.
We write the weights as a softmax to satisfy the constraints, initialize $a$ and $b$ from the thin-lens model, and optimize with AdamW for 400 epochs. See more details on DfDD calibration in~\cite{guo2017focal,luo2025focal,ferreira2026spidercam}.

\begin{figure*}[t]
    \centering
    \includegraphics[width=0.85\linewidth]{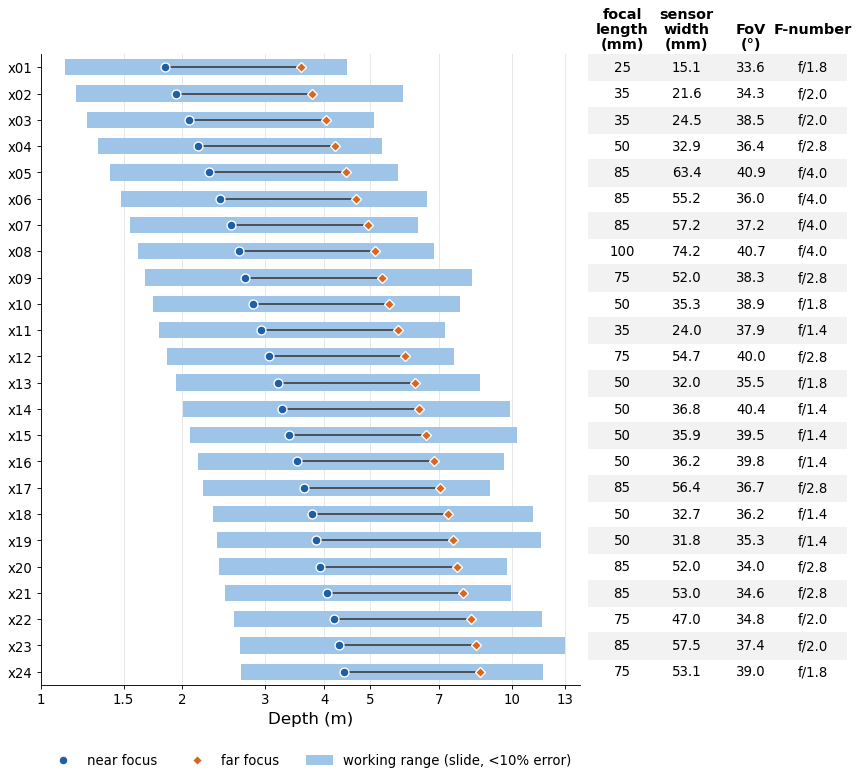}
    \caption{
        \textbf{Calibrated DfDD setups.}
        For each of the 24 setups, the near (\textcolor{blue}{$\bullet$}) and far (\textcolor{orange}{$\blacklozenge$}) focal distances, and the working range of Focal Split~\cite{luo2025focal} (depths with $<10\%$ error), together with the focal length, sensor width, field of view, and F-number.
    }
    \label{fig:setups}
\end{figure*}

To increase the model's generalizability across different optical setups, we calibrate 24 setups that vary in focal length, F-number, and focal distances (see~\cref{fig:setups}) for training.
The working range of a setup is defined as the longest depth interval with less than 10\% error.

\subsection{Architecture}
\label{app:arch}

\begin{figure*}[p]
    \centering
    \includegraphics[width=\linewidth]{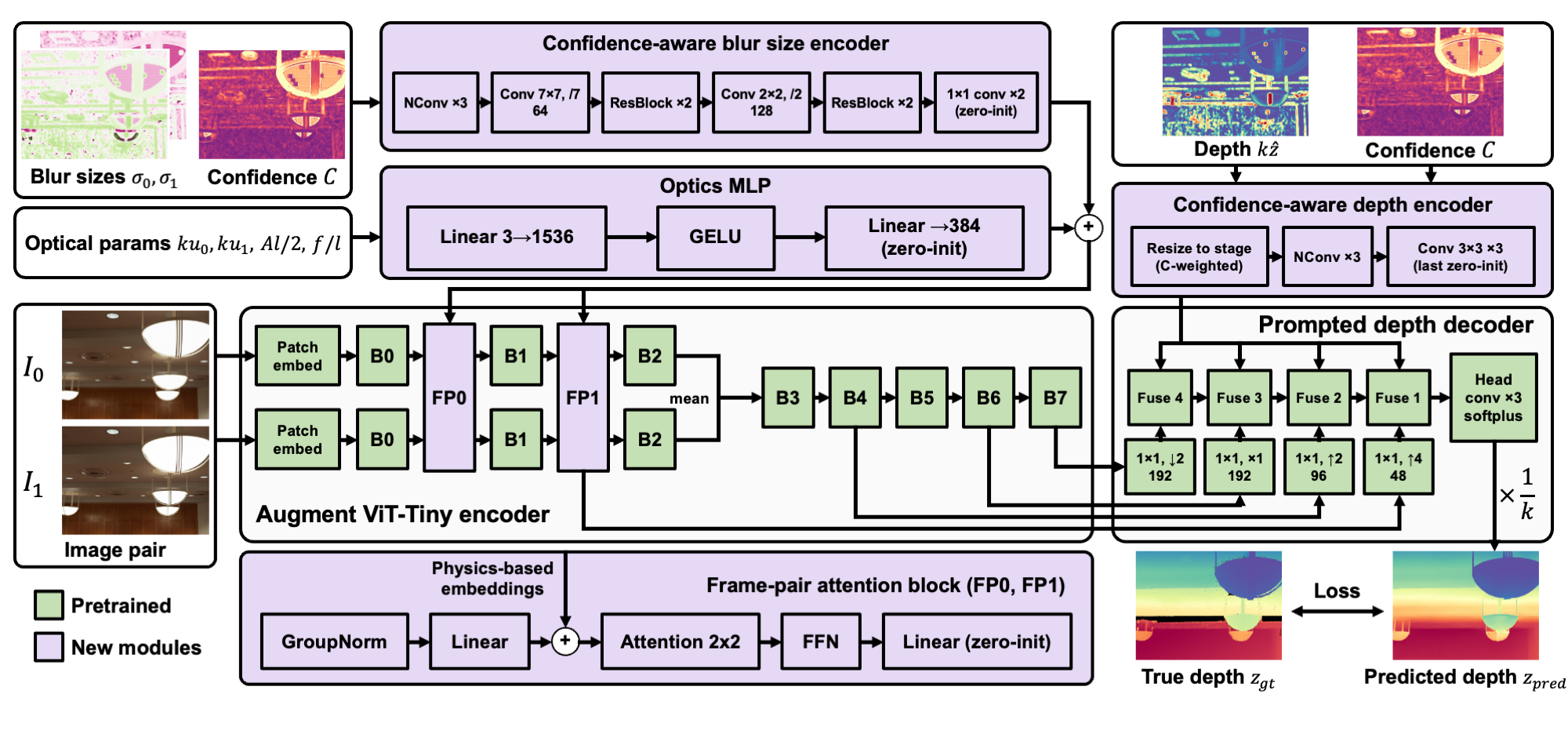}
    \caption{
        \textbf{Detailed architecture of $\mathbf{D^4}$.}
        Green modules are inherited from a pretrained DAv2-Tiny~\cite{yang2024dav2} backbone, and purple modules are new modules that are trained from scratch.
    }
    \label{fig:arch}
\end{figure*}

We show $\mathbf{D^4}$'s network architecture in detail in~\cref{fig:arch}, extending~\cref {fig:pipeline}. The two images pass through the ViT blocks B0--B2 as two parallel branches with shared weights, which exchange information only in the frame-pair attention modules FP0 and FP1, and are then averaged into a single branch for B3--B7 and the depth decoder. All green modules are inherited from the pretrained DAv2~\cite{yang2024dav2} and purple modules are new and trained from scratch. The blur size and depth encoders use 3 normalized convolution layers~\cite{eldesokey2020confidence} to encode the blur sizes and depth with confidence.

\subsection{ViT conditioning}
\label{app:condition}

Like the stack attention of FOSSA~\cite{zuo2026zero}, our frame-pair attention modules compare the local blur levels of the two images. Inspired by this insight, we condition the ViT through the frame-pair attention by converting the DfDD depth $\hat{z}$ into the signed blur radius it implies in each image $I_i$, in pixels,
\begin{equation}
    \sigma_i = \frac{A f_{\text{px}}}{2}\left(\frac{1}{u_i} - \frac{1}{\hat{z}}\right), \quad i=0,1,
    \label{eq:blur}
\end{equation}
where $A$ is the aperture diameter, $u_i$ the focal distance of $I_i$, and $f_{\text{px}}$ the lens focal length $f$ divided by the pixel pitch.
With the image width $l$ in pixels and $k = l/f_{\text{px}}$, \cref{eq:blur} is the circle of confusion in~\cref{fig:pipeline}.
Unlike depth, $\sigma_i$ is directly comparable with the image blur, in the same units for every setup.
Its sign indicates whether a point lies in front of (negative) or behind (positive) the focal plane.
In~\cref{fig:pipeline}, for example, most of the background lies between the two focal planes, so it is positive (green) in $\sigma_0$ and negative (magenta) in $\sigma_1$.
We clip $\sigma_i$ to $\pm56$ pixels (4 patches).
Each blur map and the confidence $C$ are encoded down to the patch grid by normalized convolutions~\cite{eldesokey2020confidence}, strided convolutions, and residual blocks, and added to the inputs of FP0 and FP1 with the optics embedding (\cref{fig:arch}).

\subsection{Training}
\label{app:training}

Instead of a fixed set of defocus pairs, we render the training pairs on the fly on the GPU from the Hypersim~\cite{roberts2021hypersim} scenes (see~\cref{app:hypersim}).
Each time a frame is read, we draw an optical setup and aggregation window ($5\times5$ to $11\times11$, each calibrated separately) whose working range holds at least half of its depth, so the pairs change from epoch to epoch.
At test time, DfDD uses the $9\times9$ window of~\cref{sec:dfdd}.
We resample the frame to the setup's field of view and render the pair from its linear HDR radiance and depth with the efficient CUDA kernel of FOSSA~\cite{zuo2026zero}.
Each pixel is a normalized average of its neighbors, each weighted by its own disk PSF, whose radius is its thin-lens circle of confusion.
This spatially varying convolution is cheap but ignores occlusion, so it is less accurate than ray tracing at depth edges (\cref{sec:training}).
We add Gaussian noise with a standard deviation drawn log-uniformly from $[0.001, 0.004]$ to obtain the RAW image pair, which DfDD runs on in grayscale.
The network instead takes the sRGB curve of $I^{1/\kappa}$, with $\kappa$ drawn from $[1, 1.4]$ to vary the tone mapping.
We also flip the samples horizontally at random, and validate on $2{,}938$ frames of the 46 Hypersim validation scenes.

\subsection{Baselines}
\label{app:baselines}

We give each class of baselines in~\cref{tab:results} the inputs it was designed for.
\emph{Monocular methods}~\cite{yang2024dav2,piccinelli2025unidepthv2,piccinelli2025unik3d,lin2026dav3,kong2026moge3} take a single all-in-focus image, which is the noise-free render on the synthetic data and the F16 image on ZEDD.
DA3 metric~\cite{lin2026dav3} also takes the true focal length, while UniDepthV2 and UniK3D~\cite{piccinelli2025unidepthv2,piccinelli2025unik3d} estimate their own camera.
Note that none of the monocular methods get scale alignment.
\emph{Depth refinement methods}~\cite{zuo2025omni,viola2025marigold,lin2025prompting,wangdepth2026,tan2026masked} take the same all-in-focus image and perform depth completion with Focal Split's 20\% most confident pixels ($\rho=0.2$).
PromptDA~\cite{lin2025prompting} needs a dense prompt, so it takes Focal Split's full depth ($\rho=1.0$) at $192\times256$.
Among the \emph{defocus-based methods}, Focal Split~\cite{luo2025focal} runs on the grayscale RAW pair with each setup's calibration.
The released FOSSA models~\cite{zuo2026zero} (ViT-S and ViT-B) take the F2.8 five-image focal stack they were trained on (0.82--8.10\,m), which we render with a 50\,mm lens on the synthetic data.
All methods are evaluated using officially released pretrained weights with two exceptions.
Blurry-Edges~\cite{xu2025blurry} was trained for photon-limited images, so we fine-tune its local stage, global stage, and depth-completion U-Net for 10 epochs each on 40k frames rendered with our setups.
FOSSA (2-stack) keeps FOSSA's ViT-S architecture, initialized from DAv2 Metric Indoor~\cite{yang2024dav2} as in~\cite{zuo2026zero}.
It is trained like $\mathbf{D^4}$ (\cref{app:training}) on the same tone-mapped pair and optics, but without DfDD depth.

\clearpage
\section{Dataset and simulation}
\label{app:sim}

\subsection{Hypersim}
\label{app:hypersim}

To train our model, we leverage the synthetic Hypersim dataset~\cite{roberts2021hypersim}, which contains 461 photorealistic indoor scenes rendered at $1024\times768$ with linear HDR radiance and per-pixel ground-truth depth.
Following the official split, we use 365 scenes for training, 46 scenes for validation, and 46 scenes for testing.
We leave out frames whose 95th-percentile depth exceeds 15\,m (about 24\% of the frames), which leaves $45{,}191$ training frames from 329 scenes (\cref{app:training}).
Because Hypersim's depth is the distance to the camera center, we convert it to planar depth along the optical axis.
Each sample resamples a frame to the field of view of its optical setup and crops the $672\times504$ window around the principal point.
Our test set has 200 frames, at most 6 per scene, rendered with optical setups drawn as in training (\cref{app:training}) and a fixed noise level of 0.002.

\subsection{Infinigen}
\label{app:infinigen}

To test generalization to unseen scenes, we generate 25 furnished rooms (bedrooms, living rooms, dining rooms, kitchens, and bathrooms) with Infinigen~\cite{raistrick2024infinigen} and render 4 views per room at true scale, 100 views in total.
Cameras are placed at eye height (1.25--1.55\,m) and aimed at furniture or in random directions, and a view is kept only if at least half of its depths lie within the setups' working ranges and the ratio of its 95th- to 5th-percentile depth is at most 4.5.
Each view is then assigned one of our 24 calibrated setups (\cref{fig:setups}), drawn at random among the setups whose working range holds at least half of the view's depths (or, if none does, among those that hold nearly the largest share), and is rendered with that setup's focal length, sensor width, F-number, and focal distances.
We simulate its defocus pair from the all-in-focus linear radiance rendered with Blender Cycles, using the same disk-PSF convolution and noise as for Hypersim, and DfDD applies the calibration of the assigned setup.

\subsection{ZEDD}
\label{app:zedd}

To evaluate on real data, we use ZEDD~\cite{zuo2026zero}, a real-world benchmark for depth from defocus with focal stacks of 100 indoor and outdoor scenes, captured with a 50\,mm lens at 9 focal distances and 5 F-numbers.
Its 50 validation scenes are provided with LiDAR ground-truth depth, while its 50 test scenes are held out for its leaderboard (\cref{app:leaderboard}) without publicly available ground truth.
ZEDD provides only ISP-processed 8-bit sRGB JPEGs, while DfDD assumes RAW images that are linear in radiance.
We approximate the RAW images by undoing the nonlinear sRGB tone curve.
Each color channel's value $I_{\text{sRGB}}\in[0,1]$ (the 8-bit value divided by 255) is mapped through the inverse sRGB function
\begin{equation}
    I_{\text{lin}} =
    \begin{cases}
        I_{\text{sRGB}}/12.92, & I_{\text{sRGB}} \le 0.04045,\\[2pt]
        \left(\dfrac{I_{\text{sRGB}} + 0.055}{1.055}\right)^{2.4}, & \text{otherwise},
    \end{cases}
    \label{eq:inv_srgb}
\end{equation}
which reproduces ZEDD's defocus blur best among the tone curves we tested.
The linearized images are then converted to grayscale for DfDD, while our network takes the ISP-processed JPEGs as they are.
Both are resized and cropped to $672\times504$ before being fed to DfDD and the network.
We calibrate Focal Split for ZEDD's optics as in~\cref{app:calibration}, on simulated checkerboard planes from 0.9 to 8.1\,m rendered with ZEDD's lens, focal distances, and F-number.

\twocolumn[{%
\section{Additional results}
\label{app:results}

\subsection{ZEDD leaderboard}
\label{app:leaderboard}

We submit our depth predictions for the ZEDD~\cite{zuo2026zero} test split with held-out ground truth to the ZEDD leaderboard\footnotemark, where the server computes the metrics and ranks the methods. As shown in~\cref{fig:leaderboard}, the ViT-S and ViT-Tiny variants of $\mathbf{D^4}$ take the top two places on the leaderboard at the time of submission.
The next-best published method on the leaderboard is FOSSA~\cite{zuo2026zero} with a ViT-B backbone, which is much larger yet has 65\% higher relative error.

\begin{center}
    \captionsetup{type=figure}
    \includegraphics[width=\linewidth]{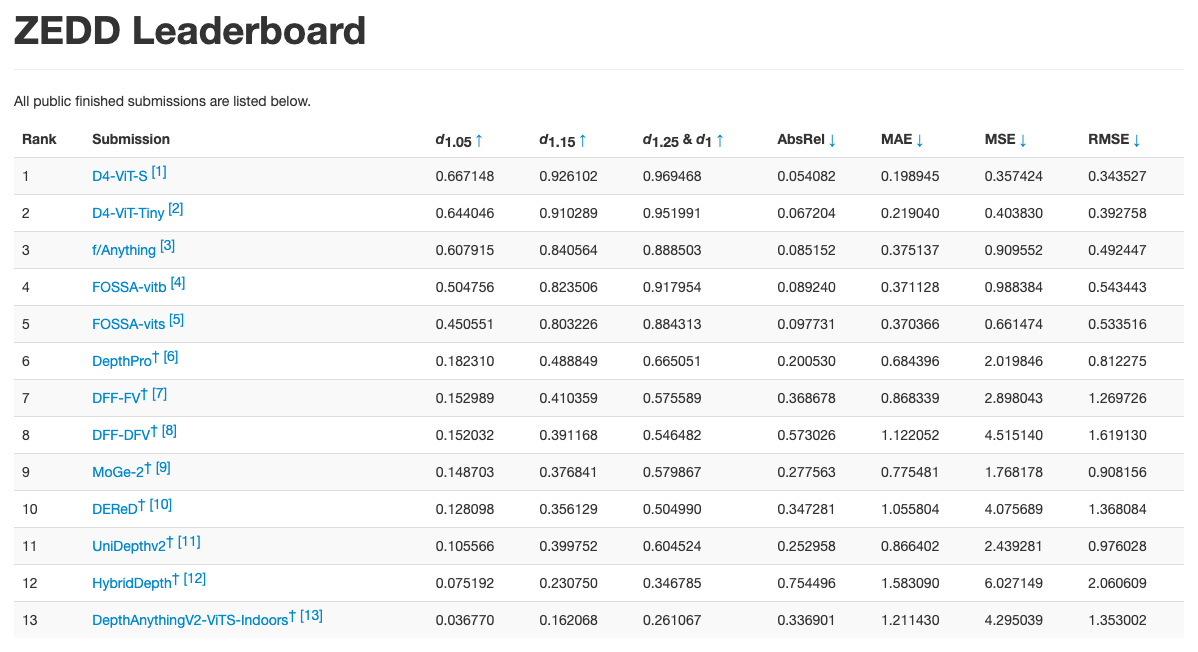}
    \captionof{figure}{
        \textbf{Screenshot of the ZEDD leaderboard} (\url{https://zedd.cs.princeton.edu/leaderboard/}) at the time of submission.
        $\mathbf{D^4}$ outperforms all other methods on the leaderboard in every metric.
    }
    \label{fig:leaderboard}
\end{center}
\vspace{1em}
}]
\footnotetext{\url{https://zedd.cs.princeton.edu/leaderboard/}}

\begin{figure*}[]
    \centering
    \includegraphics[width=\linewidth]{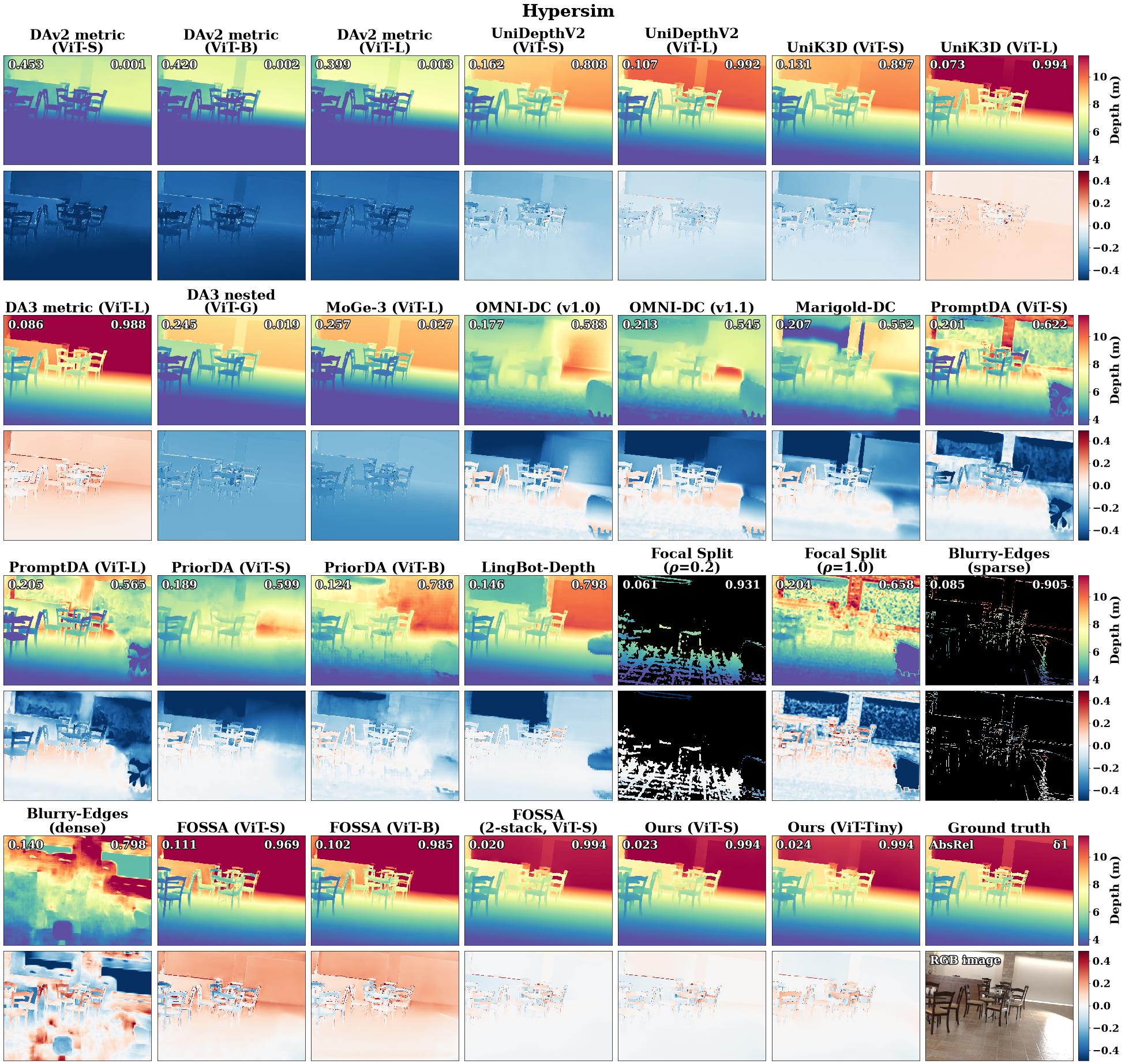}
    \caption{
        \textbf{Additional results on synthetic Hypersim~\cite{roberts2021hypersim} data.}
    }
    \label{fig:hypersim2}
\end{figure*}

\begin{figure*}[]
    \centering
    \includegraphics[width=\linewidth]{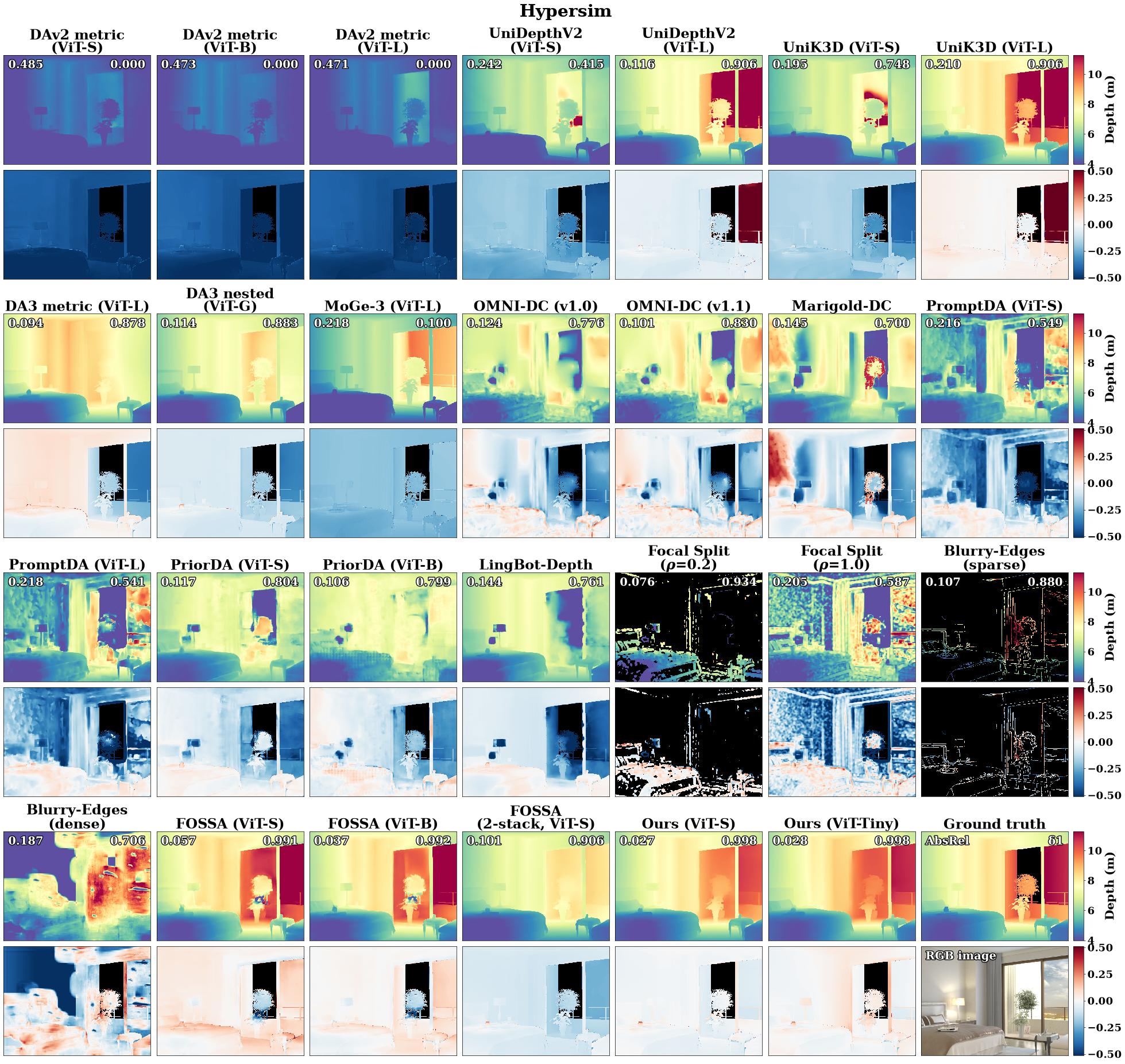}
    \caption{
        \textbf{Additional results on synthetic Hypersim~\cite{roberts2021hypersim} data.}
    }
    \label{fig:hypersim3}
\end{figure*}

\begin{figure*}[]
    \centering
    \includegraphics[width=\linewidth]{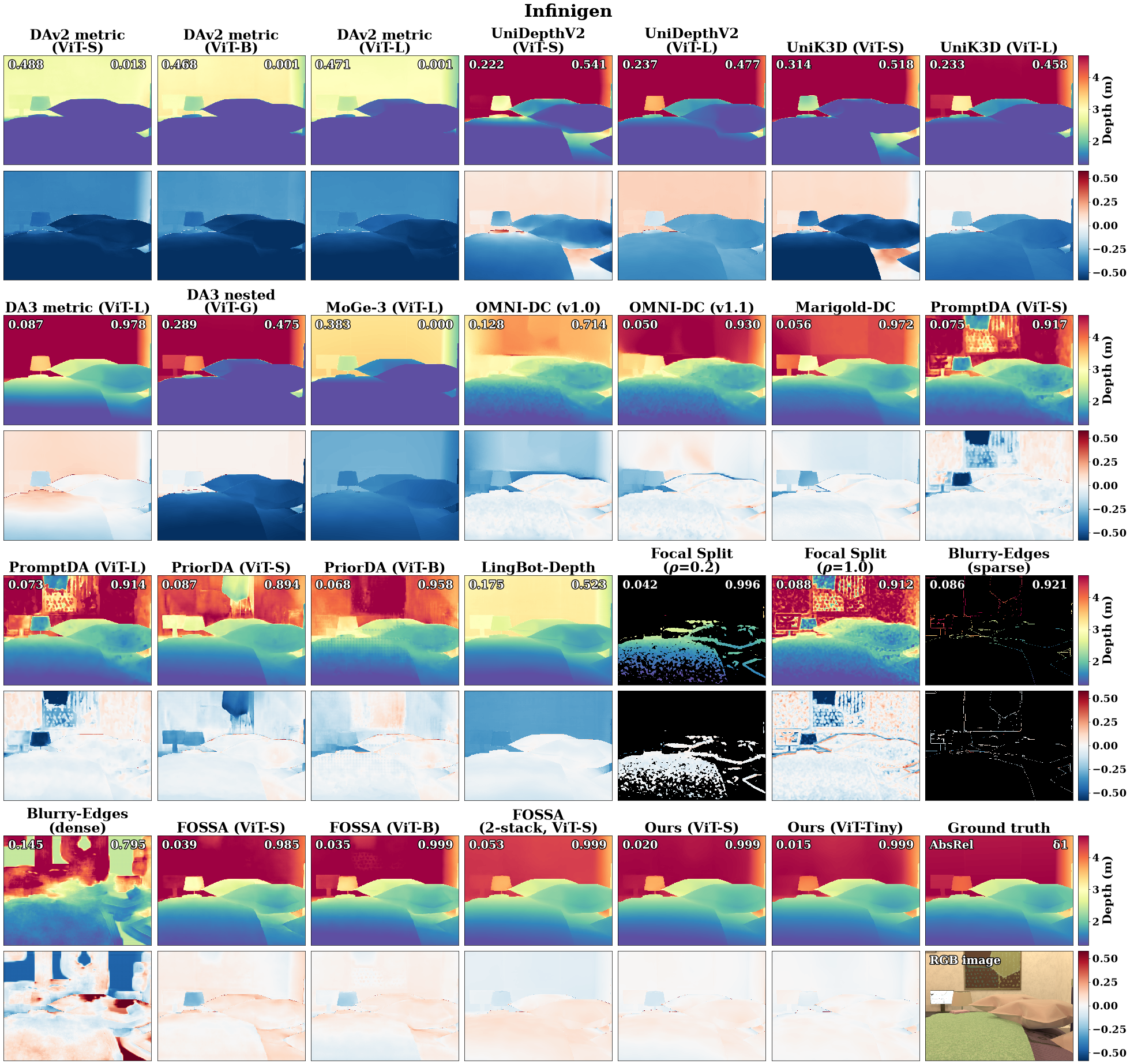}
    \caption{
        \textbf{Additional results on synthetic Infinigen~\cite{raistrick2024infinigen} rooms.}
    }
    \label{fig:infinigen1}
\end{figure*}

\begin{figure*}[]
    \centering
    \includegraphics[width=\linewidth]{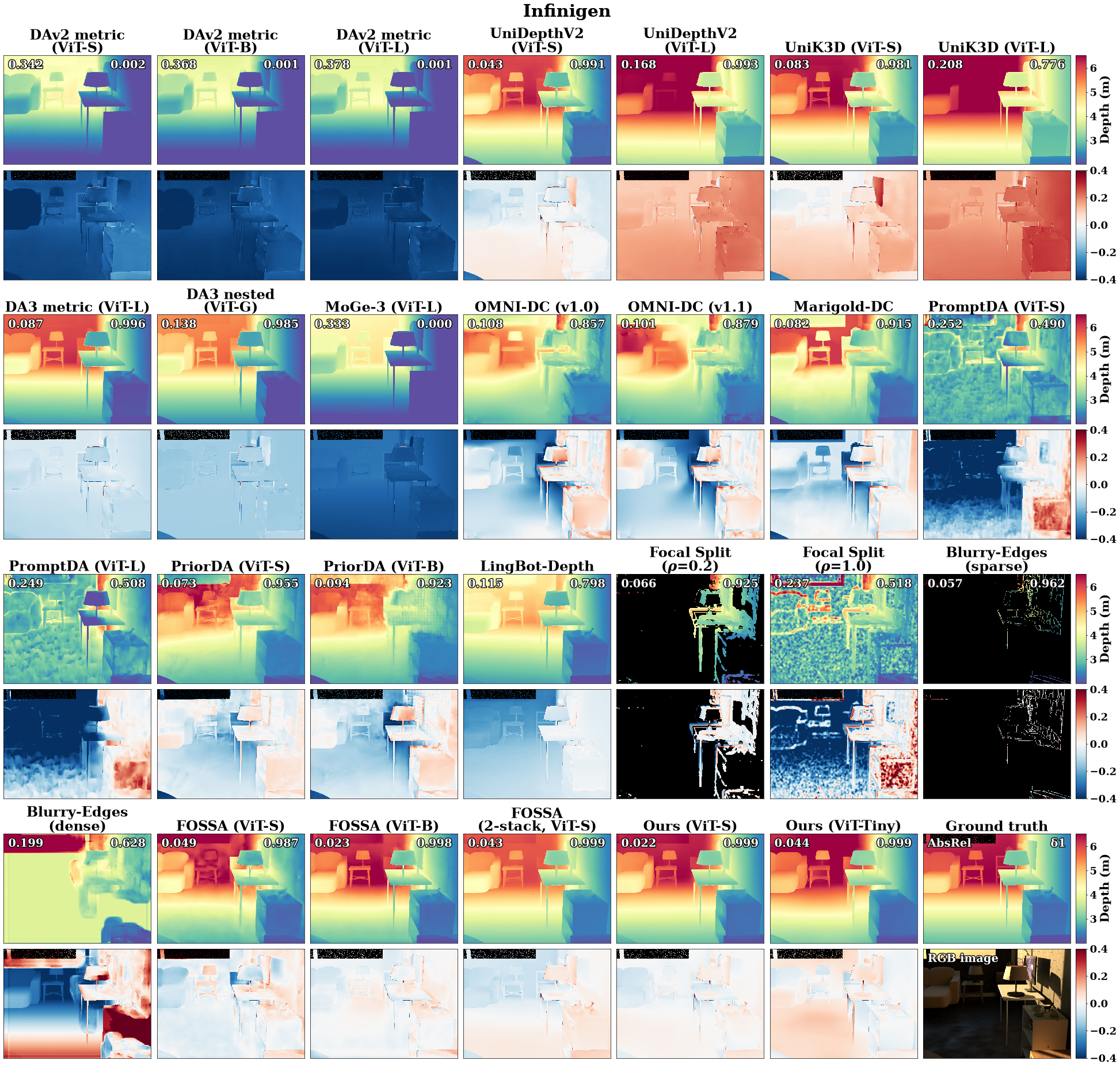}
    \caption{
        \textbf{Additional results on synthetic Infinigen~\cite{raistrick2024infinigen} rooms.}
    }
    \label{fig:infinigen2}
\end{figure*}

\begin{figure*}[]
    \centering
    \includegraphics[width=\linewidth]{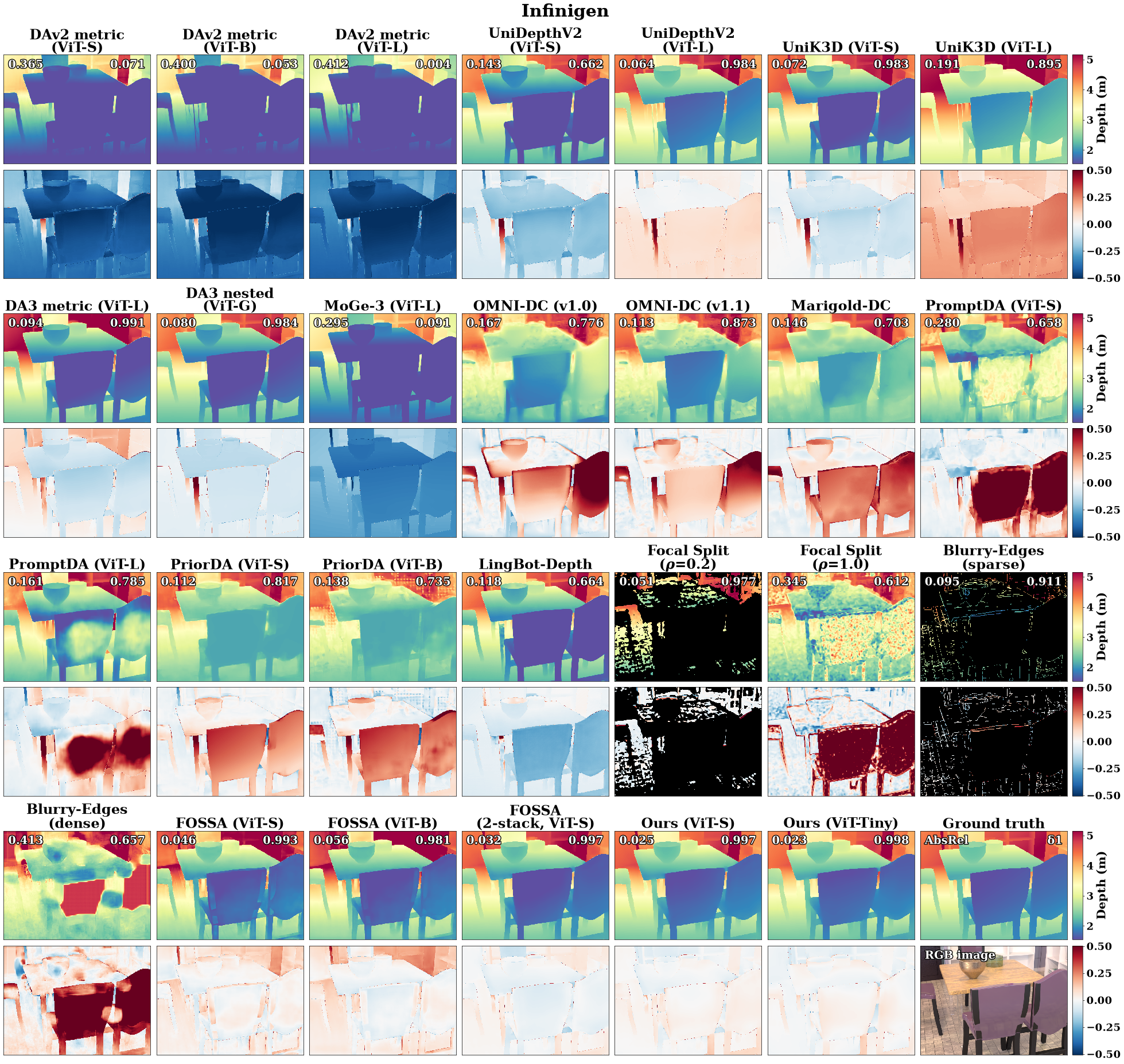}
    \caption{
        \textbf{Additional results on synthetic Infinigen~\cite{raistrick2024infinigen} rooms.}
    }
    \label{fig:infinigen3}
\end{figure*}

\begin{figure*}[]
    \centering
    \includegraphics[width=\linewidth]{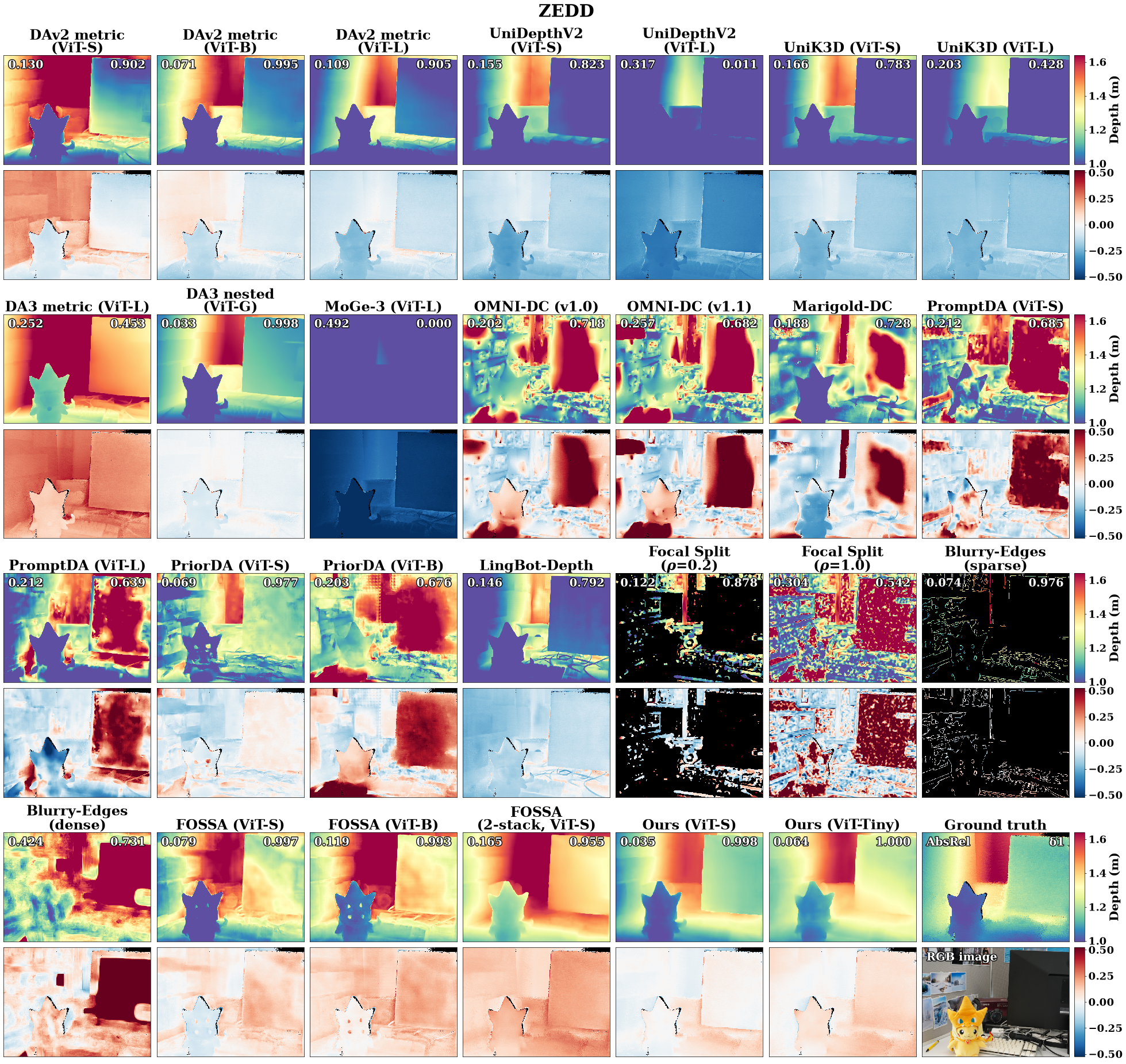}
    \caption{
        \textbf{Additional results on real-world ZEDD~\cite{zuo2026zero} data.}
    }
    \label{fig:zedd1}
\end{figure*}

\begin{figure*}[]
    \centering
    \includegraphics[width=\linewidth]{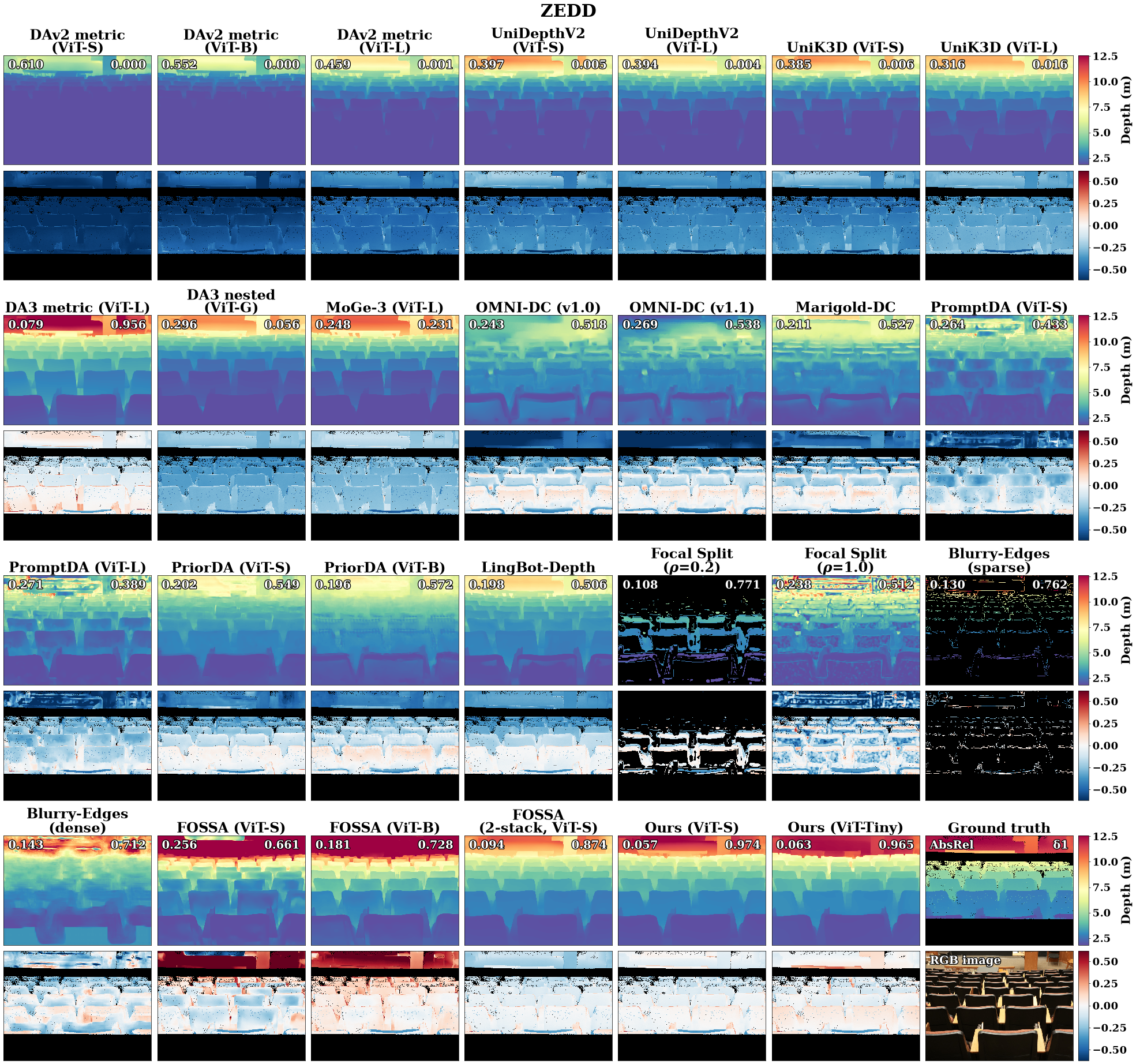}
    \caption{
        \textbf{Additional results on real-world ZEDD~\cite{zuo2026zero} data.}
    }
    \label{fig:zedd2}
\end{figure*}

\begin{figure*}[]
    \centering
    \includegraphics[width=\linewidth]{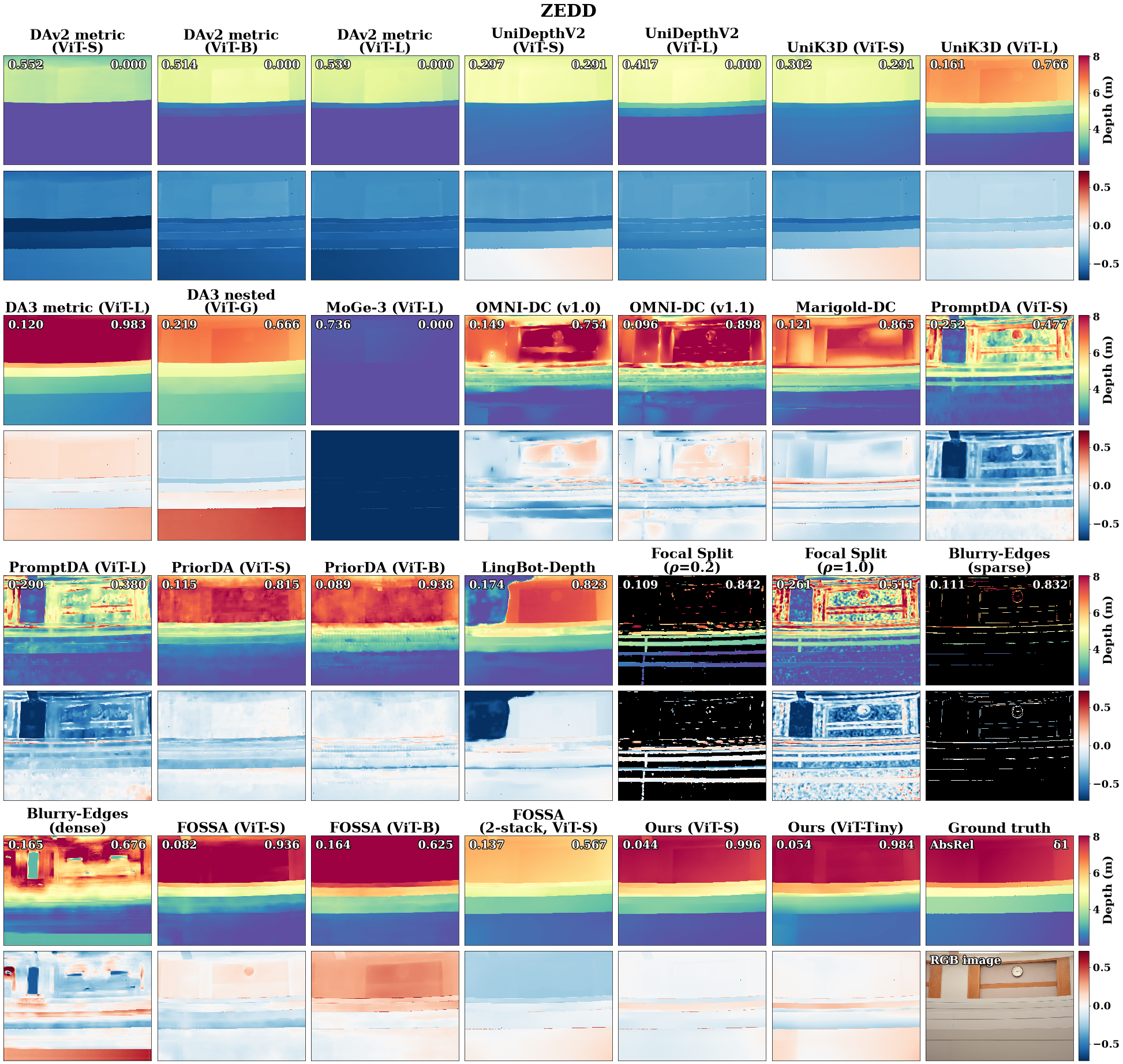}
    \caption{
        \textbf{Additional results on real-world ZEDD~\cite{zuo2026zero} data.}
    }
    \label{fig:zedd3}
\end{figure*}

\twocolumn[{%
\subsection{Qualitative results}
\label{app:qual}

\Cref{fig:hypersim1,fig:hypersim2,fig:hypersim3} show additional qualitative results on Hypersim~\cite{roberts2021hypersim}, \labelcref{fig:infinigen1,fig:infinigen2,fig:infinigen3} on Infinigen~\cite{raistrick2024infinigen}, and~\labelcref{fig:zedd1,fig:zedd2,fig:zedd3} on ZEDD~\cite{zuo2026zero}.

\vspace{1em}
\begin{center}
    \captionsetup{type=figure}
    \includegraphics[width=\linewidth]{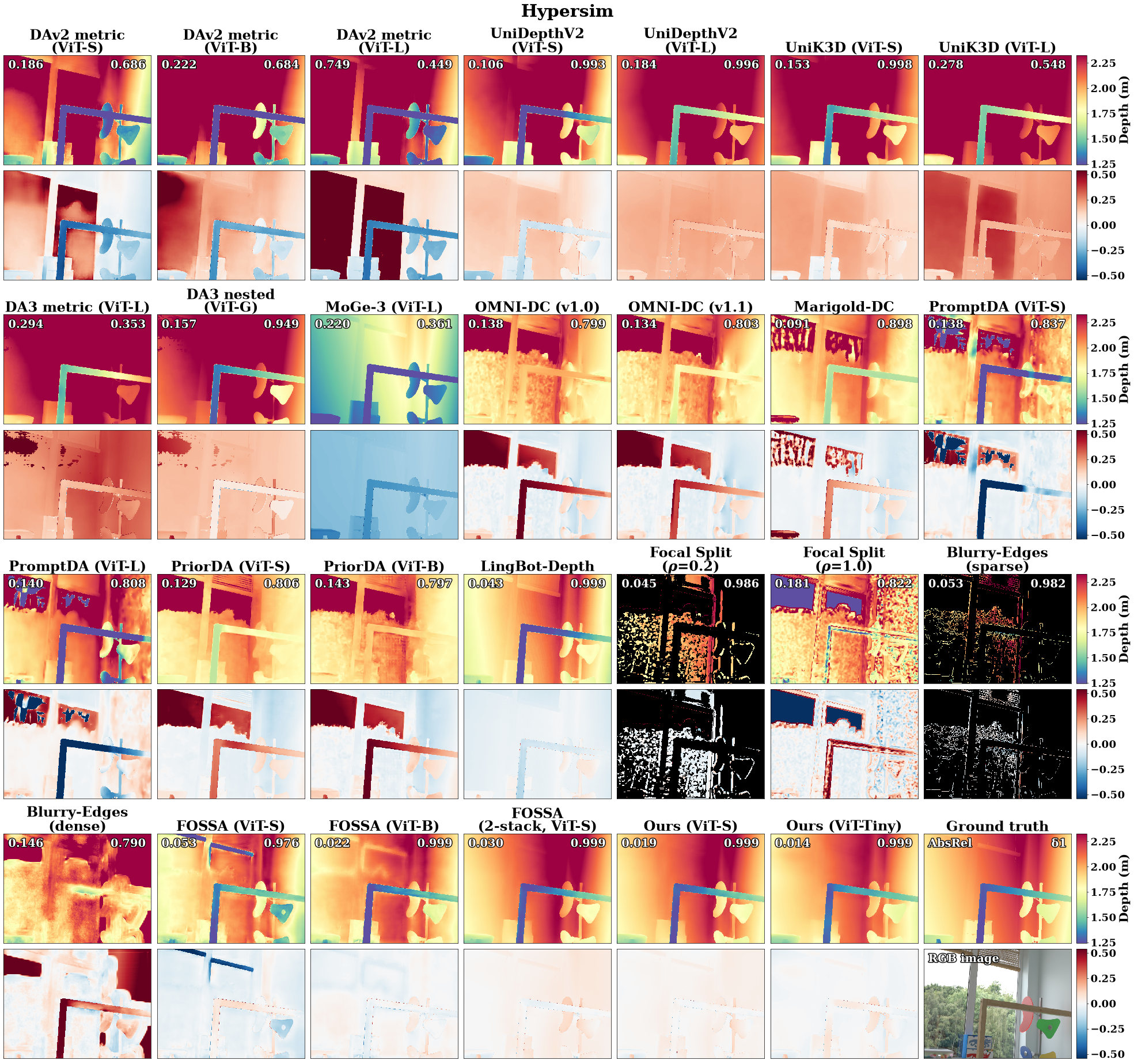}
    \caption{
        \textbf{Additional results on synthetic Hypersim~\cite{roberts2021hypersim} data.}
    }
    \label{fig:hypersim1}
\end{center}
\vspace{1em}
}]

\begin{figure*}[]
    \centering
    \includegraphics[width=0.75\linewidth]{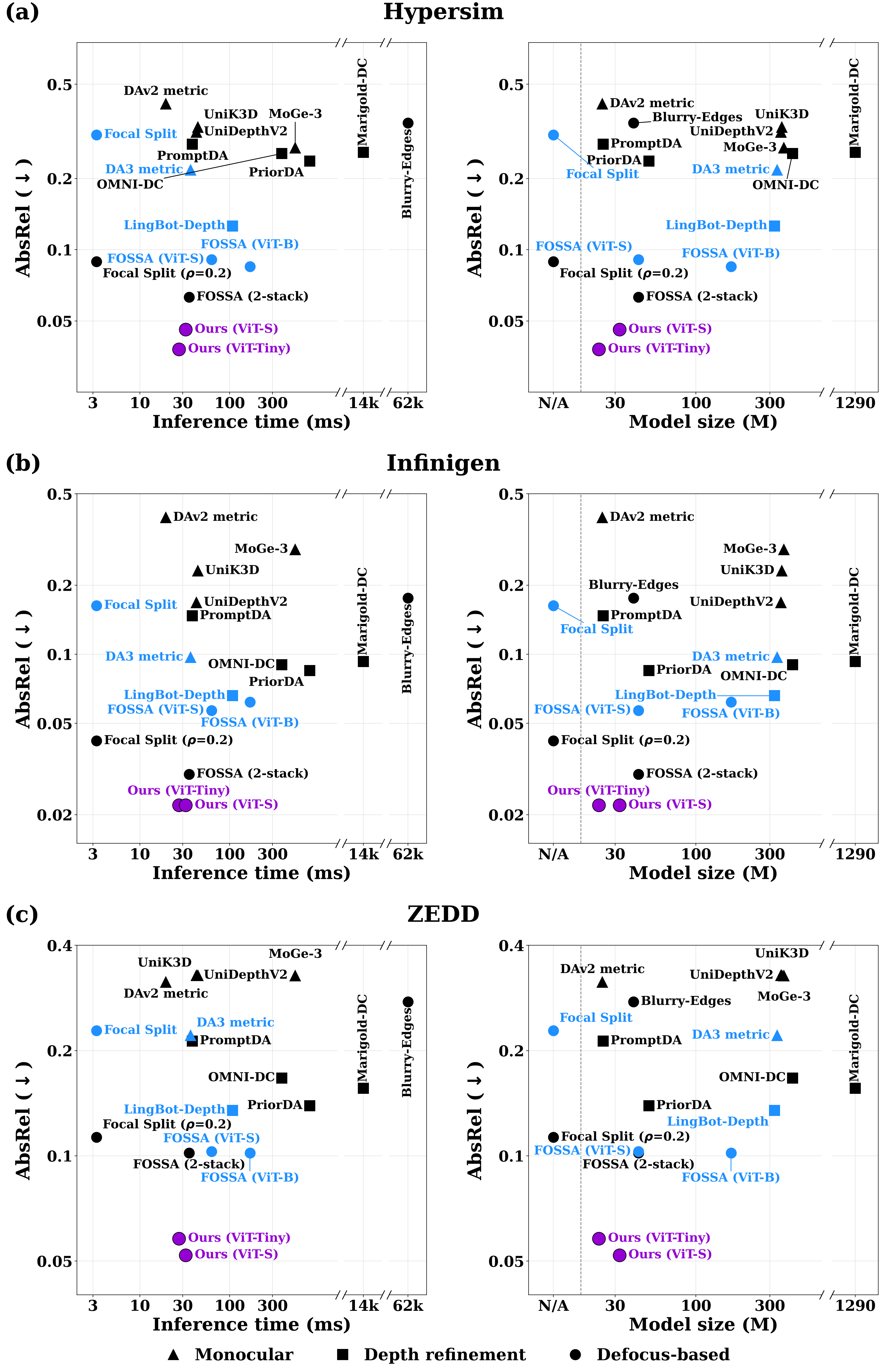}
    \caption{
        \textbf{Accuracy \vs inference time (top) and model size (bottom)} on (a) Hypersim~\cite{roberts2021hypersim}, (b) Infinigen~\cite{raistrick2024infinigen}, and (c) ZEDD~\cite{zuo2026zero}, extending~\cref{fig:teaser}b to all three datasets.
    }
    \label{fig:resource_performance}
\end{figure*}

\begin{figure*}[p]
    \centering
    \includegraphics[width=\linewidth]{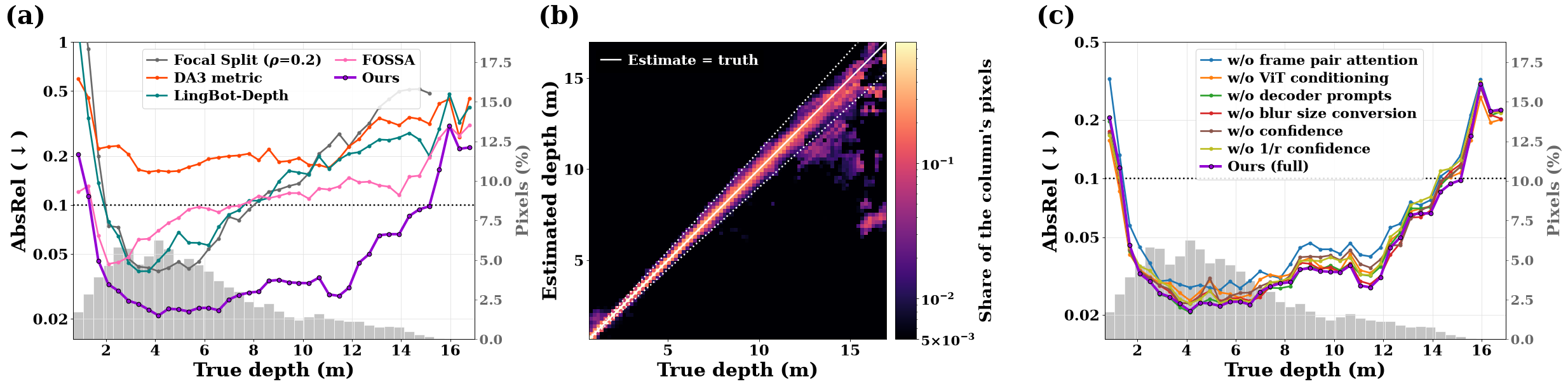}
    \caption{
        \textbf{Quantitative analysis} on Hypersim~\cite{roberts2021hypersim} (200 images), as in~\cref{fig:quant}.
        (a) Relative depth error against the true depth; the gray bars show the pixel depth distribution in the test set.
        (b) Heat map of our estimated depth against the true depth.
        (c) Ablation studies.
    }
    \label{fig:quant_hypersim}
    \vspace{6pt}
    \includegraphics[width=\linewidth]{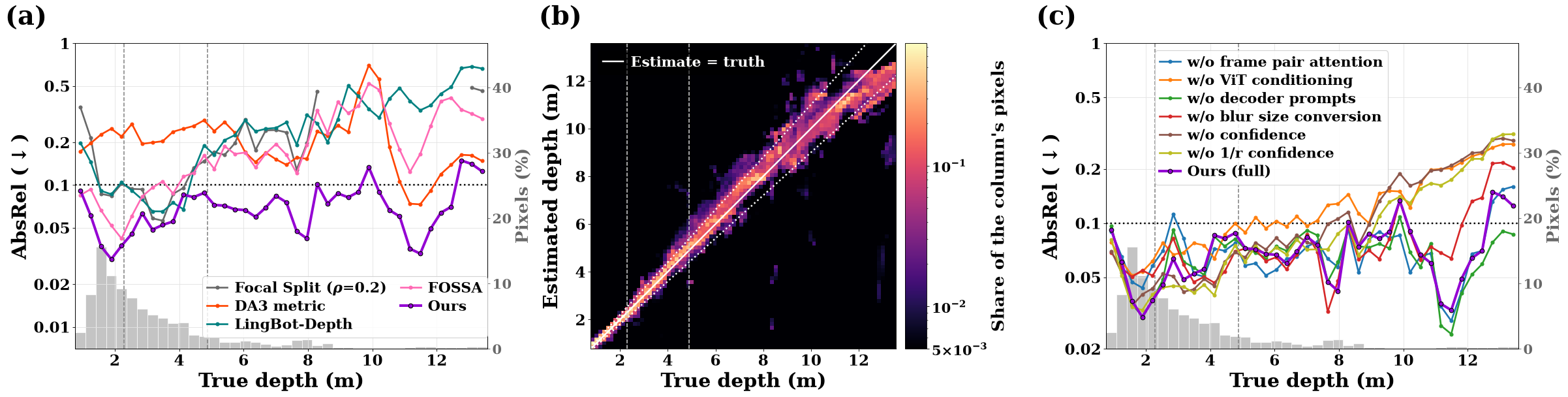}
    \caption{
        \textbf{Quantitative analysis} on ZEDD~\cite{zuo2026zero} (50 images), as in~\cref{fig:quant}.
        (a) Relative depth error against the true depth; the gray bars show the pixel depth distribution in the test set.
        (b) Heat map of our estimated depth against the true depth.
        (c) Ablation studies.
    }
    \label{fig:quant_zedd}
    \vspace{6pt}
    \includegraphics[width=\linewidth]{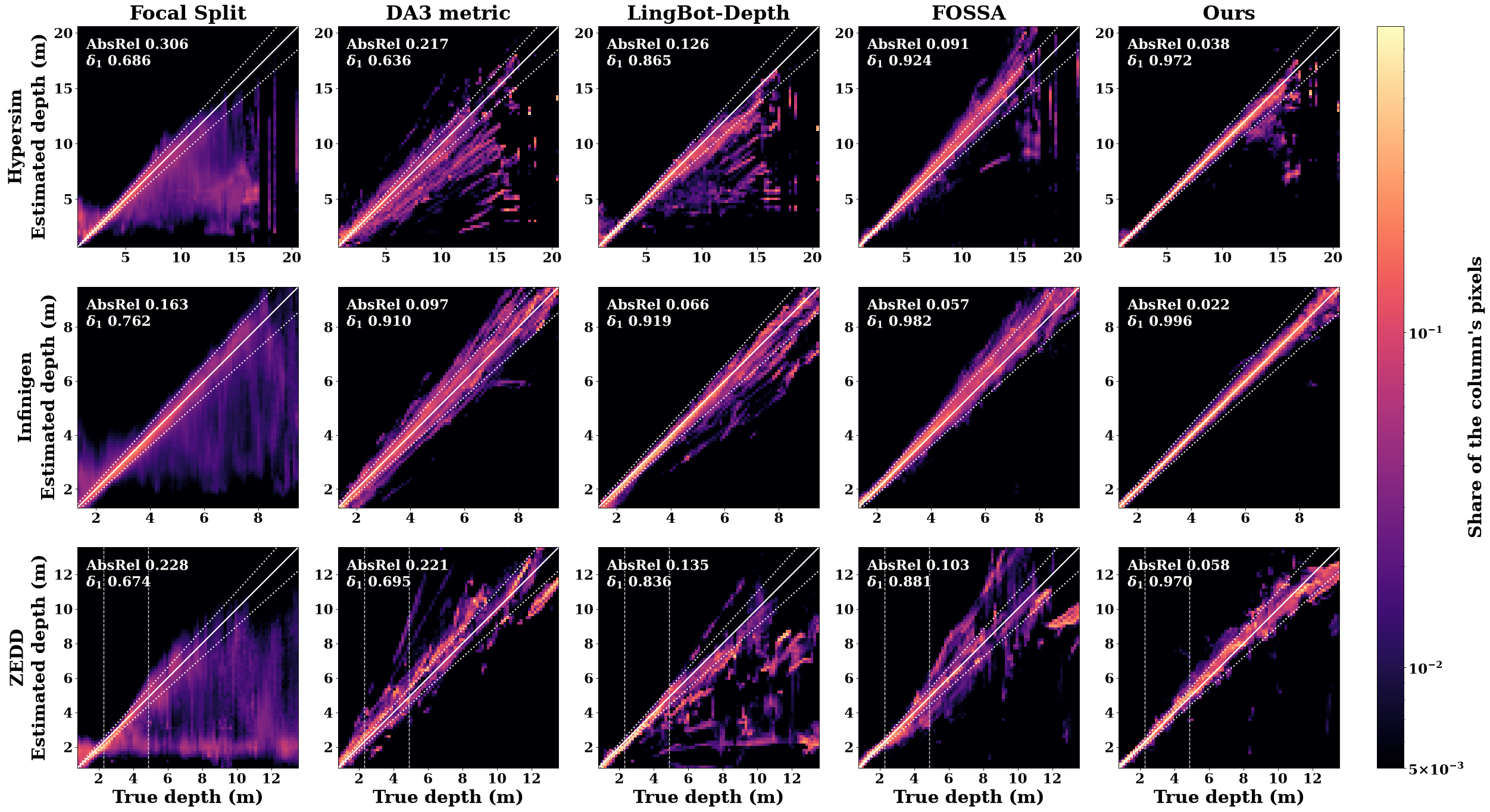}
    \caption{
        \textbf{2D error histograms on all three datasets.} Vertical dashed lines for ZEDD show the focal distances (2.29\,m and 4.88\,m).
    }
    \label{fig:heatmap}
\end{figure*}

\twocolumn[{%
\subsection{Quantitative results}
\label{app:quant}

\Cref{tab:results_err} extends~\cref{tab:results} with more model variants and the standard deviations of the mean. \Cref{fig:resource_performance} plots accuracy against inference time and model size, extending~\cref{fig:teaser}b. \Cref{fig:quant_hypersim,fig:quant_zedd} replot~\cref{fig:quant} on Hypersim~\cite{roberts2021hypersim} and ZEDD~\cite{zuo2026zero}.
\Cref{fig:heatmap} shows the histograms of predicted against true depth on all three datasets. Our method's histograms concentrate most tightly along the diagonal, indicating the highest accuracy.

\vspace{1em}
\begin{center}
  \captionsetup{type=table}
  \caption{
  \textbf{Extended version of~\cref{tab:results} with errors}: more model variants, and the mean $\pm$ standard deviation of the mean over the test samples, for the metrics and the inference time.}
  \label{tab:results_err}
  \footnotesize
  \setlength{\tabcolsep}{2.1pt}
  \newcommand{\ms}[2]{\begin{tabular}[c]{@{}c@{}}#1\\[-1pt]{\scriptsize $\pm$#2}\end{tabular}}
  \begin{tabular}{@{}c@{\hspace{4pt}}l ccc ccc ccc cc}
    \toprule
    & \multirow{2}{*}{\bf Method}
    & \multicolumn{3}{c}{\bf Hypersim (200)}
    & \multicolumn{3}{c}{\bf Infinigen (100)}
    & \multicolumn{3}{c}{\bf ZEDD (50)}
    & \multirow{2}{*}{\bf \shortstack{Model\\size (M)}}
    & \multirow{2}{*}{\bf \shortstack{Inference\\time (ms)}} \\
    \cmidrule(lr){3-5} \cmidrule(lr){6-8} \cmidrule(lr){9-11}
    & & \textbf{AbsRel} $\downarrow$ & $\boldsymbol{\delta_1}$ $\uparrow$ & \textbf{MAE (m)} $\downarrow$
    & \textbf{AbsRel} $\downarrow$ & $\boldsymbol{\delta_1}$ $\uparrow$ & \textbf{MAE (m)} $\downarrow$
    & \textbf{AbsRel} $\downarrow$ & $\boldsymbol{\delta_1}$ $\uparrow$ & \textbf{MAE (m)} $\downarrow$ & & \\
    \midrule
    \multirow{16}{*}{\rotatebox[origin=c]{90}{\footnotesize\bfseries Monocular}} & DAv2 metric~\cite{yang2024dav2} (ViT-S) & \cellcolor[RGB]{232,128,124}\ms{0.413}{0.014} & \cellcolor[RGB]{235,146,139}\ms{0.132}{0.018} & \cellcolor[RGB]{232,128,124}\ms{2.419}{0.112} & \cellcolor[RGB]{233,137,132}\ms{0.394}{0.009} & \cellcolor[RGB]{235,146,139}\ms{0.060}{0.017} & \cellcolor[RGB]{233,137,132}\ms{1.584}{0.063} & \cellcolor[RGB]{242,191,178}\ms{0.314}{0.023} & \cellcolor[RGB]{236,155,147}\ms{0.325}{0.049} & \cellcolor[RGB]{235,146,139}\ms{1.255}{0.200} & \cellcolor[RGB]{159,209,166}24.8 & \cellcolor[RGB]{159,209,166}\ms{19.4}{0.0} \\
     & DAv2 metric~\cite{yang2024dav2} (ViT-B) & \cellcolor[RGB]{233,137,132}\ms{0.393}{0.011} & \cellcolor[RGB]{233,137,132}\ms{0.125}{0.019} & \cellcolor[RGB]{233,137,132}\ms{2.322}{0.110} & \cellcolor[RGB]{235,146,139}\ms{0.390}{0.008} & \cellcolor[RGB]{233,137,132}\ms{0.048}{0.015} & \cellcolor[RGB]{235,146,139}\ms{1.565}{0.061} & \cellcolor[RGB]{240,182,171}\ms{0.324}{0.019} & \cellcolor[RGB]{233,137,132}\ms{0.210}{0.043} & \cellcolor[RGB]{236,155,147}\ms{1.251}{0.185} & \cellcolor[RGB]{249,236,217}97.5 & \cellcolor[RGB]{220,233,205}\ms{42.4}{0.0} \\
     & DAv2 metric~\cite{yang2024dav2} (ViT-L) & \cellcolor[RGB]{235,146,139}\ms{0.388}{0.010} & \cellcolor[RGB]{232,128,124}\ms{0.118}{0.017} & \cellcolor[RGB]{235,146,139}\ms{2.292}{0.103} & \cellcolor[RGB]{232,128,124}\ms{0.403}{0.008} & \cellcolor[RGB]{232,128,124}\ms{0.022}{0.010} & \cellcolor[RGB]{232,128,124}\ms{1.615}{0.061} & \cellcolor[RGB]{235,146,139}\ms{0.334}{0.017} & \cellcolor[RGB]{232,128,124}\ms{0.182}{0.039} & \cellcolor[RGB]{238,164,155}\ms{1.233}{0.167} & \cellcolor[RGB]{242,191,178}335.3 & \cellcolor[RGB]{247,227,210}\ms{120.2}{0.1} \\
     & UniDepthV2~\cite{piccinelli2025unidepthv2} (ViT-S) & \cellcolor[RGB]{238,164,155}\ms{0.340}{0.041} & \cellcolor[RGB]{239,173,163}\ms{0.437}{0.027} & \cellcolor[RGB]{238,164,155}\ms{1.716}{0.123} & \cellcolor[RGB]{239,173,163}\ms{0.204}{0.013} & \cellcolor[RGB]{238,164,155}\ms{0.574}{0.040} & \cellcolor[RGB]{239,173,163}\ms{0.775}{0.053} & \cellcolor[RGB]{232,128,124}\ms{0.422}{0.060} & \cellcolor[RGB]{238,164,155}\ms{0.328}{0.053} & \cellcolor[RGB]{232,128,124}\ms{1.475}{0.238} & \cellcolor[RGB]{189,220,186}34.2 & \cellcolor[RGB]{138,200,153}\ms{\underline{18.2}}{\underline{0.0}} \\
     & UniDepthV2~\cite{piccinelli2025unidepthv2} (ViT-L) & \cellcolor[RGB]{242,191,178}\ms{0.314}{0.023} & \cellcolor[RGB]{242,191,178}\ms{0.542}{0.029} & \cellcolor[RGB]{242,191,178}\ms{1.538}{0.118} & \cellcolor[RGB]{243,200,186}\ms{0.168}{0.012} & \cellcolor[RGB]{247,227,210}\ms{0.796}{0.032} & \cellcolor[RGB]{247,227,210}\ms{0.630}{0.042} & \cellcolor[RGB]{237,160,151}\ms{0.328}{0.049} & \cellcolor[RGB]{240,182,171}\ms{0.381}{0.058} & \cellcolor[RGB]{242,196,182}\ms{1.025}{0.148} & \cellcolor[RGB]{239,173,163}353.8 & \cellcolor[RGB]{230,237,212}\ms{42.5}{0.0} \\
     & UniK3D~\cite{piccinelli2025unik3d} (ViT-S) & \cellcolor[RGB]{240,182,171}\ms{0.325}{0.032} & \cellcolor[RGB]{240,182,171}\ms{0.458}{0.029} & \cellcolor[RGB]{239,173,163}\ms{1.664}{0.099} & \cellcolor[RGB]{240,182,171}\ms{0.195}{0.012} & \cellcolor[RGB]{239,173,163}\ms{0.614}{0.040} & \cellcolor[RGB]{240,182,171}\ms{0.728}{0.047} & \cellcolor[RGB]{233,137,132}\ms{0.381}{0.040} & \cellcolor[RGB]{239,173,163}\ms{0.364}{0.055} & \cellcolor[RGB]{233,137,132}\ms{1.325}{0.169} & \cellcolor[RGB]{199,224,192}35.4 & \cellcolor[RGB]{148,204,160}\ms{18.8}{0.0} \\
     & UniK3D~\cite{piccinelli2025unik3d} (ViT-L) & \cellcolor[RGB]{239,173,163}\ms{0.329}{0.027} & \cellcolor[RGB]{243,200,186}\ms{0.571}{0.029} & \cellcolor[RGB]{240,182,171}\ms{1.629}{0.137} & \cellcolor[RGB]{238,164,155}\ms{0.231}{0.016} & \cellcolor[RGB]{240,182,171}\ms{0.643}{0.041} & \cellcolor[RGB]{238,164,155}\ms{0.856}{0.051} & \cellcolor[RGB]{237,160,151}\ms{0.328}{0.049} & \cellcolor[RGB]{242,191,178}\ms{0.470}{0.061} & \cellcolor[RGB]{240,182,171}\ms{1.032}{0.159} & \cellcolor[RGB]{238,164,155}358.8 & \cellcolor[RGB]{240,241,219}\ms{44.1}{0.0} \\
     & DA3 metric~\cite{lin2026dav3} (ViT-L) & \cellcolor[RGB]{199,224,192}\ms{0.217}{0.013} & \cellcolor[RGB]{244,209,194}\ms{0.636}{0.028} & \cellcolor[RGB]{250,245,225}\ms{1.164}{0.084} & \cellcolor[RGB]{240,241,219}\ms{0.097}{0.007} & \cellcolor[RGB]{199,224,192}\ms{0.910}{0.018} & \cellcolor[RGB]{199,224,192}\ms{0.363}{0.024} & \cellcolor[RGB]{247,227,210}\ms{0.221}{0.025} & \cellcolor[RGB]{250,245,225}\ms{0.695}{0.050} & \cellcolor[RGB]{240,241,219}\ms{0.731}{0.111} & \cellcolor[RGB]{243,200,186}334.2 & \cellcolor[RGB]{199,224,192}\ms{36.6}{1.1} \\
     & DA3 nested~\cite{lin2026dav3} (ViT-G) & \cellcolor[RGB]{244,209,194}\ms{0.291}{0.013} & \cellcolor[RGB]{238,164,155}\ms{0.409}{0.030} & \cellcolor[RGB]{236,155,147}\ms{1.763}{0.107} & \cellcolor[RGB]{249,236,217}\ms{0.129}{0.010} & \cellcolor[RGB]{249,236,217}\ms{0.824}{0.031} & \cellcolor[RGB]{249,236,217}\ms{0.509}{0.041} & \cellcolor[RGB]{244,209,194}\ms{0.235}{0.021} & \cellcolor[RGB]{243,200,186}\ms{0.542}{0.058} & \cellcolor[RGB]{247,227,210}\ms{0.838}{0.114} & \cellcolor[RGB]{232,128,124}1689.8 & \cellcolor[RGB]{246,218,202}\ms{127.5}{0.1} \\
     & MoGe-3~\cite{kong2026moge3} (ViT-L) & \cellcolor[RGB]{249,236,217}\ms{0.269}{0.013} & \cellcolor[RGB]{236,155,147}\ms{0.246}{0.023} & \cellcolor[RGB]{243,200,186}\ms{1.439}{0.057} & \cellcolor[RGB]{236,155,147}\ms{0.286}{0.009} & \cellcolor[RGB]{236,155,147}\ms{0.200}{0.030} & \cellcolor[RGB]{236,155,147}\ms{1.116}{0.048} & \cellcolor[RGB]{239,173,163}\ms{0.327}{0.023} & \cellcolor[RGB]{235,146,139}\ms{0.314}{0.056} & \cellcolor[RGB]{239,173,163}\ms{1.117}{0.159} & \cellcolor[RGB]{236,155,147}370.3 & \cellcolor[RGB]{239,173,163}\ms{537.0}{2.2} \\
    \midrule
    \multirow{11}{*}{\rotatebox[origin=c]{90}{\footnotesize\bfseries Depth refinement}} & OMNI-DC~\cite{zuo2025omni} (v1.0) & \cellcolor[RGB]{247,227,210}\ms{0.272}{0.042} & \cellcolor[RGB]{240,241,219}\ms{0.745}{0.014} & \cellcolor[RGB]{240,241,219}\ms{1.094}{0.064} & \cellcolor[RGB]{250,245,225}\ms{0.106}{0.007} & \cellcolor[RGB]{250,245,225}\ms{0.858}{0.014} & \cellcolor[RGB]{250,245,225}\ms{0.464}{0.035} & \cellcolor[RGB]{240,241,219}\ms{0.178}{0.021} & \cellcolor[RGB]{240,241,219}\ms{0.777}{0.031} & \cellcolor[RGB]{250,245,225}\ms{0.775}{0.159} & \cellcolor[RGB]{250,245,225}85.4 & \cellcolor[RGB]{242,191,178}\ms{240.7}{3.1} \\
     & OMNI-DC~\cite{zuo2025omni} (v1.1) & \cellcolor[RGB]{230,237,212}\ms{0.255}{0.038} & \cellcolor[RGB]{230,237,212}\ms{0.772}{0.014} & \cellcolor[RGB]{230,237,212}\ms{1.016}{0.060} & \cellcolor[RGB]{220,233,205}\ms{0.090}{0.006} & \cellcolor[RGB]{220,233,205}\ms{0.899}{0.013} & \cellcolor[RGB]{230,237,212}\ms{0.394}{0.032} & \cellcolor[RGB]{230,237,212}\ms{0.167}{0.022} & \cellcolor[RGB]{230,237,212}\ms{0.804}{0.032} & \cellcolor[RGB]{230,237,212}\ms{0.698}{0.146} & \cellcolor[RGB]{235,146,139}420.7 & \cellcolor[RGB]{240,182,171}\ms{380.0}{3.1} \\
     & Marigold-DC~\cite{viola2025marigold} & \cellcolor[RGB]{240,241,219}\ms{0.258}{0.038} & \cellcolor[RGB]{220,233,205}\ms{0.774}{0.013} & \cellcolor[RGB]{220,233,205}\ms{0.977}{0.056} & \cellcolor[RGB]{230,237,212}\ms{0.093}{0.006} & \cellcolor[RGB]{240,241,219}\ms{0.881}{0.014} & \cellcolor[RGB]{240,241,219}\ms{0.395}{0.033} & \cellcolor[RGB]{220,233,205}\ms{0.156}{0.019} & \cellcolor[RGB]{209,228,199}\ms{0.820}{0.028} & \cellcolor[RGB]{209,228,199}\ms{0.668}{0.138} & \cellcolor[RGB]{233,137,132}1290.0 & \cellcolor[RGB]{235,146,139}\ms{14168.7}{3.0} \\
     & PromptDA~\cite{lin2025prompting} (ViT-S) & \cellcolor[RGB]{246,218,202}\ms{0.279}{0.035} & \cellcolor[RGB]{247,222,206}\ms{0.680}{0.016} & \cellcolor[RGB]{246,218,202}\ms{1.305}{0.076} & \cellcolor[RGB]{246,218,202}\ms{0.147}{0.010} & \cellcolor[RGB]{243,200,186}\ms{0.774}{0.018} & \cellcolor[RGB]{243,200,186}\ms{0.652}{0.052} & \cellcolor[RGB]{250,245,225}\ms{0.213}{0.021} & \cellcolor[RGB]{249,236,217}\ms{0.691}{0.036} & \cellcolor[RGB]{244,209,194}\ms{0.980}{0.205} & \cellcolor[RGB]{169,213,173}25.1 & \cellcolor[RGB]{209,228,199}\ms{38.4}{0.1} \\
     & PromptDA~\cite{lin2025prompting} (ViT-L) & \cellcolor[RGB]{250,245,225}\ms{0.266}{0.034} & \cellcolor[RGB]{247,222,206}\ms{0.680}{0.017} & \cellcolor[RGB]{247,227,210}\ms{1.298}{0.079} & \cellcolor[RGB]{247,227,210}\ms{0.143}{0.010} & \cellcolor[RGB]{244,209,194}\ms{0.777}{0.019} & \cellcolor[RGB]{244,209,194}\ms{0.650}{0.056} & \cellcolor[RGB]{249,236,217}\ms{0.220}{0.022} & \cellcolor[RGB]{247,227,210}\ms{0.686}{0.039} & \cellcolor[RGB]{242,196,182}\ms{1.025}{0.219} & \cellcolor[RGB]{240,182,171}340.0 & \cellcolor[RGB]{243,200,186}\ms{168.7}{0.1} \\
     & PriorDA~\cite{wangdepth2026} (ViT-S) & \cellcolor[RGB]{209,228,199}\ms{0.237}{0.033} & \cellcolor[RGB]{209,228,199}\ms{0.796}{0.014} & \cellcolor[RGB]{209,228,199}\ms{0.930}{0.056} & \cellcolor[RGB]{209,228,199}\ms{0.085}{0.006} & \cellcolor[RGB]{230,237,212}\ms{0.889}{0.015} & \cellcolor[RGB]{215,230,202}\ms{0.381}{0.036} & \cellcolor[RGB]{199,224,192}\ms{0.139}{0.018} & \cellcolor[RGB]{189,220,186}\ms{0.837}{0.032} & \cellcolor[RGB]{189,220,186}\ms{0.613}{0.124} & \cellcolor[RGB]{240,241,219}49.6 & \cellcolor[RGB]{236,155,147}\ms{778.8}{7.7} \\
     & PriorDA~\cite{wangdepth2026} (ViT-B) & \cellcolor[RGB]{220,233,205}\ms{0.244}{0.037} & \cellcolor[RGB]{199,224,192}\ms{0.802}{0.014} & \cellcolor[RGB]{199,224,192}\ms{0.894}{0.053} & \cellcolor[RGB]{199,224,192}\ms{0.083}{0.006} & \cellcolor[RGB]{209,228,199}\ms{0.903}{0.014} & \cellcolor[RGB]{189,220,186}\ms{0.358}{0.031} & \cellcolor[RGB]{209,228,199}\ms{0.153}{0.019} & \cellcolor[RGB]{220,233,205}\ms{0.816}{0.032} & \cellcolor[RGB]{199,224,192}\ms{0.646}{0.140} & \cellcolor[RGB]{246,218,202}194.8 & \cellcolor[RGB]{238,164,155}\ms{774.8}{0.8} \\
     & LingBot-Depth~\cite{tan2026masked} & \cellcolor[RGB]{179,217,179}\ms{0.126}{0.013} & \cellcolor[RGB]{179,217,179}\ms{0.865}{0.013} & \cellcolor[RGB]{179,217,179}\ms{0.683}{0.046} & \cellcolor[RGB]{179,217,179}\ms{0.066}{0.006} & \cellcolor[RGB]{189,220,186}\ms{0.919}{0.017} & \cellcolor[RGB]{169,213,173}\ms{0.268}{0.030} & \cellcolor[RGB]{189,220,186}\ms{0.135}{0.016} & \cellcolor[RGB]{199,224,192}\ms{0.836}{0.033} & \cellcolor[RGB]{220,233,205}\ms{0.669}{0.180} & \cellcolor[RGB]{244,209,194}321.2 & \cellcolor[RGB]{249,236,217}\ms{107.7}{0.3} \\
    \midrule
    \multirow{20}{*}{\rotatebox[origin=c]{90}{\footnotesize\bfseries Defocus-based}} & Focal Split~\cite{luo2025focal} ($\rho = 0.2$) & \cellcolor[RGB]{159,209,166}\ms{0.089}{0.008} & \cellcolor[RGB]{159,209,166}\ms{0.933}{0.008} & \cellcolor[RGB]{138,200,153}\ms{0.410}{0.036} & \cellcolor[RGB]{148,204,160}\ms{0.042}{0.002} & \cellcolor[RGB]{148,204,160}\ms{0.988}{0.003} & \cellcolor[RGB]{148,204,160}\ms{0.161}{0.010} & \cellcolor[RGB]{169,213,173}\ms{0.113}{0.011} & \cellcolor[RGB]{159,209,166}\ms{0.900}{0.018} & \cellcolor[RGB]{138,200,153}\ms{0.381}{0.071} & \cellcolor[RGB]{123,194,143}\textbf{N/A} & \cellcolor[RGB]{123,194,143}\ms{\textbf{3.3}}{\textbf{0.0}} \\
     & Focal Split~\cite{luo2025focal} ($\rho = 1.0$) & \cellcolor[RGB]{243,200,186}\ms{0.306}{0.037} & \cellcolor[RGB]{249,236,217}\ms{0.686}{0.014} & \cellcolor[RGB]{244,209,194}\ms{1.320}{0.070} & \cellcolor[RGB]{244,209,194}\ms{0.163}{0.009} & \cellcolor[RGB]{242,191,178}\ms{0.762}{0.015} & \cellcolor[RGB]{242,191,178}\ms{0.682}{0.045} & \cellcolor[RGB]{246,218,202}\ms{0.228}{0.020} & \cellcolor[RGB]{244,209,194}\ms{0.674}{0.030} & \cellcolor[RGB]{246,218,202}\ms{0.956}{0.181} & \cellcolor[RGB]{123,194,143}\textbf{N/A} & \cellcolor[RGB]{123,194,143}\ms{\textbf{3.3}}{\textbf{0.0}} \\
     & Blurry-Edges~\cite{xu2025blurry} (sparse) & \cellcolor[RGB]{189,220,186}\ms{0.159}{0.022} & \cellcolor[RGB]{189,220,186}\ms{0.851}{0.011} & \cellcolor[RGB]{189,220,186}\ms{0.750}{0.042} & \cellcolor[RGB]{189,220,186}\ms{0.081}{0.004} & \cellcolor[RGB]{179,217,179}\ms{0.925}{0.007} & \cellcolor[RGB]{215,230,202}\ms{0.381}{0.026} & \cellcolor[RGB]{179,217,179}\ms{0.118}{0.008} & \cellcolor[RGB]{179,217,179}\ms{0.845}{0.022} & \cellcolor[RGB]{179,217,179}\ms{0.551}{0.090} & \cellcolor[RGB]{138,200,153}\underline{8.3} & \cellcolor[RGB]{233,137,132}\ms{61815.7}{585.9} \\
     & Blurry-Edges~\cite{xu2025blurry} (dense) & \cellcolor[RGB]{236,155,147}\ms{0.343}{0.048} & \cellcolor[RGB]{250,245,225}\ms{0.701}{0.015} & \cellcolor[RGB]{249,236,217}\ms{1.181}{0.062} & \cellcolor[RGB]{242,191,178}\ms{0.176}{0.013} & \cellcolor[RGB]{246,218,202}\ms{0.789}{0.012} & \cellcolor[RGB]{246,218,202}\ms{0.632}{0.032} & \cellcolor[RGB]{243,200,186}\ms{0.276}{0.030} & \cellcolor[RGB]{246,218,202}\ms{0.677}{0.027} & \cellcolor[RGB]{249,236,217}\ms{0.833}{0.120} & \cellcolor[RGB]{209,228,199}39.4 & \cellcolor[RGB]{232,128,124}\ms{62445.6}{591.6} \\
     & FOSSA~\cite{zuo2026zero} (ViT-S) & \cellcolor[RGB]{169,213,173}\ms{0.091}{0.004} & \cellcolor[RGB]{169,213,173}\ms{0.924}{0.009} & \cellcolor[RGB]{169,213,173}\ms{0.572}{0.033} & \cellcolor[RGB]{159,209,166}\ms{0.057}{0.002} & \cellcolor[RGB]{169,213,173}\ms{0.982}{0.003} & \cellcolor[RGB]{159,209,166}\ms{0.260}{0.015} & \cellcolor[RGB]{159,209,166}\ms{0.103}{0.010} & \cellcolor[RGB]{169,213,173}\ms{0.881}{0.026} & \cellcolor[RGB]{169,213,173}\ms{0.496}{0.101} & \cellcolor[RGB]{225,235,209}42.5 & \cellcolor[RGB]{250,245,225}\ms{63.1}{0.0} \\
     & FOSSA~\cite{zuo2026zero} (ViT-B) & \cellcolor[RGB]{148,204,160}\ms{0.085}{0.004} & \cellcolor[RGB]{148,204,160}\ms{0.948}{0.007} & \cellcolor[RGB]{159,209,166}\ms{0.544}{0.034} & \cellcolor[RGB]{169,213,173}\ms{0.062}{0.003} & \cellcolor[RGB]{159,209,166}\ms{0.986}{0.003} & \cellcolor[RGB]{179,217,179}\ms{0.292}{0.019} & \cellcolor[RGB]{143,202,156}\ms{0.102}{0.010} & \cellcolor[RGB]{138,200,153}\ms{0.906}{0.023} & \cellcolor[RGB]{159,209,166}\ms{0.489}{0.095} & \cellcolor[RGB]{247,227,210}168.4 & \cellcolor[RGB]{244,209,194}\ms{168.1}{0.1} \\
     & FOSSA~\cite{zuo2026zero} (2-stack, ViT-S) & \cellcolor[RGB]{138,200,153}\ms{0.063}{0.004} & \cellcolor[RGB]{138,200,153}\ms{0.957}{0.007} & \cellcolor[RGB]{148,204,160}\ms{0.431}{0.032} & \cellcolor[RGB]{138,200,153}\ms{\underline{0.030}}{\underline{0.001}} & \cellcolor[RGB]{123,194,143}\ms{\textbf{0.998}}{\textbf{0.000}} & \cellcolor[RGB]{138,200,153}\ms{0.130}{0.009} & \cellcolor[RGB]{143,202,156}\ms{0.102}{0.010} & \cellcolor[RGB]{148,204,160}\ms{0.903}{0.028} & \cellcolor[RGB]{148,204,160}\ms{0.426}{0.116} & \cellcolor[RGB]{225,235,209}42.5 & \cellcolor[RGB]{189,220,186}\ms{35.3}{0.0} \\
     & \textbf{Ours (ViT-S)} & \cellcolor[RGB]{128,196,146}\ms{\underline{0.046}}{\underline{0.003}} & \cellcolor[RGB]{128,196,146}\ms{\underline{0.969}}{\underline{0.006}} & \cellcolor[RGB]{128,196,146}\ms{\underline{0.271}}{\underline{0.018}} & \cellcolor[RGB]{123,194,143}\ms{\textbf{0.022}}{\textbf{0.001}} & \cellcolor[RGB]{123,194,143}\ms{\textbf{0.998}}{\textbf{0.000}} & \cellcolor[RGB]{118,192,140}\ms{\textbf{0.089}}{\textbf{0.004}} & \cellcolor[RGB]{118,192,140}\ms{\textbf{0.052}}{\textbf{0.005}} & \cellcolor[RGB]{118,192,140}\ms{\textbf{0.975}}{\textbf{0.007}} & \cellcolor[RGB]{118,192,140}\ms{\textbf{0.215}}{\textbf{0.052}} & \cellcolor[RGB]{179,217,179}32.0 & \cellcolor[RGB]{179,217,179}\ms{32.4}{0.0} \\
     & \textbf{Ours (ViT-Tiny)} & \cellcolor[RGB]{118,192,140}\ms{\textbf{0.038}}{\textbf{0.004}} & \cellcolor[RGB]{118,192,140}\ms{\textbf{0.972}}{\textbf{0.006}} & \cellcolor[RGB]{118,192,140}\ms{\textbf{0.198}}{\textbf{0.012}} & \cellcolor[RGB]{123,194,143}\ms{\textbf{0.022}}{\textbf{0.001}} & \cellcolor[RGB]{138,200,153}\ms{\underline{0.996}}{\underline{0.001}} & \cellcolor[RGB]{128,196,146}\ms{\underline{0.090}}{\underline{0.005}} & \cellcolor[RGB]{128,196,146}\ms{\underline{0.058}}{\underline{0.004}} & \cellcolor[RGB]{128,196,146}\ms{\underline{0.970}}{\underline{0.005}} & \cellcolor[RGB]{128,196,146}\ms{\underline{0.229}}{\underline{0.037}} & \cellcolor[RGB]{148,204,160}23.6 & \cellcolor[RGB]{169,213,173}\ms{27.3}{0.0} \\
    \bottomrule
  \end{tabular}
\end{center}
\vspace{1em}
}]

\clearpage
\subsection{Ablation studies}
\label{app:ablation}

\begin{table*}[t]
  \centering
  \caption{
    \textbf{Ablation studies} of~\cref{tab:ablation} on Hypersim~\cite{roberts2021hypersim}, Infinigen~\cite{raistrick2024infinigen}, and ZEDD~\cite{zuo2026zero}.
    The number of test samples is provided in parentheses for each dataset.
    Ours (ViT-Tiny) is our full model in~\cref{tab:results}. Errors are the standard deviation of the mean over the test samples.
  }
  \label{tab:ablation_supp}
  \footnotesize
  \setlength{\tabcolsep}{2.4pt}
  \newcommand{\ms}[2]{\begin{tabular}[c]{@{}c@{}}#1\\[-1pt]{\scriptsize $\pm$#2}\end{tabular}}
  \begin{tabular}{l ccc ccc ccc cc}
    \toprule
    \multirow{2}{*}{\bf Method}
    & \multicolumn{3}{c}{\bf Hypersim (200)}
    & \multicolumn{3}{c}{\bf Infinigen (100)}
    & \multicolumn{3}{c}{\bf ZEDD (50)}
    & \multirow{2}{*}{\bf \shortstack{Model\\size (M)}}
    & \multirow{2}{*}{\bf \shortstack{Inference\\time (ms)}} \\
    \cmidrule(lr){2-4} \cmidrule(lr){5-7} \cmidrule(lr){8-10}
    & \textbf{AbsRel} $\downarrow$ & $\boldsymbol{\delta_1}$ $\uparrow$ & \textbf{MAE (m)} $\downarrow$
    & \textbf{AbsRel} $\downarrow$ & $\boldsymbol{\delta_1}$ $\uparrow$ & \textbf{MAE (m)} $\downarrow$
    & \textbf{AbsRel} $\downarrow$ & $\boldsymbol{\delta_1}$ $\uparrow$ & \textbf{MAE (m)} $\downarrow$ & & \\
    \midrule
    Ours (w/o frame-pair attention) & \cellcolor[RGB]{237,161,153}\ms{0.047}{0.004} & \cellcolor[RGB]{237,161,153}\ms{0.963}{0.006} & \cellcolor[RGB]{237,161,153}\ms{0.245}{0.014} & \cellcolor[RGB]{237,161,153}\ms{0.027}{0.001} & \cellcolor[RGB]{231,237,213}\ms{\textbf{0.996}}{\textbf{0.001}} & \cellcolor[RGB]{237,161,153}\ms{0.115}{0.006} & \cellcolor[RGB]{242,195,182}\ms{0.068}{0.006} & \cellcolor[RGB]{250,245,225}\ms{0.954}{0.010} & \cellcolor[RGB]{193,222,188}\ms{0.254}{0.038} & \cellcolor[RGB]{118,192,140}\textbf{18.4} & \cellcolor[RGB]{118,192,140}\ms{\textbf{22.7}}{\textbf{0.0}} \\
    Ours (w/o ViT conditioning) & \cellcolor[RGB]{245,212,196}\ms{0.039}{0.003} & \cellcolor[RGB]{212,230,201}\ms{0.973}{0.005} & \cellcolor[RGB]{231,237,213}\ms{0.216}{0.013} & \cellcolor[RGB]{242,195,182}\ms{0.025}{0.001} & \cellcolor[RGB]{231,237,213}\ms{\textbf{0.996}}{\textbf{0.001}} & \cellcolor[RGB]{242,195,182}\ms{0.105}{0.005} & \cellcolor[RGB]{237,161,153}\ms{0.080}{0.006} & \cellcolor[RGB]{237,161,153}\ms{0.934}{0.020} & \cellcolor[RGB]{237,161,153}\ms{0.373}{0.072} & \cellcolor[RGB]{156,207,164}\underline{22.8} & \cellcolor[RGB]{156,207,164}\ms{\underline{24.5}}{\underline{0.0}} \\
    Ours (w/o DPT prompts) & \cellcolor[RGB]{137,200,152}\ms{\textbf{0.037}}{\textbf{0.003}} & \cellcolor[RGB]{212,230,201}\ms{0.973}{0.005} & \cellcolor[RGB]{193,222,188}\ms{0.204}{0.013} & \cellcolor[RGB]{137,200,152}\ms{\textbf{0.022}}{\textbf{0.001}} & \cellcolor[RGB]{231,237,213}\ms{\textbf{0.996}}{\textbf{0.001}} & \cellcolor[RGB]{137,200,152}\ms{\textbf{0.090}}{\textbf{0.004}} & \cellcolor[RGB]{193,222,188}\ms{\underline{0.059}}{\underline{0.005}} & \cellcolor[RGB]{193,222,188}\ms{0.961}{0.009} & \cellcolor[RGB]{118,192,140}\ms{\textbf{0.226}}{\textbf{0.030}} & \cellcolor[RGB]{193,222,188}23.3 & \cellcolor[RGB]{231,237,213}\ms{26.4}{0.0} \\
    Ours (w/o blur size conversion) & \cellcolor[RGB]{137,200,152}\ms{\textbf{0.037}}{\textbf{0.003}} & \cellcolor[RGB]{118,192,140}\ms{\textbf{0.976}}{\textbf{0.005}} & \cellcolor[RGB]{156,207,164}\ms{\underline{0.203}}{\underline{0.012}} & \cellcolor[RGB]{231,237,213}\ms{\underline{0.023}}{\underline{0.001}} & \cellcolor[RGB]{231,237,213}\ms{\textbf{0.996}}{\textbf{0.001}} & \cellcolor[RGB]{193,222,188}\ms{\underline{0.094}}{\underline{0.005}} & \cellcolor[RGB]{247,228,211}\ms{0.063}{0.005} & \cellcolor[RGB]{156,207,164}\ms{\underline{0.963}}{\underline{0.008}} & \cellcolor[RGB]{231,237,213}\ms{0.255}{0.049} & \cellcolor[RGB]{242,195,182}23.6 & \cellcolor[RGB]{245,212,196}\ms{27.3}{0.0} \\
    Ours (w/o confidence) & \cellcolor[RGB]{245,212,196}\ms{0.039}{0.003} & \cellcolor[RGB]{156,207,164}\ms{\underline{0.974}}{\underline{0.005}} & \cellcolor[RGB]{245,212,196}\ms{0.217}{0.013} & \cellcolor[RGB]{231,237,213}\ms{\underline{0.023}}{\underline{0.001}} & \cellcolor[RGB]{231,237,213}\ms{\textbf{0.996}}{\textbf{0.001}} & \cellcolor[RGB]{247,228,211}\ms{0.099}{0.005} & \cellcolor[RGB]{231,237,213}\ms{0.062}{0.006} & \cellcolor[RGB]{242,195,182}\ms{0.947}{0.019} & \cellcolor[RGB]{242,195,182}\ms{0.313}{0.074} & \cellcolor[RGB]{242,195,182}23.6 & \cellcolor[RGB]{237,161,153}\ms{27.4}{0.0} \\
    Ours (w/o $1/r$ confidence) & \cellcolor[RGB]{212,230,201}\ms{\underline{0.038}}{\underline{0.003}} & \cellcolor[RGB]{245,212,196}\ms{0.972}{0.005} & \cellcolor[RGB]{245,212,196}\ms{0.217}{0.014} & \cellcolor[RGB]{231,237,213}\ms{\underline{0.023}}{\underline{0.001}} & \cellcolor[RGB]{231,237,213}\ms{\textbf{0.996}}{\textbf{0.001}} & \cellcolor[RGB]{231,237,213}\ms{0.098}{0.005} & \cellcolor[RGB]{137,200,152}\ms{\textbf{0.058}}{\textbf{0.006}} & \cellcolor[RGB]{250,245,225}\ms{0.954}{0.017} & \cellcolor[RGB]{247,228,211}\ms{0.288}{0.071} & \cellcolor[RGB]{242,195,182}23.6 & \cellcolor[RGB]{193,222,188}\ms{26.3}{0.0} \\
    Ours (w/o randomized optics) & \cellcolor[RGB]{232,128,124}\ms{0.212}{0.018} & \cellcolor[RGB]{232,128,124}\ms{0.703}{0.028} & \cellcolor[RGB]{232,128,124}\ms{0.989}{0.071} & \cellcolor[RGB]{232,128,124}\ms{0.264}{0.029} & \cellcolor[RGB]{232,128,124}\ms{0.652}{0.042} & \cellcolor[RGB]{232,128,124}\ms{1.049}{0.125} & \cellcolor[RGB]{232,128,124}\ms{0.716}{0.018} & \cellcolor[RGB]{232,128,124}\ms{0.025}{0.013} & \cellcolor[RGB]{232,128,124}\ms{2.111}{0.130} & \cellcolor[RGB]{242,195,182}23.6 & \cellcolor[RGB]{232,128,124}\ms{27.5}{0.0} \\
    \midrule
    \textbf{Ours (ViT-Tiny)} & \cellcolor[RGB]{212,230,201}\ms{\underline{0.038}}{\underline{0.004}} & \cellcolor[RGB]{245,212,196}\ms{0.972}{0.006} & \cellcolor[RGB]{118,192,140}\ms{\textbf{0.198}}{\textbf{0.012}} & \cellcolor[RGB]{137,200,152}\ms{\textbf{0.022}}{\textbf{0.001}} & \cellcolor[RGB]{231,237,213}\ms{\textbf{0.996}}{\textbf{0.001}} & \cellcolor[RGB]{137,200,152}\ms{\textbf{0.090}}{\textbf{0.005}} & \cellcolor[RGB]{137,200,152}\ms{\textbf{0.058}}{\textbf{0.004}} & \cellcolor[RGB]{118,192,140}\ms{\textbf{0.970}}{\textbf{0.005}} & \cellcolor[RGB]{156,207,164}\ms{\underline{0.229}}{\underline{0.037}} & \cellcolor[RGB]{242,195,182}23.6 & \cellcolor[RGB]{245,212,196}\ms{27.3}{0.0} \\
    \bottomrule
  \end{tabular}
\end{table*}

\begin{figure*}
    \centering
    \includegraphics[width=\linewidth]{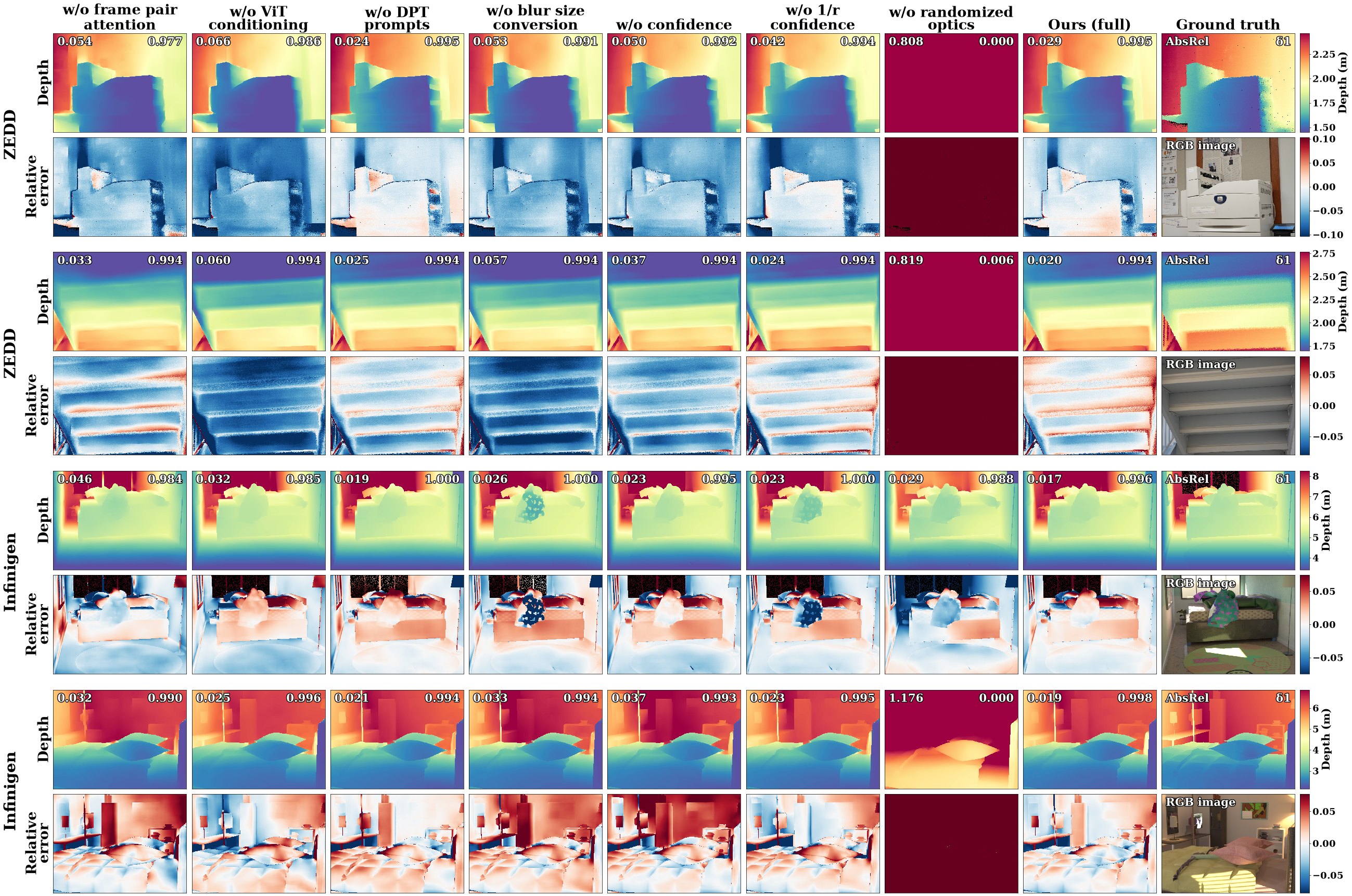}
    \caption{
        \textbf{Extended version of~\cref{fig:ablation}} on two ZEDD and two Infinigen scenes. For each ablated model, the predicted depth (with AbsRel and $\delta_1$) and the relative error are shown.
    }
    \label{fig:ablation_supp}
\end{figure*}

\paragraph{Network modules} In~\cref{tab:ablation_supp,fig:ablation_supp}, we show an extended version of~\cref{tab:ablation,fig:ablation} for the full ablation study on the network modules. Every ablation except removing the DPT prompts increases the MAE on all three datasets. The DPT prompts have a smaller effect, mainly improving $\delta_1$ on ZEDD and the MAE on Hypersim.

\paragraph{Confidence}
In~\cref{tab:ablation_conf,fig:ablation_conf}, we provide ablation studies on the confidence metric. We compare our normalized residual confidence $1/r$ with Focal Track~\cite{guo2017focal} ($(\sigma_z^2+1)^{-1/2}$), Focal Split~\cite{luo2025focal} ($I_\Delta^2$), SpiderCam~\cite{ferreira2026spidercam} ($\vert\mathbf{W}^{\top}\mathbf{V}\vert$), and using no confidence.
We retrain each variant and show that our novel confidence metric yields the lowest MAE on all three datasets.

\begin{table*}[t]
  \centering
  \caption{
    \textbf{Quantitative results of the confidence ablation} on Hypersim~\cite{roberts2021hypersim}, Infinigen~\cite{raistrick2024infinigen}, and ZEDD~\cite{zuo2026zero}.
    The number of test samples is provided in parentheses for each dataset.
    Each variant replaces our $1/r$ confidence, in Focal Split's calibration and in the network's input alike, with the confidence of SpiderCam~\cite{ferreira2026spidercam}, Focal Split~\cite{luo2025focal}, or Focal Track~\cite{guo2017focal}, or uses no confidence (None).
    All models use the ViT-Tiny backbone. Errors are the standard deviation of the mean over the test samples.
  }
  \label{tab:ablation_conf}
  \footnotesize
  \setlength{\tabcolsep}{1.5pt}
  \newcommand{\ms}[2]{\begin{tabular}[c]{@{}c@{}}#1\\[-1pt]{\scriptsize $\pm$#2}\end{tabular}}
  \begin{tabular}{l ccc ccc ccc cc}
    \toprule
    \multirow{2}{*}{\bf Confidence}
    & \multicolumn{3}{c}{\bf Hypersim (200)}
    & \multicolumn{3}{c}{\bf Infinigen (100)}
    & \multicolumn{3}{c}{\bf ZEDD (50)}
    & \multirow{2}{*}{\bf \shortstack{Model\\size (M)}}
    & \multirow{2}{*}{\bf \shortstack{Inference\\time (ms)}} \\
    \cmidrule(lr){2-4} \cmidrule(lr){5-7} \cmidrule(lr){8-10}
    & \textbf{AbsRel} $\downarrow$ & $\boldsymbol{\delta_1}$ $\uparrow$ & \textbf{MAE (m)} $\downarrow$
    & \textbf{AbsRel} $\downarrow$ & $\boldsymbol{\delta_1}$ $\uparrow$ & \textbf{MAE (m)} $\downarrow$
    & \textbf{AbsRel} $\downarrow$ & $\boldsymbol{\delta_1}$ $\uparrow$ & \textbf{MAE (m)} $\downarrow$ & & \\
    \midrule
    None & \cellcolor[RGB]{237,157,149}\ms{0.039}{0.003} & \cellcolor[RGB]{118,192,140}\ms{\textbf{0.974}}{\textbf{0.005}} & \cellcolor[RGB]{246,216,200}\ms{0.217}{0.013} & \cellcolor[RGB]{250,245,225}\ms{\underline{0.023}}{\underline{0.001}} & \cellcolor[RGB]{250,245,225}\ms{0.996}{0.001} & \cellcolor[RGB]{241,187,175}\ms{0.099}{0.005} & \cellcolor[RGB]{232,128,124}\ms{0.062}{0.006} & \cellcolor[RGB]{232,128,124}\ms{0.947}{0.019} & \cellcolor[RGB]{232,128,124}\ms{0.313}{0.074} & \cellcolor[RGB]{250,245,225}23.6 & \cellcolor[RGB]{241,187,175}\ms{27.4}{0.0} \\
    Focal Track~\cite{guo2017focal} ($(\sigma_z^2+1)^{-1/2}$) & \cellcolor[RGB]{184,219,183}\ms{\textbf{0.038}}{\textbf{0.003}} & \cellcolor[RGB]{246,216,200}\ms{0.972}{0.005} & \cellcolor[RGB]{184,219,183}\ms{\underline{0.216}}{\underline{0.014}} & \cellcolor[RGB]{250,245,225}\ms{\underline{0.023}}{\underline{0.001}} & \cellcolor[RGB]{250,245,225}\ms{0.996}{0.001} & \cellcolor[RGB]{184,219,183}\ms{\underline{0.097}}{\underline{0.005}} & \cellcolor[RGB]{118,192,140}\ms{\textbf{0.056}}{\textbf{0.005}} & \cellcolor[RGB]{184,219,183}\ms{\underline{0.964}}{\underline{0.010}} & \cellcolor[RGB]{184,219,183}\ms{\underline{0.262}}{\underline{0.057}} & \cellcolor[RGB]{250,245,225}23.6 & \cellcolor[RGB]{232,128,124}\ms{27.9}{0.1} \\
    Focal Split~\cite{luo2025focal} ($I_\Delta^2$) & \cellcolor[RGB]{237,157,149}\ms{0.039}{0.003} & \cellcolor[RGB]{246,216,200}\ms{0.972}{0.005} & \cellcolor[RGB]{232,128,124}\ms{0.221}{0.014} & \cellcolor[RGB]{232,128,124}\ms{0.024}{0.001} & \cellcolor[RGB]{250,245,225}\ms{0.996}{0.001} & \cellcolor[RGB]{232,128,124}\ms{0.100}{0.005} & \cellcolor[RGB]{184,219,183}\ms{\underline{0.057}}{\underline{0.006}} & \cellcolor[RGB]{250,245,225}\ms{0.956}{0.017} & \cellcolor[RGB]{250,245,225}\ms{0.276}{0.065} & \cellcolor[RGB]{250,245,225}23.6 & \cellcolor[RGB]{184,219,183}\ms{\underline{26.7}}{\underline{0.0}} \\
    SpiderCam~\cite{ferreira2026spidercam} ($\vert\mathbf{W}^{\top}\mathbf{V}\vert$) & \cellcolor[RGB]{184,219,183}\ms{\textbf{0.038}}{\textbf{0.003}} & \cellcolor[RGB]{246,216,200}\ms{0.972}{0.005} & \cellcolor[RGB]{246,216,200}\ms{0.217}{0.014} & \cellcolor[RGB]{250,245,225}\ms{\underline{0.023}}{\underline{0.001}} & \cellcolor[RGB]{250,245,225}\ms{0.996}{0.001} & \cellcolor[RGB]{250,245,225}\ms{0.098}{0.005} & \cellcolor[RGB]{246,216,200}\ms{0.058}{0.006} & \cellcolor[RGB]{241,187,175}\ms{0.954}{0.017} & \cellcolor[RGB]{241,187,175}\ms{0.288}{0.071} & \cellcolor[RGB]{250,245,225}23.6 & \cellcolor[RGB]{118,192,140}\ms{\textbf{26.3}}{\textbf{0.0}} \\
    \midrule
    \textbf{Ours ($1/r$)} & \cellcolor[RGB]{184,219,183}\ms{\textbf{0.038}}{\textbf{0.004}} & \cellcolor[RGB]{246,216,200}\ms{0.972}{0.006} & \cellcolor[RGB]{118,192,140}\ms{\textbf{0.198}}{\textbf{0.012}} & \cellcolor[RGB]{118,192,140}\ms{\textbf{0.022}}{\textbf{0.001}} & \cellcolor[RGB]{250,245,225}\ms{0.996}{0.001} & \cellcolor[RGB]{118,192,140}\ms{\textbf{0.090}}{\textbf{0.005}} & \cellcolor[RGB]{246,216,200}\ms{0.058}{0.004} & \cellcolor[RGB]{118,192,140}\ms{\textbf{0.970}}{\textbf{0.005}} & \cellcolor[RGB]{118,192,140}\ms{\textbf{0.229}}{\textbf{0.037}} & \cellcolor[RGB]{250,245,225}23.6 & \cellcolor[RGB]{250,245,225}\ms{27.3}{0.0} \\
    \bottomrule
  \end{tabular}

  \vspace{20pt}
  \includegraphics[width=\linewidth]{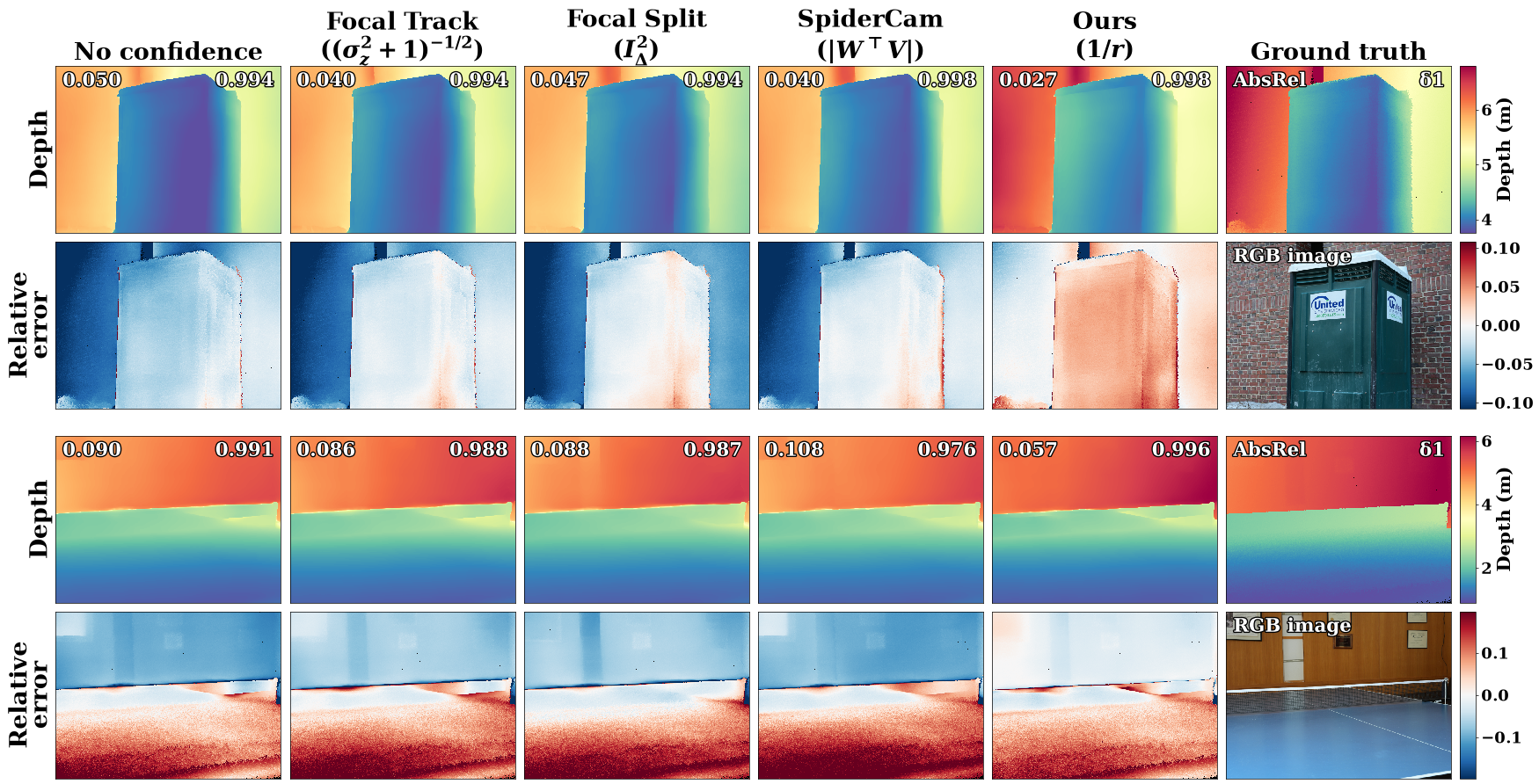}
  \captionof{figure}{
      \textbf{Qualitative results of the confidence ablation.} 
      Our novel confidence metric produces the lowest depth error, especially in the background.
  }
  \label{fig:ablation_conf}
\end{table*}

\begin{figure*}[t]
    \centering
    \includegraphics[width=0.8\linewidth]{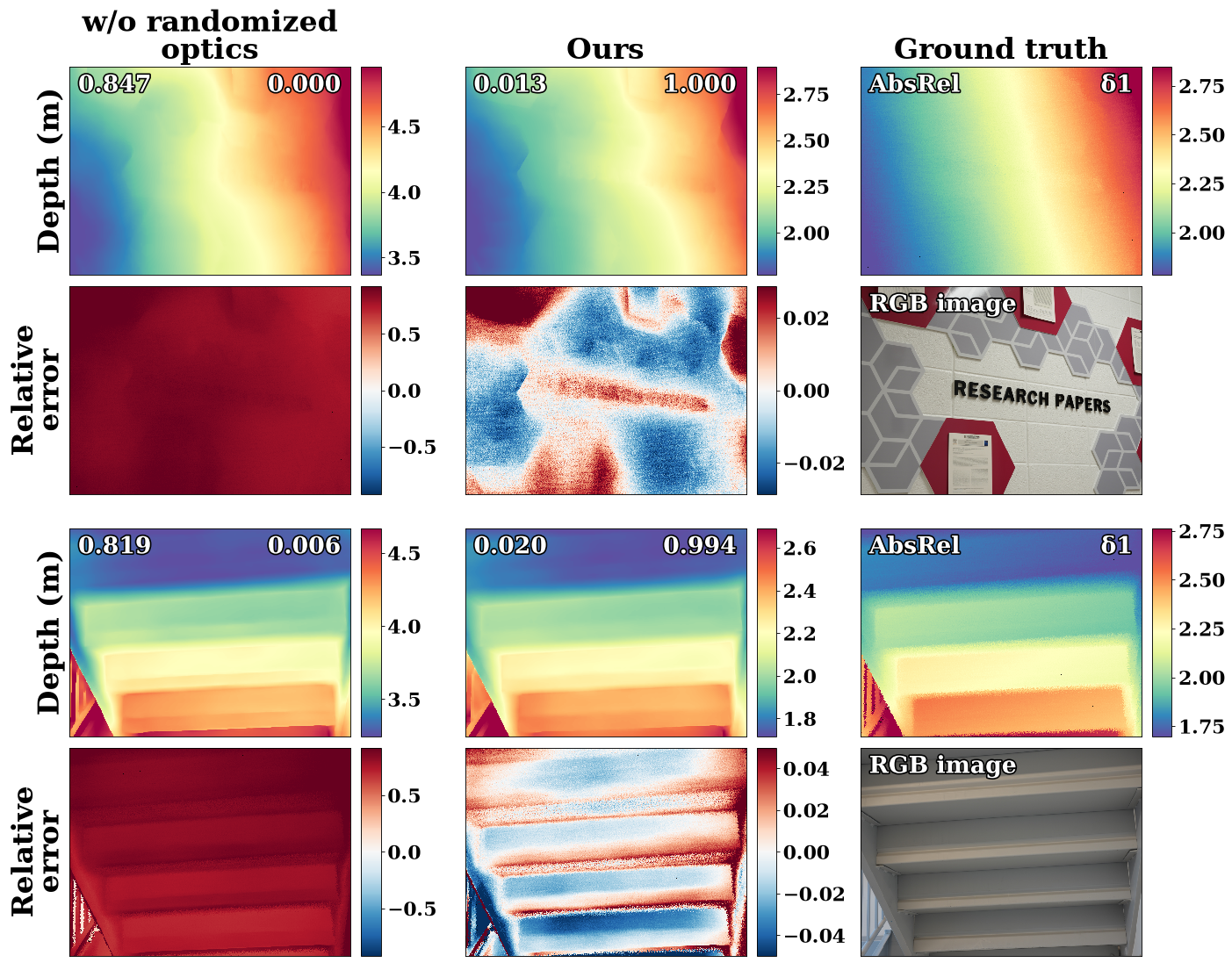}
    \caption{
        \textbf{Results without randomized optics.} 
        Training with a fixed optical setup leads to a significant scale bias when applied to a novel optical setup.
        Note that the color bars differ between columns.
    }
    \label{fig:no_random_optics}
\end{figure*}

\paragraph{Randomized DfDD optics}
In~\cref{fig:no_random_optics}, we visualize results when the model is trained with a fixed DfDD setup and applied to a novel setup. We find that without such randomization, the model's depth predictions suffer from severe scale errors. Note that the color bars have different ranges across columns in~\cref{fig:no_random_optics}.

\begin{figure*}[t]
    \centering
    \includegraphics[width=0.86\linewidth]{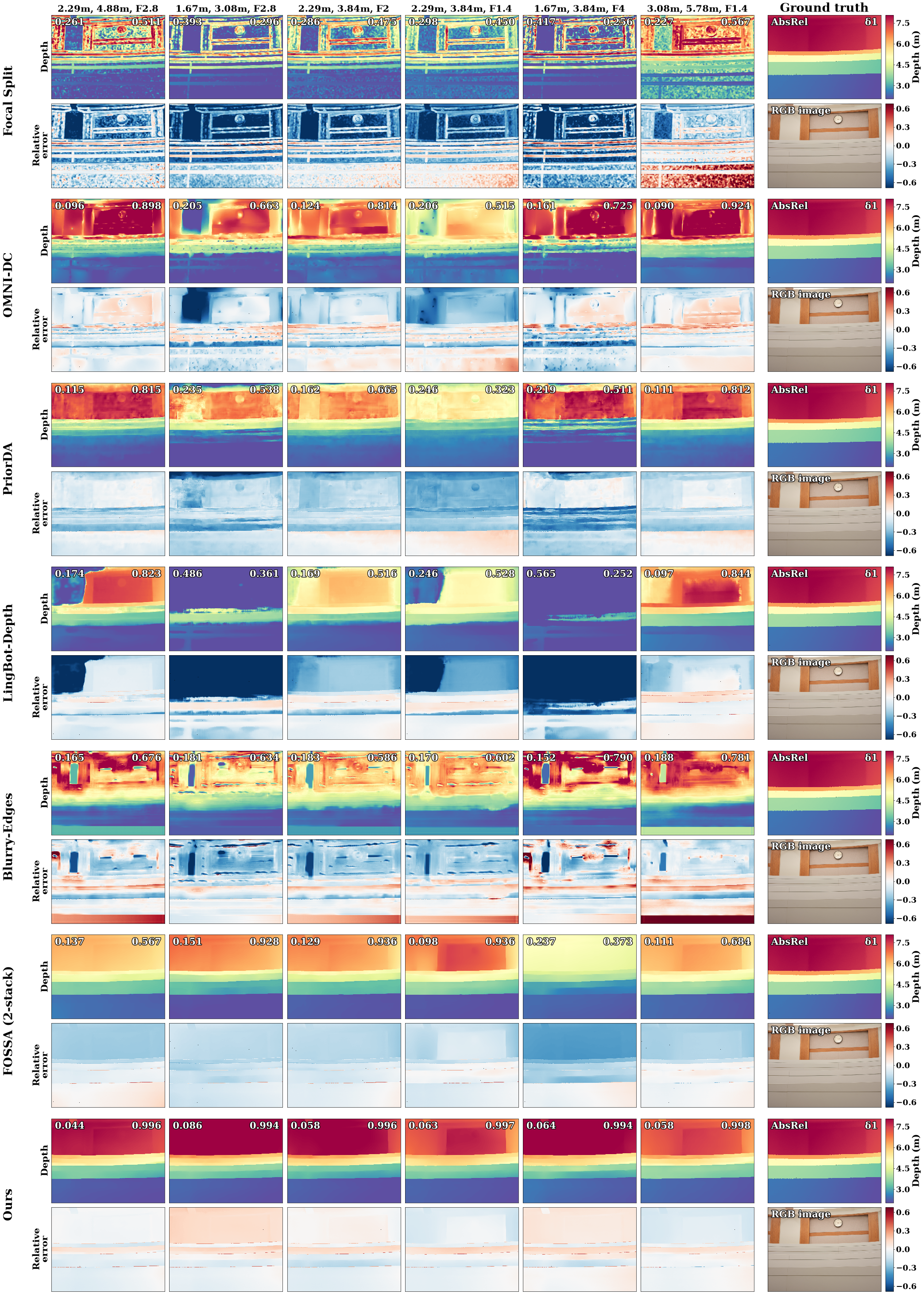}
    \caption{
        \textbf{Qualitative results with varying optical parameters on ZEDD~\cite{zuo2026zero}.} Our method's advantage holds consistently across setups.
    }
    \label{fig:zedd_optics}
\end{figure*}

\begin{figure*}
    \centering
    \includegraphics[width=0.75\linewidth]{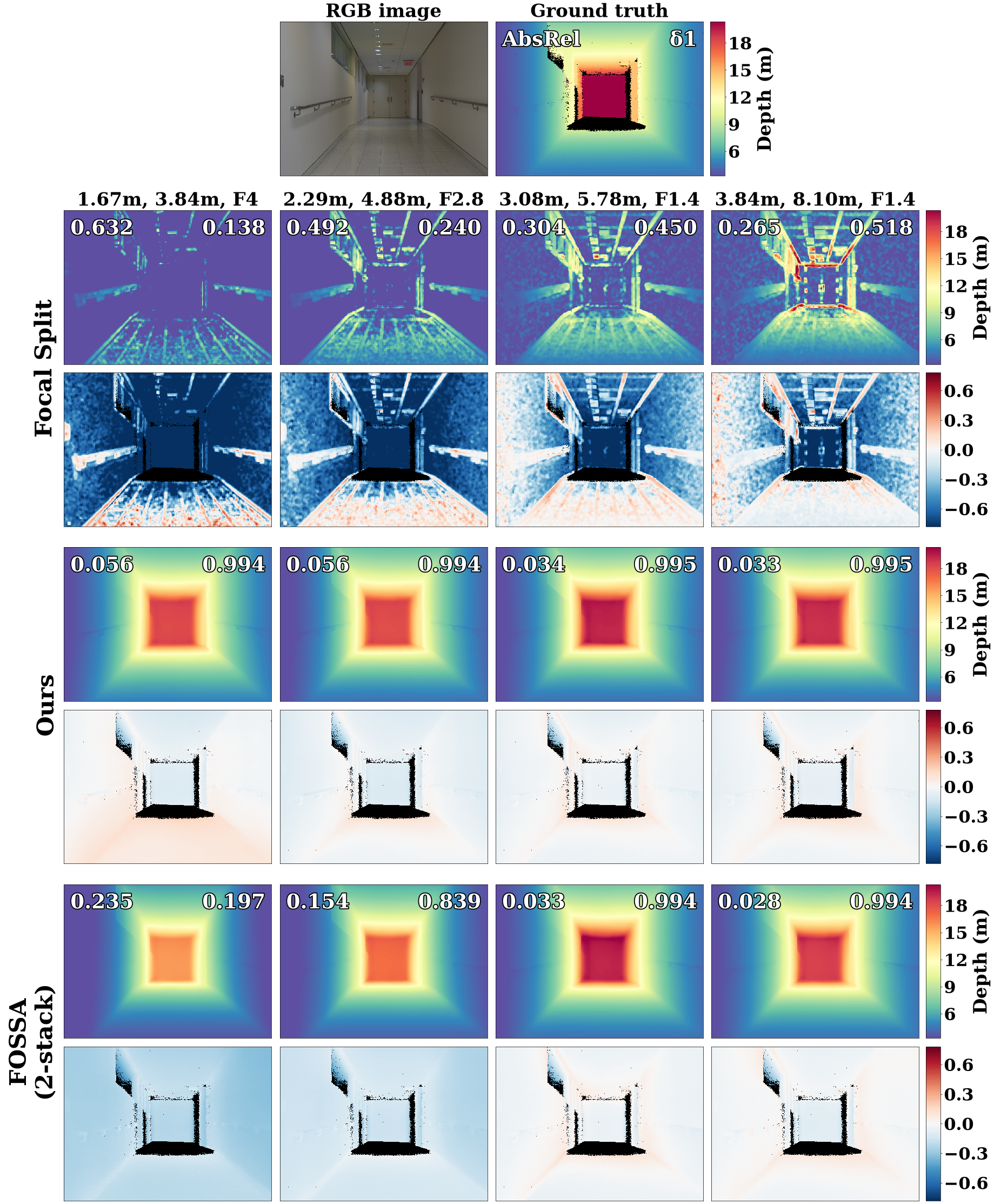}
    \caption{
        \textbf{Extended version of~\cref{fig:ablation_optics}.}
        Our method is more robust to variations in focal distances and F-numbers (listed above each column).
    }
     \label{fig:ablation_optics_supp}
\end{figure*}

\paragraph{Robustness to varying optical parameters}
In~\cref{tab:zedd_pairs,fig:zedd_optics}, we pick six image pairs from ZEDD~\cite{zuo2026zero} with different focal distances and/or F-numbers, and evaluate all methods that need a defocused image pair. Each of the six optical setups is calibrated separately on synthetic textured planes (\cref{app:calibration}). We find that $\mathbf{D^4}$ is robust to varying optical setups and consistently outperforms existing methods across the tested setups. We show an extended version of~\cref{fig:ablation_optics} in~\cref{fig:ablation_optics_supp}.

\begin{table*}[t]
  \centering
  \caption{\textbf{Focus-pair ablation} for every method that reads the focus pair on ZEDD~\cite{zuo2026zero} validation (50). The header gives the near/far focal distances and the F-number. Mean $\pm$ standard deviation of the mean over the validation samples.}
  \label{tab:zedd_pairs}
  \footnotesize
  \setlength{\tabcolsep}{2.1pt}
  \newcommand{\ms}[2]{\begin{tabular}[c]{@{}c@{}}#1\\[-2pt]{\scriptsize $\pm$#2}\end{tabular}}
  \begin{tabular}{@{}c@{\hspace{4pt}}l ccc ccc ccc cc}
    \toprule
    & \multirow{2}{*}{\bf Method}
    & \multicolumn{3}{c}{\bf 4/7: 2.29--4.88 m, F2.8 (default)}
    & \multicolumn{3}{c}{\bf 3/5: 1.67--3.08 m, F2.8}
    & \multicolumn{3}{c}{\bf 4/6: 2.29--3.84 m, F2.0}
    & \multirow{2}{*}{\bf \shortstack{Model\\size (M)}}
    & \multirow{2}{*}{\bf \shortstack{Inference\\time (ms)}} \\
    \cmidrule(lr){3-5} \cmidrule(lr){6-8} \cmidrule(lr){9-11}
    & & \textbf{AbsRel} $\downarrow$ & $\boldsymbol{\delta_1}$ $\uparrow$ & \textbf{MAE (m)} $\downarrow$
    & \textbf{AbsRel} $\downarrow$ & $\boldsymbol{\delta_1}$ $\uparrow$ & \textbf{MAE (m)} $\downarrow$
    & \textbf{AbsRel} $\downarrow$ & $\boldsymbol{\delta_1}$ $\uparrow$ & \textbf{MAE (m)} $\downarrow$ & & \\
    \midrule
    \multirow{16}{*}{\rotatebox[origin=c]{90}{\footnotesize\bfseries Depth refinement}} & OMNI-DC~\cite{zuo2025omni} (v1.0) & \cellcolor[RGB]{242,195,181}\ms{0.178}{0.021} & \cellcolor[RGB]{242,195,181}\ms{0.777}{0.031} & \cellcolor[RGB]{242,195,181}\ms{0.775}{0.159} & \cellcolor[RGB]{242,195,181}\ms{0.196}{0.023} & \cellcolor[RGB]{242,195,181}\ms{0.713}{0.039} & \cellcolor[RGB]{240,178,168}\ms{1.079}{0.238} & \cellcolor[RGB]{242,195,181}\ms{0.218}{0.031} & \cellcolor[RGB]{242,195,181}\ms{0.710}{0.039} & \cellcolor[RGB]{242,195,181}\ms{0.896}{0.203} & \cellcolor[RGB]{245,212,196}85.4 & \cellcolor[RGB]{247,228,211}\ms{240.7}{3.1} \\
     & OMNI-DC~\cite{zuo2025omni} (v1.1) & \cellcolor[RGB]{245,212,196}\ms{0.167}{0.022} & \cellcolor[RGB]{245,212,196}\ms{0.804}{0.032} & \cellcolor[RGB]{245,212,196}\ms{0.698}{0.146} & \cellcolor[RGB]{245,212,196}\ms{0.186}{0.023} & \cellcolor[RGB]{250,245,225}\ms{0.741}{0.038} & \cellcolor[RGB]{245,212,196}\ms{1.020}{0.237} & \cellcolor[RGB]{245,212,196}\ms{0.203}{0.032} & \cellcolor[RGB]{247,228,211}\ms{0.743}{0.040} & \cellcolor[RGB]{245,212,196}\ms{0.841}{0.202} & \cellcolor[RGB]{235,145,138}420.7 & \cellcolor[RGB]{245,212,196}\ms{380.0}{3.1} \\
     & Marigold-DC~\cite{viola2025marigold} & \cellcolor[RGB]{247,228,211}\ms{0.156}{0.019} & \cellcolor[RGB]{250,245,225}\ms{0.820}{0.028} & \cellcolor[RGB]{250,245,225}\ms{0.668}{0.138} & \cellcolor[RGB]{247,228,211}\ms{0.174}{0.020} & \cellcolor[RGB]{245,212,196}\ms{0.738}{0.035} & \cellcolor[RGB]{231,238,213}\ms{0.969}{0.220} & \cellcolor[RGB]{250,245,225}\ms{0.187}{0.027} & \cellcolor[RGB]{250,245,225}\ms{0.751}{0.036} & \cellcolor[RGB]{231,238,213}\ms{0.788}{0.185} & \cellcolor[RGB]{232,128,124}1290.0 & \cellcolor[RGB]{237,161,153}\ms{14168.7}{3.0} \\
     & PromptDA~\cite{lin2025prompting} (ViT-S) & \cellcolor[RGB]{240,178,168}\ms{0.213}{0.021} & \cellcolor[RGB]{240,178,168}\ms{0.691}{0.036} & \cellcolor[RGB]{235,145,138}\ms{0.980}{0.205} & \cellcolor[RGB]{235,145,138}\ms{0.230}{0.026} & \cellcolor[RGB]{235,145,138}\ms{0.646}{0.045} & \cellcolor[RGB]{235,145,138}\ms{1.273}{0.261} & \cellcolor[RGB]{237,161,153}\ms{0.258}{0.029} & \cellcolor[RGB]{232,128,124}\ms{0.626}{0.041} & \cellcolor[RGB]{235,145,138}\ms{1.087}{0.229} & \cellcolor[RGB]{193,222,189}25.1 & \cellcolor[RGB]{212,230,201}\ms{38.4}{0.1} \\
     & PromptDA~\cite{lin2025prompting} (ViT-L) & \cellcolor[RGB]{237,161,153}\ms{0.220}{0.022} & \cellcolor[RGB]{237,161,153}\ms{0.686}{0.039} & \cellcolor[RGB]{232,128,124}\ms{1.025}{0.219} & \cellcolor[RGB]{232,128,124}\ms{0.237}{0.027} & \cellcolor[RGB]{232,128,124}\ms{0.633}{0.047} & \cellcolor[RGB]{232,128,124}\ms{1.316}{0.270} & \cellcolor[RGB]{240,178,168}\ms{0.253}{0.028} & \cellcolor[RGB]{235,145,138}\ms{0.627}{0.042} & \cellcolor[RGB]{232,128,124}\ms{1.110}{0.237} & \cellcolor[RGB]{237,161,153}340.0 & \cellcolor[RGB]{250,245,225}\ms{168.7}{0.1} \\
     & PriorDA~\cite{wangdepth2026} (ViT-S) & \cellcolor[RGB]{231,238,213}\ms{0.139}{0.018} & \cellcolor[RGB]{212,229,201}\ms{0.837}{0.032} & \cellcolor[RGB]{212,229,201}\ms{0.613}{0.124} & \cellcolor[RGB]{222,234,206}\ms{0.170}{0.022} & \cellcolor[RGB]{231,238,213}\ms{0.746}{0.040} & \cellcolor[RGB]{247,228,211}\ms{1.008}{0.243} & \cellcolor[RGB]{231,238,213}\ms{0.182}{0.029} & \cellcolor[RGB]{231,238,213}\ms{0.771}{0.039} & \cellcolor[RGB]{247,228,211}\ms{0.825}{0.201} & \cellcolor[RGB]{247,228,211}49.6 & \cellcolor[RGB]{240,178,167}\ms{778.8}{7.7} \\
     & PriorDA~\cite{wangdepth2026} (ViT-B) & \cellcolor[RGB]{250,245,225}\ms{0.153}{0.019} & \cellcolor[RGB]{247,228,211}\ms{0.816}{0.032} & \cellcolor[RGB]{231,238,213}\ms{0.646}{0.140} & \cellcolor[RGB]{222,234,206}\ms{0.170}{0.022} & \cellcolor[RGB]{247,228,211}\ms{0.740}{0.040} & \cellcolor[RGB]{250,245,225}\ms{0.982}{0.240} & \cellcolor[RGB]{247,228,211}\ms{0.192}{0.029} & \cellcolor[RGB]{245,212,196}\ms{0.736}{0.041} & \cellcolor[RGB]{250,245,225}\ms{0.823}{0.195} & \cellcolor[RGB]{242,195,181}194.8 & \cellcolor[RGB]{242,195,182}\ms{774.8}{0.8} \\
     & LingBot-Depth~\cite{tan2026masked} & \cellcolor[RGB]{212,229,201}\ms{0.135}{0.016} & \cellcolor[RGB]{231,238,213}\ms{0.836}{0.033} & \cellcolor[RGB]{247,228,211}\ms{0.669}{0.180} & \cellcolor[RGB]{250,245,225}\ms{0.173}{0.030} & \cellcolor[RGB]{212,229,201}\ms{0.779}{0.046} & \cellcolor[RGB]{242,195,181}\ms{1.053}{0.277} & \cellcolor[RGB]{212,229,201}\ms{0.140}{0.022} & \cellcolor[RGB]{212,229,201}\ms{0.805}{0.037} & \cellcolor[RGB]{212,229,201}\ms{0.720}{0.214} & \cellcolor[RGB]{240,178,168}321.2 & \cellcolor[RGB]{231,237,213}\ms{107.7}{0.3} \\
    \midrule
    \multirow{14}{*}{\rotatebox[origin=c]{90}{\footnotesize\bfseries Defocus-based}} & Focal Split~\cite{luo2025focal} ($\rho = 0.2$) & \cellcolor[RGB]{175,215,176}\ms{0.113}{0.011} & \cellcolor[RGB]{175,215,176}\ms{0.900}{0.018} & \cellcolor[RGB]{156,208,164}\ms{0.381}{0.071} & \cellcolor[RGB]{175,215,176}\ms{0.105}{0.015} & \cellcolor[RGB]{175,215,176}\ms{0.885}{0.027} & \cellcolor[RGB]{175,215,176}\ms{0.492}{0.136} & \cellcolor[RGB]{193,222,189}\ms{0.125}{0.022} & \cellcolor[RGB]{175,215,176}\ms{0.871}{0.029} & \cellcolor[RGB]{175,215,176}\ms{0.443}{0.128} & \cellcolor[RGB]{127,196,146}\textbf{N/A} & \cellcolor[RGB]{127,196,146}\ms{\textbf{3.3}}{\textbf{0.0}} \\
     & Focal Split~\cite{luo2025focal} ($\rho = 1.0$) & \cellcolor[RGB]{235,145,138}\ms{0.228}{0.020} & \cellcolor[RGB]{232,128,124}\ms{0.674}{0.030} & \cellcolor[RGB]{237,161,153}\ms{0.956}{0.181} & \cellcolor[RGB]{237,161,153}\ms{0.229}{0.023} & \cellcolor[RGB]{237,161,153}\ms{0.655}{0.038} & \cellcolor[RGB]{237,161,153}\ms{1.221}{0.245} & \cellcolor[RGB]{235,145,138}\ms{0.267}{0.029} & \cellcolor[RGB]{237,161,153}\ms{0.633}{0.036} & \cellcolor[RGB]{237,161,153}\ms{1.059}{0.213} & \cellcolor[RGB]{127,196,146}\textbf{N/A} & \cellcolor[RGB]{127,196,146}\ms{\textbf{3.3}}{\textbf{0.0}} \\
     & Blurry-Edges~\cite{xu2025blurry} (sparse) & \cellcolor[RGB]{193,222,189}\ms{0.118}{0.008} & \cellcolor[RGB]{193,222,189}\ms{0.845}{0.022} & \cellcolor[RGB]{193,222,189}\ms{0.551}{0.090} & \cellcolor[RGB]{193,222,189}\ms{0.123}{0.012} & \cellcolor[RGB]{193,222,189}\ms{0.801}{0.029} & \cellcolor[RGB]{193,222,189}\ms{0.689}{0.135} & \cellcolor[RGB]{175,215,176}\ms{0.120}{0.010} & \cellcolor[RGB]{193,222,189}\ms{0.833}{0.024} & \cellcolor[RGB]{193,222,189}\ms{0.622}{0.123} & \cellcolor[RGB]{156,208,164}\underline{8.3} & \cellcolor[RGB]{235,145,138}\ms{61815.7}{585.9} \\
     & Blurry-Edges~\cite{xu2025blurry} (dense) & \cellcolor[RGB]{232,128,124}\ms{0.276}{0.030} & \cellcolor[RGB]{235,145,138}\ms{0.677}{0.027} & \cellcolor[RGB]{240,178,168}\ms{0.833}{0.120} & \cellcolor[RGB]{240,178,168}\ms{0.213}{0.020} & \cellcolor[RGB]{240,178,168}\ms{0.662}{0.032} & \cellcolor[RGB]{212,229,201}\ms{0.944}{0.180} & \cellcolor[RGB]{232,128,124}\ms{0.274}{0.029} & \cellcolor[RGB]{240,178,168}\ms{0.656}{0.030} & \cellcolor[RGB]{240,178,168}\ms{0.942}{0.164} & \cellcolor[RGB]{231,238,213}39.4 & \cellcolor[RGB]{232,128,124}\ms{62445.6}{591.6} \\
     & FOSSA~\cite{zuo2026zero} (2-stack, ViT-S) & \cellcolor[RGB]{156,208,164}\ms{0.102}{0.010} & \cellcolor[RGB]{156,208,164}\ms{0.903}{0.028} & \cellcolor[RGB]{175,215,176}\ms{0.426}{0.116} & \cellcolor[RGB]{156,208,164}\ms{0.080}{0.010} & \cellcolor[RGB]{156,208,164}\ms{0.928}{0.026} & \cellcolor[RGB]{156,208,164}\ms{0.396}{0.119} & \cellcolor[RGB]{137,199,152}\ms{\underline{0.087}}{\underline{0.008}} & \cellcolor[RGB]{156,208,164}\ms{0.922}{0.026} & \cellcolor[RGB]{156,208,164}\ms{0.372}{0.098} & \cellcolor[RGB]{250,245,225}42.5 & \cellcolor[RGB]{193,222,189}\ms{35.3}{0.0} \\
     & \textbf{Ours (ViT-S)} & \cellcolor[RGB]{118,192,140}\ms{\textbf{0.052}}{\textbf{0.005}} & \cellcolor[RGB]{118,192,140}\ms{\textbf{0.975}}{\textbf{0.007}} & \cellcolor[RGB]{118,192,140}\ms{\textbf{0.215}}{\textbf{0.052}} & \cellcolor[RGB]{118,192,140}\ms{\textbf{0.062}}{\textbf{0.005}} & \cellcolor[RGB]{118,192,140}\ms{\textbf{0.971}}{\textbf{0.007}} & \cellcolor[RGB]{118,192,140}\ms{\textbf{0.285}}{\textbf{0.056}} & \cellcolor[RGB]{118,192,140}\ms{\textbf{0.065}}{\textbf{0.005}} & \cellcolor[RGB]{118,192,140}\ms{\textbf{0.971}}{\textbf{0.007}} & \cellcolor[RGB]{118,192,140}\ms{\textbf{0.264}}{\textbf{0.050}} & \cellcolor[RGB]{212,229,201}32.0 & \cellcolor[RGB]{175,215,176}\ms{32.4}{0.0} \\
     & \textbf{Ours (ViT-Tiny)} & \cellcolor[RGB]{137,199,152}\ms{\underline{0.058}}{\underline{0.004}} & \cellcolor[RGB]{137,199,152}\ms{\underline{0.970}}{\underline{0.005}} & \cellcolor[RGB]{137,199,152}\ms{\underline{0.229}}{\underline{0.037}} & \cellcolor[RGB]{137,199,152}\ms{\underline{0.067}}{\underline{0.006}} & \cellcolor[RGB]{137,199,152}\ms{\underline{0.958}}{\underline{0.009}} & \cellcolor[RGB]{137,199,152}\ms{\underline{0.317}}{\underline{0.053}} & \cellcolor[RGB]{156,208,164}\ms{0.088}{0.004} & \cellcolor[RGB]{137,199,152}\ms{\underline{0.955}}{\underline{0.007}} & \cellcolor[RGB]{137,199,152}\ms{\underline{0.338}}{\underline{0.047}} & \cellcolor[RGB]{175,215,176}23.6 & \cellcolor[RGB]{156,207,164}\ms{\underline{27.3}}{\underline{0.0}} \\
    \midrule\midrule
    & \multirow{2}{*}{\bf Method}
    & \multicolumn{3}{c}{\bf 4/6: 2.29--3.84 m, F1.4}
    & \multicolumn{3}{c}{\bf 3/6: 1.67--3.84 m, F4.0}
    & \multicolumn{3}{c}{\bf 5/8: 3.08--5.78 m, F1.4}
    & \multirow{2}{*}{\bf \shortstack{Model\\size (M)}}
    & \multirow{2}{*}{\bf \shortstack{Inference\\time (ms)}} \\
    \cmidrule(lr){3-5} \cmidrule(lr){6-8} \cmidrule(lr){9-11}
    & & \textbf{AbsRel} $\downarrow$ & $\boldsymbol{\delta_1}$ $\uparrow$ & \textbf{MAE (m)} $\downarrow$
    & \textbf{AbsRel} $\downarrow$ & $\boldsymbol{\delta_1}$ $\uparrow$ & \textbf{MAE (m)} $\downarrow$
    & \textbf{AbsRel} $\downarrow$ & $\boldsymbol{\delta_1}$ $\uparrow$ & \textbf{MAE (m)} $\downarrow$ & & \\
    \midrule
    \multirow{16}{*}{\rotatebox[origin=c]{90}{\footnotesize\bfseries Depth refinement}} & OMNI-DC~\cite{zuo2025omni} (v1.0) & \cellcolor[RGB]{240,178,168}\ms{0.280}{0.038} & \cellcolor[RGB]{240,178,168}\ms{0.633}{0.044} & \cellcolor[RGB]{240,178,168}\ms{1.043}{0.211} & \cellcolor[RGB]{242,195,181}\ms{0.188}{0.020} & \cellcolor[RGB]{242,195,181}\ms{0.724}{0.035} & \cellcolor[RGB]{242,195,181}\ms{1.020}{0.211} & \cellcolor[RGB]{235,145,138}\ms{0.438}{0.072} & \cellcolor[RGB]{240,178,168}\ms{0.609}{0.046} & \cellcolor[RGB]{242,195,181}\ms{0.959}{0.136} & \cellcolor[RGB]{245,212,196}85.4 & \cellcolor[RGB]{247,228,211}\ms{240.7}{3.1} \\
     & OMNI-DC~\cite{zuo2025omni} (v1.1) & \cellcolor[RGB]{242,195,181}\ms{0.276}{0.039} & \cellcolor[RGB]{242,195,181}\ms{0.649}{0.045} & \cellcolor[RGB]{242,195,181}\ms{1.024}{0.212} & \cellcolor[RGB]{247,228,211}\ms{0.177}{0.019} & \cellcolor[RGB]{245,212,196}\ms{0.751}{0.034} & \cellcolor[RGB]{245,212,196}\ms{0.939}{0.205} & \cellcolor[RGB]{239,170,160}\ms{0.431}{0.075} & \cellcolor[RGB]{245,212,196}\ms{0.638}{0.050} & \cellcolor[RGB]{245,212,196}\ms{0.910}{0.136} & \cellcolor[RGB]{235,145,138}420.7 & \cellcolor[RGB]{245,212,196}\ms{380.0}{3.1} \\
     & Marigold-DC~\cite{viola2025marigold} & \cellcolor[RGB]{231,238,213}\ms{0.234}{0.033} & \cellcolor[RGB]{250,245,225}\ms{0.680}{0.041} & \cellcolor[RGB]{250,245,225}\ms{0.932}{0.202} & \cellcolor[RGB]{250,245,225}\ms{0.169}{0.018} & \cellcolor[RGB]{249,237,218}\ms{0.760}{0.032} & \cellcolor[RGB]{247,228,211}\ms{0.893}{0.189} & \cellcolor[RGB]{231,238,213}\ms{0.390}{0.069} & \cellcolor[RGB]{250,245,225}\ms{0.649}{0.047} & \cellcolor[RGB]{250,245,225}\ms{0.846}{0.130} & \cellcolor[RGB]{232,128,124}1290.0 & \cellcolor[RGB]{237,161,153}\ms{14168.7}{3.0} \\
     & PromptDA~\cite{lin2025prompting} (ViT-S) & \cellcolor[RGB]{235,145,138}\ms{0.300}{0.034} & \cellcolor[RGB]{232,128,124}\ms{0.580}{0.045} & \cellcolor[RGB]{235,145,138}\ms{1.161}{0.225} & \cellcolor[RGB]{237,161,153}\ms{0.240}{0.025} & \cellcolor[RGB]{237,161,153}\ms{0.644}{0.043} & \cellcolor[RGB]{235,145,138}\ms{1.289}{0.258} & \cellcolor[RGB]{242,195,181}\ms{0.427}{0.058} & \cellcolor[RGB]{235,145,138}\ms{0.575}{0.044} & \cellcolor[RGB]{235,145,138}\ms{1.059}{0.163} & \cellcolor[RGB]{193,222,189}25.1 & \cellcolor[RGB]{212,230,201}\ms{38.4}{0.1} \\
     & PromptDA~\cite{lin2025prompting} (ViT-L) & \cellcolor[RGB]{237,161,153}\ms{0.290}{0.032} & \cellcolor[RGB]{237,161,153}\ms{0.587}{0.045} & \cellcolor[RGB]{232,128,124}\ms{1.173}{0.232} & \cellcolor[RGB]{232,128,124}\ms{0.256}{0.027} & \cellcolor[RGB]{232,128,124}\ms{0.624}{0.046} & \cellcolor[RGB]{232,128,124}\ms{1.355}{0.268} & \cellcolor[RGB]{247,228,211}\ms{0.410}{0.056} & \cellcolor[RGB]{237,161,153}\ms{0.581}{0.044} & \cellcolor[RGB]{237,161,153}\ms{1.058}{0.170} & \cellcolor[RGB]{237,161,153}340.0 & \cellcolor[RGB]{250,245,225}\ms{168.7}{0.1} \\
     & PriorDA~\cite{wangdepth2026} (ViT-S) & \cellcolor[RGB]{250,245,225}\ms{0.244}{0.037} & \cellcolor[RGB]{231,238,213}\ms{0.681}{0.046} & \cellcolor[RGB]{245,212,196}\ms{0.974}{0.218} & \cellcolor[RGB]{212,229,201}\ms{0.159}{0.018} & \cellcolor[RGB]{231,238,213}\ms{0.774}{0.036} & \cellcolor[RGB]{250,245,225}\ms{0.887}{0.191} & \cellcolor[RGB]{250,245,225}\ms{0.406}{0.075} & \cellcolor[RGB]{231,238,213}\ms{0.661}{0.051} & \cellcolor[RGB]{231,238,213}\ms{0.837}{0.127} & \cellcolor[RGB]{247,228,211}49.6 & \cellcolor[RGB]{240,178,167}\ms{778.8}{7.7} \\
     & PriorDA~\cite{wangdepth2026} (ViT-B) & \cellcolor[RGB]{247,228,211}\ms{0.258}{0.038} & \cellcolor[RGB]{245,212,196}\ms{0.652}{0.048} & \cellcolor[RGB]{247,228,211}\ms{0.971}{0.208} & \cellcolor[RGB]{231,238,213}\ms{0.160}{0.019} & \cellcolor[RGB]{249,237,218}\ms{0.760}{0.035} & \cellcolor[RGB]{231,238,213}\ms{0.886}{0.207} & \cellcolor[RGB]{245,212,196}\ms{0.416}{0.073} & \cellcolor[RGB]{247,228,211}\ms{0.643}{0.051} & \cellcolor[RGB]{247,228,211}\ms{0.881}{0.136} & \cellcolor[RGB]{242,195,181}194.8 & \cellcolor[RGB]{242,195,182}\ms{774.8}{0.8} \\
     & LingBot-Depth~\cite{tan2026masked} & \cellcolor[RGB]{212,229,201}\ms{0.168}{0.026} & \cellcolor[RGB]{212,229,201}\ms{0.738}{0.045} & \cellcolor[RGB]{212,229,201}\ms{0.853}{0.230} & \cellcolor[RGB]{245,212,196}\ms{0.179}{0.029} & \cellcolor[RGB]{212,229,201}\ms{0.789}{0.044} & \cellcolor[RGB]{240,178,168}\ms{1.047}{0.261} & \cellcolor[RGB]{193,222,189}\ms{0.189}{0.035} & \cellcolor[RGB]{193,222,189}\ms{0.788}{0.040} & \cellcolor[RGB]{193,222,189}\ms{0.571}{0.148} & \cellcolor[RGB]{240,178,168}321.2 & \cellcolor[RGB]{231,237,213}\ms{107.7}{0.3} \\
    \midrule
    \multirow{14}{*}{\rotatebox[origin=c]{90}{\footnotesize\bfseries Defocus-based}} & Focal Split~\cite{luo2025focal} ($\rho = 0.2$) & \cellcolor[RGB]{193,222,189}\ms{0.152}{0.029} & \cellcolor[RGB]{175,215,176}\ms{0.828}{0.038} & \cellcolor[RGB]{175,215,176}\ms{0.536}{0.153} & \cellcolor[RGB]{156,208,164}\ms{0.115}{0.013} & \cellcolor[RGB]{156,208,164}\ms{0.870}{0.023} & \cellcolor[RGB]{156,208,164}\ms{0.476}{0.115} & \cellcolor[RGB]{212,229,201}\ms{0.300}{0.068} & \cellcolor[RGB]{212,229,201}\ms{0.775}{0.047} & \cellcolor[RGB]{212,229,201}\ms{0.640}{0.120} & \cellcolor[RGB]{127,196,146}\textbf{N/A} & \cellcolor[RGB]{127,196,146}\ms{\textbf{3.3}}{\textbf{0.0}} \\
     & Focal Split~\cite{luo2025focal} ($\rho = 1.0$) & \cellcolor[RGB]{232,128,124}\ms{0.309}{0.034} & \cellcolor[RGB]{235,145,138}\ms{0.583}{0.040} & \cellcolor[RGB]{237,161,153}\ms{1.141}{0.213} & \cellcolor[RGB]{235,145,138}\ms{0.242}{0.022} & \cellcolor[RGB]{235,145,138}\ms{0.638}{0.035} & \cellcolor[RGB]{237,161,153}\ms{1.246}{0.240} & \cellcolor[RGB]{232,128,124}\ms{0.455}{0.061} & \cellcolor[RGB]{232,128,124}\ms{0.567}{0.040} & \cellcolor[RGB]{232,128,124}\ms{1.078}{0.146} & \cellcolor[RGB]{127,196,146}\textbf{N/A} & \cellcolor[RGB]{127,196,146}\ms{\textbf{3.3}}{\textbf{0.0}} \\
     & Blurry-Edges~\cite{xu2025blurry} (sparse) & \cellcolor[RGB]{175,215,176}\ms{0.131}{0.011} & \cellcolor[RGB]{193,222,189}\ms{0.808}{0.026} & \cellcolor[RGB]{193,222,189}\ms{0.677}{0.132} & \cellcolor[RGB]{193,222,189}\ms{0.132}{0.013} & \cellcolor[RGB]{193,222,189}\ms{0.814}{0.026} & \cellcolor[RGB]{193,222,189}\ms{0.675}{0.118} & \cellcolor[RGB]{175,215,176}\ms{0.153}{0.014} & \cellcolor[RGB]{175,215,176}\ms{0.804}{0.026} & \cellcolor[RGB]{175,215,176}\ms{0.548}{0.081} & \cellcolor[RGB]{156,208,164}\underline{8.3} & \cellcolor[RGB]{235,145,138}\ms{61815.7}{585.9} \\
     & Blurry-Edges~\cite{xu2025blurry} (dense) & \cellcolor[RGB]{245,212,196}\ms{0.262}{0.027} & \cellcolor[RGB]{247,228,211}\ms{0.660}{0.029} & \cellcolor[RGB]{231,238,213}\ms{0.927}{0.163} & \cellcolor[RGB]{240,178,168}\ms{0.223}{0.020} & \cellcolor[RGB]{240,178,168}\ms{0.672}{0.028} & \cellcolor[RGB]{212,229,201}\ms{0.870}{0.145} & \cellcolor[RGB]{239,170,160}\ms{0.431}{0.058} & \cellcolor[RGB]{242,195,181}\ms{0.614}{0.033} & \cellcolor[RGB]{240,178,168}\ms{0.995}{0.111} & \cellcolor[RGB]{231,238,213}39.4 & \cellcolor[RGB]{232,128,124}\ms{62445.6}{591.6} \\
     & FOSSA~\cite{zuo2026zero} (2-stack, ViT-S) & \cellcolor[RGB]{156,208,164}\ms{0.099}{0.009} & \cellcolor[RGB]{156,208,164}\ms{0.911}{0.022} & \cellcolor[RGB]{156,208,164}\ms{0.403}{0.100} & \cellcolor[RGB]{175,215,176}\ms{0.123}{0.013} & \cellcolor[RGB]{175,215,176}\ms{0.860}{0.035} & \cellcolor[RGB]{175,215,176}\ms{0.545}{0.142} & \cellcolor[RGB]{156,208,164}\ms{0.075}{0.008} & \cellcolor[RGB]{156,208,164}\ms{0.940}{0.021} & \cellcolor[RGB]{156,208,164}\ms{0.309}{0.086} & \cellcolor[RGB]{250,245,225}42.5 & \cellcolor[RGB]{193,222,189}\ms{35.3}{0.0} \\
     & \textbf{Ours (ViT-S)} & \cellcolor[RGB]{118,192,140}\ms{\textbf{0.067}}{\textbf{0.008}} & \cellcolor[RGB]{118,192,140}\ms{\textbf{0.952}}{\textbf{0.019}} & \cellcolor[RGB]{118,192,140}\ms{\textbf{0.307}}{\textbf{0.088}} & \cellcolor[RGB]{118,192,140}\ms{\textbf{0.080}}{\textbf{0.006}} & \cellcolor[RGB]{118,192,140}\ms{\textbf{0.954}}{\textbf{0.018}} & \cellcolor[RGB]{118,192,140}\ms{\textbf{0.331}}{\textbf{0.062}} & \cellcolor[RGB]{118,192,140}\ms{\textbf{0.065}}{\textbf{0.006}} & \cellcolor[RGB]{118,192,140}\ms{\textbf{0.966}}{\textbf{0.009}} & \cellcolor[RGB]{118,192,140}\ms{\textbf{0.238}}{\textbf{0.045}} & \cellcolor[RGB]{212,229,201}32.0 & \cellcolor[RGB]{175,215,176}\ms{32.4}{0.0} \\
     & \textbf{Ours (ViT-Tiny)} & \cellcolor[RGB]{137,199,152}\ms{\underline{0.083}}{\underline{0.005}} & \cellcolor[RGB]{137,199,152}\ms{\underline{0.936}}{\underline{0.013}} & \cellcolor[RGB]{137,199,152}\ms{\underline{0.352}}{\underline{0.060}} & \cellcolor[RGB]{137,199,152}\ms{\underline{0.114}}{\underline{0.007}} & \cellcolor[RGB]{137,199,152}\ms{\underline{0.926}}{\underline{0.012}} & \cellcolor[RGB]{137,199,152}\ms{\underline{0.471}}{\underline{0.061}} & \cellcolor[RGB]{137,199,152}\ms{\underline{0.073}}{\underline{0.006}} & \cellcolor[RGB]{137,199,152}\ms{\underline{0.947}}{\underline{0.015}} & \cellcolor[RGB]{137,199,152}\ms{\underline{0.265}}{\underline{0.041}} & \cellcolor[RGB]{175,215,176}23.6 & \cellcolor[RGB]{156,207,164}\ms{\underline{27.3}}{\underline{0.0}} \\
    \bottomrule
  \end{tabular}
\end{table*}

\paragraph{Loss function}
In~\cref{tab:ablation_loss,fig:ablation_loss}, we compare training our model with different loss functions. We find that our hybrid loss yields the best results, followed by the SiLog loss~\cite{eigen2014depth}. The gradient matching loss~\cite{ranftl2022towards} alone fails completely.

\begin{table*}[t]
  \centering
  \caption{
    \textbf{Quantitative results of the loss-function ablation} on Hypersim~\cite{roberts2021hypersim}, Infinigen~\cite{raistrick2024infinigen}, and ZEDD~\cite{zuo2026zero}.
    The number of test samples is provided in parentheses for each dataset.
    Each variant is trained with one of the two terms of our loss alone: the scale-invariant log (SiLog) loss~\cite{eigen2014depth} or the gradient matching loss~\cite{ranftl2022towards}.
    Ours (hybrid) is our full model (ViT-Tiny) in~\cref{tab:results}, trained with both terms. Errors are the standard deviation of the mean over the test samples.
  }
  \label{tab:ablation_loss}
  \footnotesize
  \setlength{\tabcolsep}{2.6pt}
  \newcommand{\ms}[2]{\begin{tabular}[c]{@{}c@{}}#1\\[-1pt]{\scriptsize $\pm$#2}\end{tabular}}
  \begin{tabular}{l ccc ccc ccc cc}
    \toprule
    \multirow{2}{*}{\bf Loss}
    & \multicolumn{3}{c}{\bf Hypersim (200)}
    & \multicolumn{3}{c}{\bf Infinigen (100)}
    & \multicolumn{3}{c}{\bf ZEDD (50)}
    & \multirow{2}{*}{\bf \shortstack{Model\\size (M)}}
    & \multirow{2}{*}{\bf \shortstack{Inference\\time (ms)}} \\
    \cmidrule(lr){2-4} \cmidrule(lr){5-7} \cmidrule(lr){8-10}
    & \textbf{AbsRel} $\downarrow$ & $\boldsymbol{\delta_1}$ $\uparrow$ & \textbf{MAE (m)} $\downarrow$
    & \textbf{AbsRel} $\downarrow$ & $\boldsymbol{\delta_1}$ $\uparrow$ & \textbf{MAE (m)} $\downarrow$
    & \textbf{AbsRel} $\downarrow$ & $\boldsymbol{\delta_1}$ $\uparrow$ & \textbf{MAE (m)} $\downarrow$ & & \\
    \midrule
    SiLog & \cellcolor[RGB]{250,245,225}\ms{\underline{0.039}}{\underline{0.003}} & \cellcolor[RGB]{118,192,140}\ms{\textbf{0.973}}{\textbf{0.005}} & \cellcolor[RGB]{250,245,225}\ms{\underline{0.208}}{\underline{0.011}} & \cellcolor[RGB]{250,245,225}\ms{\underline{0.025}}{\underline{0.001}} & \cellcolor[RGB]{250,245,225}\ms{\underline{0.995}}{\underline{0.001}} & \cellcolor[RGB]{250,245,225}\ms{\underline{0.112}}{\underline{0.007}} & \cellcolor[RGB]{250,245,225}\ms{\underline{0.059}}{\underline{0.005}} & \cellcolor[RGB]{250,245,225}\ms{\underline{0.966}}{\underline{0.006}} & \cellcolor[RGB]{250,245,225}\ms{\underline{0.243}}{\underline{0.044}} & \cellcolor[RGB]{250,245,225}23.6 & \cellcolor[RGB]{250,245,225}\ms{\underline{27.7}}{\underline{0.0}} \\
    Gradient Matching & \cellcolor[RGB]{232,128,124}\ms{0.362}{0.005} & \cellcolor[RGB]{232,128,124}\ms{0.122}{0.014} & \cellcolor[RGB]{232,128,124}\ms{1.851}{0.064} & \cellcolor[RGB]{232,128,124}\ms{0.375}{0.006} & \cellcolor[RGB]{232,128,124}\ms{0.068}{0.011} & \cellcolor[RGB]{232,128,124}\ms{1.389}{0.044} & \cellcolor[RGB]{232,128,124}\ms{0.273}{0.011} & \cellcolor[RGB]{232,128,124}\ms{0.260}{0.040} & \cellcolor[RGB]{232,128,124}\ms{0.973}{0.117} & \cellcolor[RGB]{250,245,225}23.6 & \cellcolor[RGB]{232,128,124}\ms{27.9}{0.0} \\
    \midrule
    \textbf{Ours (hybrid)} & \cellcolor[RGB]{118,192,140}\ms{\textbf{0.038}}{\textbf{0.004}} & \cellcolor[RGB]{250,245,225}\ms{\underline{0.972}}{\underline{0.006}} & \cellcolor[RGB]{118,192,140}\ms{\textbf{0.198}}{\textbf{0.012}} & \cellcolor[RGB]{118,192,140}\ms{\textbf{0.022}}{\textbf{0.001}} & \cellcolor[RGB]{118,192,140}\ms{\textbf{0.996}}{\textbf{0.001}} & \cellcolor[RGB]{118,192,140}\ms{\textbf{0.090}}{\textbf{0.005}} & \cellcolor[RGB]{118,192,140}\ms{\textbf{0.058}}{\textbf{0.004}} & \cellcolor[RGB]{118,192,140}\ms{\textbf{0.970}}{\textbf{0.005}} & \cellcolor[RGB]{118,192,140}\ms{\textbf{0.229}}{\textbf{0.037}} & \cellcolor[RGB]{250,245,225}23.6 & \cellcolor[RGB]{118,192,140}\ms{\textbf{27.3}}{\textbf{0.0}} \\
    \bottomrule
  \end{tabular}

  \vspace{20pt}
  \includegraphics[width=0.7\linewidth]{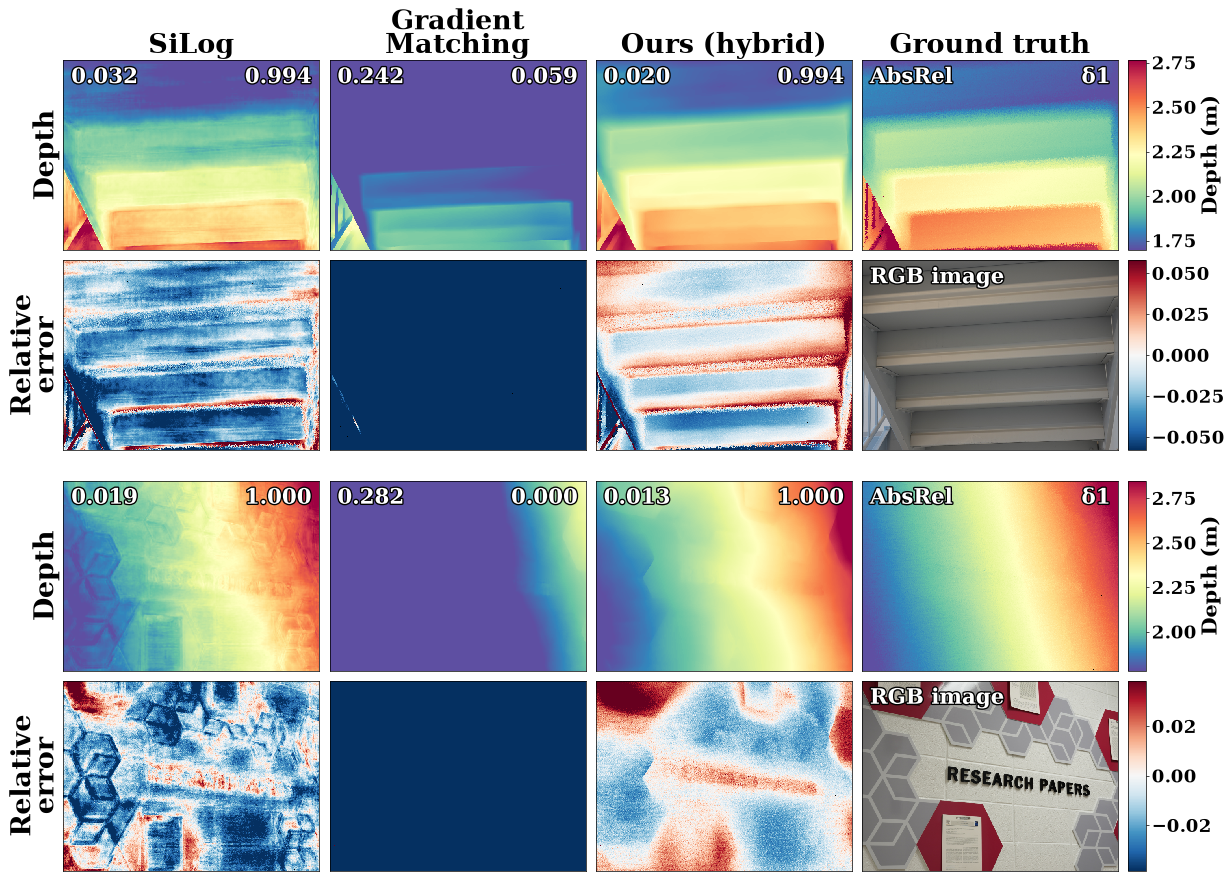}
  \captionof{figure}{
      \textbf{Qualitative results of the loss-function ablation.} Our hybrid loss produces the lowest error. 
  }
  \label{fig:ablation_loss}
\end{table*}

\end{document}